\documentclass{article}
\usepackage[letterpaper,margin=1in]{geometry}
\usepackage{times}
\usepackage[round]{natbib}

\usepackage[utf8]{inputenc}
\usepackage[T1]{fontenc}
\usepackage{xcolor}
\usepackage[colorlinks=true,allcolors=blue!50!black]{hyperref}
\usepackage{url}
\usepackage{booktabs}
\usepackage{amsfonts}
\usepackage{nicefrac}
\usepackage{microtype}
\usepackage{graphicx}
\usepackage{subcaption}
\usepackage{amsmath}
\usepackage{amssymb}
\usepackage{mathtools}
\usepackage{amsthm}
\usepackage{multirow}
\usepackage[capitalize,noabbrev]{cleveref}
\usepackage[ruled,vlined]{algorithm2e}
\usepackage{bm}
\usepackage{needspace}

\theoremstyle{plain}
\newtheorem{theorem}{Theorem}[section]
\newtheorem{proposition}[theorem]{Proposition}

\theoremstyle{definition}
\newtheorem{definition}[theorem]{Definition}
\theoremstyle{remark}

\title{TROPICS: Tropical Geometry for Structured Neural Network
       Compression through Zonotope Approximation}

\author{
  Charalampos Vossos\textsuperscript{1} \qquad Petros Maragos\textsuperscript{1,2} \\[1ex]
  {\normalsize \textsuperscript{1}National Technical University of Athens, Greece} \\
  {\normalsize \textsuperscript{2}HERON -- Hellenic Robotics Center of Excellence, Greece}
}
\date{}

\makeatletter
\renewcommand{\section}{\@startsection{section}{1}{\z@}{-2.0ex plus -0.5ex minus -.2ex}{1ex plus .2ex}{\large\bfseries\raggedright}}
\renewcommand{\subsection}{\@startsection{subsection}{2}{\z@}{-1.8ex plus -0.5ex minus -.2ex}{0.6ex plus .2ex}{\normalsize\bfseries\raggedright}}
\renewcommand{\subsubsection}{\@startsection{subsubsection}{3}{\z@}{-1.5ex plus -0.5ex minus -.2ex}{0.4ex plus .2ex}{\normalsize\bfseries\raggedright}}
\renewcommand{\paragraph}{\@startsection{paragraph}{4}{\z@}{1.5ex plus 0.5ex minus .2ex}{-1em}{\normalsize\bfseries}}
\makeatother

\begin{document}

\maketitle

\begin{abstract}
Structured compression of neural networks remains challenging when high accuracy must be preserved under severe parameter reduction. We introduce \textbf{T}ropical \textbf{R}epresentation for \textbf{O}ptimized \textbf{P}runing, \textbf{I}nformed \textbf{C}lustering, and \textbf{S}caling (\textbf{TROPICS}), a data-free, non-uniform, and single-pass framework based on the tropical geometry of ReLU neural networks. We compress layers in two phases. First, neurons are mapped to zonotope generators and clustered using K-means, merging inputs by mean and outputs by sum, while scale factors recover the signal energy lost during clustering. Second, to avoid forcing dissimilar generators to merge, we magnitude-prune the weakest remaining units. In addition, we derive per-layer geometric error bounds that account for the scale factors and hold both with and without scaling. TROPICS requires neither training data nor fine-tuning. On VGG16-BN (CIFAR-10), our scaled Mixed strategy achieves an $84.7\%$ parameter reduction with only a $0.58\%$ accuracy drop, matches or rivals Neuron Merging at moderate compression, and clearly surpasses it at extreme reduction ($\ge 87.6\%$), where scale factors preserve $30.6\%$ more accuracy than unscaled variants at $92.5\%$ reduction. On VGG16-BN (CIFAR-100), TROPICS consistently outperforms Neuron Merging across compression regimes, and on ResNet18 (ImageNet), it surpasses TropNNC and CUP at matched FLOPs as well as data-free Model Folding at mild compression.
\end{abstract}

\section{Introduction}
\label{sec:intro}

Neural networks are typically heavily over-parameterized, leading to significant redundancy at the level of neurons and convolutional filters. This redundancy has motivated a broad literature on compression, including pruning~\citep{thinet,cup}, low-rank factorization, quantization, and knowledge distillation. In practice, however, compression is often constrained: training data may be private or proprietary, there may be no compute budget for retraining, or the model may need to be deployed at the edge. Most structured methods need data or retraining, and the data-free ones have no principled way to predict how much accuracy they will lose.

Moreover, these approaches mostly focus
on algebraic structure such as norms, singular values, or weight
statistics. Fewer methods exploit the underlying geometry of the
functions the network computes.
ReLU activations produce piecewise-linear functions whose input-output
behaviour is described by polyhedral regions in activation space. Each
layer can be interpreted as a zonotope formed by the Minkowski sum of line
segments, where each neuron or filter contributes one generator.
This geometric view connects compression directly to the structure of
the zonotope: redundant neurons correspond to nearly parallel generators,
and weak neurons correspond to short ones.

TROPICS uses this view to guide compression in two steps. First, a generator is
constructed for each neuron or filter by multiplying the Euclidean norm
of its output weights with its input weight vector. This generator
approximates how the neuron contributes to the layer's output range.
Then the generators are clustered with K-means and each cluster is
merged into a single compressed neuron. Scale factors are applied to
recover the energy lost during averaging. Intuitively, after aggressive clustering, merging dissimilar neurons or filters is more harmful to accuracy than pruning a weak one. Therefore, in the second step, pruning by magnitude is applied: each compressed neuron is scored by the product of its input and output norms, and the weakest neurons are pruned. Finally, we establish a theoretical, data-free error bound and show that it correlates with the accuracy drop. This bound can also be used to set the per-layer ratios automatically: given a single global FLOP or parameter target, bound-guided dynamic programming (Bound-DP) chooses how much of each layer to keep.

\Needspace{6\baselineskip}
\paragraph{Contributions:}
\begin{itemize}
  \item \textbf{Tropical Compression Framework:} We introduce TROPICS, a data-free, non-uniform, single-pass compression method. By leveraging the max-plus algebraic structure of ReLU networks, we compute generators that map the layer to a zonotope using output-norm-scaled weight vectors, requiring zero training data or optimization.
    \item \textbf{Two-Phase Pipeline \& Energy Scaling:}
    We propose a hybrid pipeline of K-means clustering followed by magnitude pruning to compress this zonotope into a lower-order approximation. We derive two scale factors that exactly preserve the $\ell_2$ norm of each cluster in order to prevent signal collapse during this geometric reduction.
  \item \textbf{Analytical Batch-Norm Merging:} We handle Batch Normalization layers entirely without data by applying the law of total variance. This analytically computes the merged running statistics and averaged scale parameters, perfectly preserving the statistical behavior of the compressed layer without retraining.
  \item \textbf{Theoretical Error Bounds:} We derive theoretical error bounds for TROPICS compression based on the Hausdorff distance between zonotopes and show their correlation with observed accuracy drop. The bounds account for the scale factors and hold both with and without scaling.
  \item \textbf{Bound-Guided Ratio Selection:} We connect the theory with the compression method by using the Hausdorff bound as a data-free criterion to select the per-layer compression ratios automatically. Given a single global FLOP or parameter target, Bound-DP minimizes the sum of squared relative per-layer bounds with dynamic programming.
  \item \textbf{Extension Beyond ReLU:} The generator construction is weight-based, so it can be applied, as an approximation, to architectures with non-ReLU activations. On ViT-B/16 (GELU, ImageNet), generators clustering retains 74.0\% accuracy at 29.9\% parameter reduction without fine-tuning, while clustering raw filters under the same budget drops to 57.8\% (Table~\ref{tab:vit}).
\end{itemize}

\section{Related Work}
\label{sec:related}

\textbf{Tropical geometry and neural networks.}
\citet{zhang} and \citet{chma18} establish that ReLU networks can be expressed as tropical
rational functions, connecting decision boundaries to tropical
hypersurfaces and providing a framework for analyzing their expressiveness.\\
\textbf{Structured pruning.}
ThiNet~\citep{thinet} identifies redundant filters by minimizing
reconstruction error on the next layer's input. CUP~\citep{cup} clusters
activations and prunes based on cluster assignments. Both methods require
access to training data. TROPICS is data-free and requires no forward
pass through the network. ~\citet{misiakos2022neural} and TropNNC~\citep{tropnnc} apply tropical geometry to structured compression, for single-output networks and for multi-output networks and for multi-output neural networks with an iterative optimization phase, respectively.
Strong baselines for structured filter compression that rely on training data, either for sparsity-regularized training or for fine-tuning, include Network
Slimming~\citep{slimming}, filter pruning for efficient
ConvNets~\citep{pruning_filters}, \citep{neuron_merging} and FPGM~\citep{fpgm}. Model folding~\citep{modelfolding} is a fine-tuning-free method, with data-free variants, that merges similar neurons and repair activation statistics.

\section{Tropical Geometry of ReLU Neural Networks}

In this section, we present the theoretical connection between ReLU neural networks and tropical geometry. Tropical geometry is based on the max-plus algebra, which geometrically characterizes polyhedral complexes. Since ReLU activations compute the maximum of linear segments, their Minkowski sum forms a special case of polytopes called zonotopes.

\label{sec:background}

\subsection{Neural Layers as Zonotopes}

Consider a single layer with input \(\bm{x} \in \mathbb{R}^n\) and weight
matrix \(W\). The pre-activation output of neuron \(i\) is
\(\langle \bm{w}_i, \bm{x} \rangle + b_i\). As the input varies over a bounded domain,
the reachable pre-activations of each neuron form a line segment
\(S_i = \{ \lambda [\bm{w}_i, b_i]^\top : \lambda \in [0,1] \}\).
A zonotope is the Minkowski sum of such segments. The \emph{layer zonotope}
is formed by summing the segments of all \(n\) neurons:
{\setlength{\abovedisplayskip}{3pt}
 \setlength{\belowdisplayskip}{3pt}
\begin{equation}
  Z_{\text{layer}}
  = \sum_{i=1}^{n} S_i
  = \Bigl\{ \sum_{i=1}^{n} \lambda_i [\bm{w}_i, b_i]^\top : \lambda_i \in [0,1] \Bigr\}.
  \label{eq:layer_zonotope}
\end{equation}}
Each segment \(S_i\) acts as a \emph{generator}. Intuitively, compressing
the layer corresponds to approximating \(Z_{\text{layer}}\) with a new
zonotope constructed from fewer generators. Detailed derivations and proofs are provided in \autoref{app:tropical_theory} and \autoref{app:maths}.

\begin{figure*}[t]
  \centering
    \resizebox{\textwidth}{!}{%
    \includegraphics[height=4cm]{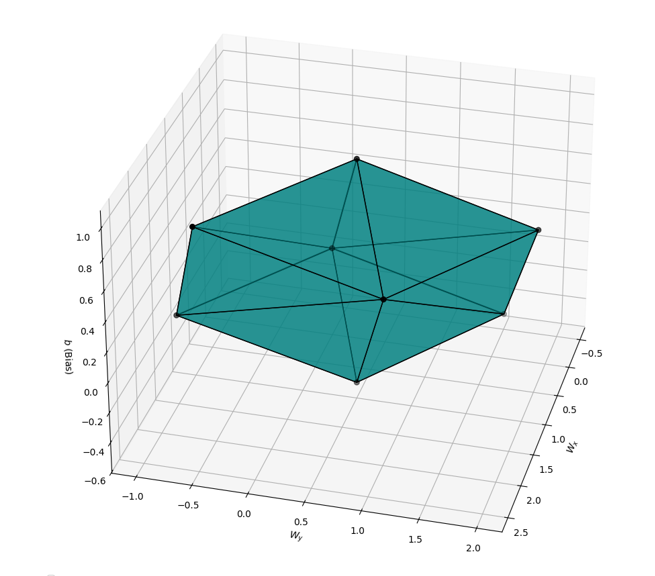}%
    \hspace{0.8em}%
    {\color{gray}\rule[0.2cm]{0.6pt}{3.6cm}}%
    \hspace{0.8em}%
    \includegraphics[height=4cm]{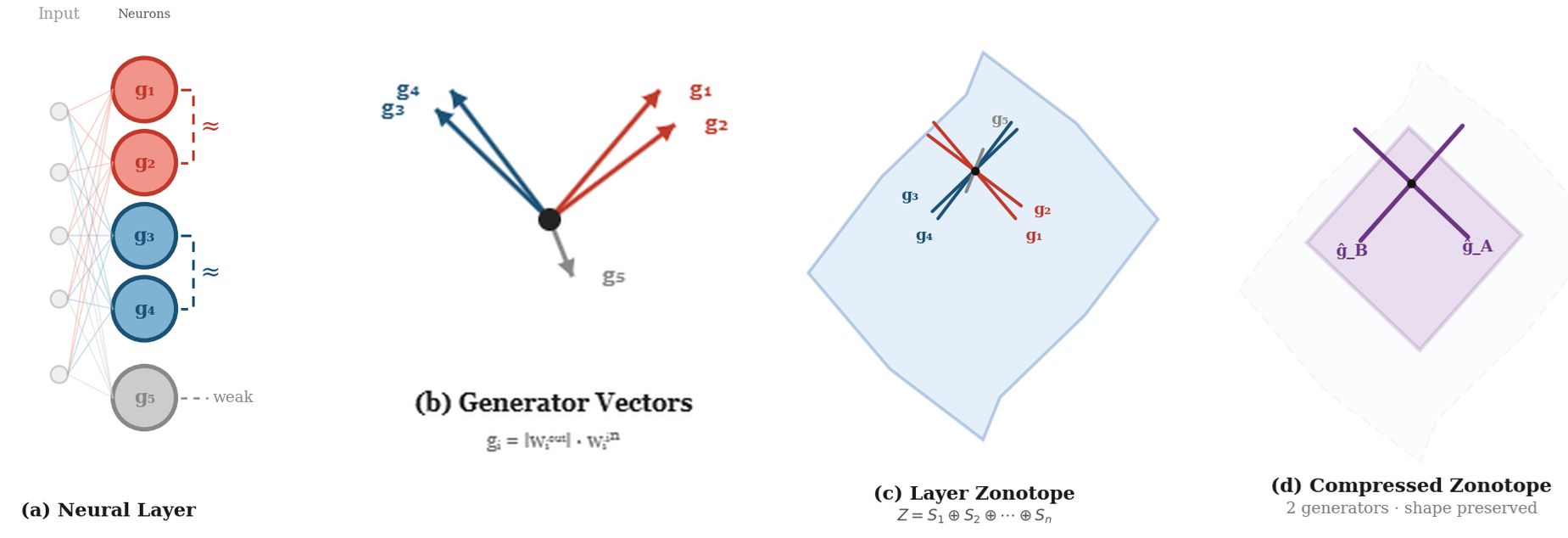}%
  }
  \caption{Zonotope geometry and the two-phase compression pipeline.
    \textbf{Left:} The 3D zonotope of
    $\mathcal{P}(\mathbf{x}) = \max(0,\, 1.0x_1 {+} 0.5x_2 {+} 1.0)
    + \max(0,\, {-0.5}x_1 {+} 1.5x_2 {-} 0.5)
    + \max(0,\, 1.5x_1 {-} 1.0x_2)$
    in extended weight space $\mathbb{R}^3$, formed by three generators.
    \textbf{Right:}
    \textbf{(a)} Similar generators are clustered (red, blue) and weak generators targeted for pruning (grey).
    \textbf{(b)} The scaled generator vectors in 2D space.
    \textbf{(c)} The original layer zonotope $\mathcal{Z}$ formed as the Minkowski sum of all generator segments.
    \textbf{(d)} The compressed zonotope after K-means merging with energy-preserving scale factors.}
  \label{fig:zonotope_overview}
\end{figure*}

\autoref{fig:zonotope_overview}~(left) shows a concrete example with three generators.
ReLU networks partition the input space into polyhedral regions corresponding to distinct
activation patterns. \autoref{fig:zonotope_overview}~(right) represents geometrically
our compression pipeline.

\subsection{Support Functions and Hausdorff Distance}

\begin{definition}[Support Function]
For a compact convex set $C \subset \mathbb{R}^n$, the support function $h_C: \mathbb{R}^n \to \mathbb{R}$ is defined as:
\begin{equation}
h_C(\bm{u}) = \sup_{\bm{x} \in C} \langle \bm{u}, \bm{x} \rangle
\end{equation}
\end{definition}

\begin{theorem}[Hausdorff Distance Identity; proof in \autoref{app:maths}]
Let $A$ and $B$ be compact convex sets in $\mathbb{R}^n$. The Hausdorff distance $d_H(A, B)$ is given by the uniform norm of the difference of their support functions on the unit sphere:
{\setlength{\abovedisplayskip}{3pt}
 \setlength{\belowdisplayskip}{3pt}
\begin{equation}
d_H(A, B) = \sup_{\|\bm{u}\| = 1} |h_A(\bm{u}) - h_B(\bm{u})|
\end{equation}}
\end{theorem}

\section{Methodology}
\label{sec:method}

Each layer is compressed in two sequential phases: (1)
\emph{zonotope-guided clustering}, which merges groups of neurons or
filters into single representatives while compensating for lost energy,
and (2) \emph{magnitude-based pruning}, which removes the weakest
remaining neurons.
The method is applied to both fully connected and convolutional layers.
Intuitively, after aggressive clustering, merging dissimilar neurons is
more harmful to accuracy than pruning a weak one. The generator definition is grounded in the tropical geometric structure of ReLU networks.
This connection justifies both the form of the generators and the
one-shot nature of the compression: no optimization step, no forward
pass through the data, and no training samples are required.

\textbf{One-shot compression and weight preparation:}
Generators are computed directly from the weight matrices. K-means
clusters geometrically similar ones and merges each cluster into a
single representative. Scale factors then restore the lost energy, all in a single
pass, without training data and optimization. The entire compression pipeline is therefore executed in a single pass over the weight matrices, making TROPICS fast and data-free by construction. Before computing generators, layer weights are arranged into 2D. For fully connected layers, weights are natively 2D. For convolutional layers, the weights are reshaped into 2D by flattening each filter and permuting the output filters. After compression, the 2D weights are reshaped back to their original 4D shape.

\textbf{Generator scaling for multiple outputs:}
In a single-output network, the generator of neuron \(i\) is
exactly the extended vector \([\bm{w}_i, b_i]^\top\) scaled by the scalar
output weight.
In a multi-output network, where each neuron feeds into
\(n_{\text{out}}\) downstream neurons the output weight is a vector
\(\bm{w}_i^{\text{out}} \in \mathbb{R}^{n_{\text{out}}}\).
The total contribution of neuron \(i\) to the output space is captured
by scaling the extended input vector by the Euclidean norm of the
output weight vector:
\begin{equation}
  \bm{g}_i
  = \|\bm{w}_i^{\text{out}}\|_2 \cdot [\bm{w}_i^{\text{in}},\, b_i]^\top
  \;\in\; \mathbb{R}^{n_{\text{in}}+1}.
  \label{eq:gen_theory}
\end{equation}
The Euclidean norm aggregates the importance of neuron \(i\) across
all output dimensions. Neurons with a large \(\|\bm{w}_i^{\text{out}}\|_2\)
have line segments that dominate the zonotope volume and should be
preserved. Neurons with small norms contribute little to the output
range and are candidates for removal.

\subsection{Compression pipeline}

\subsubsection{Phase 1: Zonotope-Guided K-Means Clustering}
Before clustering, the generators are standardized and
\(\ell_2\)-normalized. This normalization makes the K-means
objective equivalent to grouping by cosine similarity, so that
directionally similar generators are clustered together regardless of
their magnitude.
The normalized generators \(\{\tilde{\bm{g}}_i\}_{i=1}^n\) are then
partitioned into \(K\) clusters using K-means, where \(K = \lfloor r \cdot n \rfloor\)
and \(r \in (0,1)\) is a per-layer compression ratio.
Let \(\mathcal{C}_1,\dots,\mathcal{C}_K\) denote the resulting
partition.
\paragraph{Merged weights.}
For each cluster \(\mathcal{C}_k\), the compressed neuron is formed by
$\bar{\bm{w}}_k^{\mathrm{in}} = \frac{1}{|\mathcal{C}_k|}\sum_{i \in \mathcal{C}_k} \bm{w}_i^{\mathrm{in}}$ and $\bar{\bm{w}}_k^{\mathrm{out}} = \sum_{i \in \mathcal{C}_k} \bm{w}_i^{\mathrm{out}}$.
The input weights are averaged (preserving the direction of the cluster
centroid) and the output weights are summed (preserving the total
output signal of the cluster).
\paragraph{Scale factors.}
To restore variance and energy lost during averaging and summing, we define
$\alpha_k^{\mathrm{in}} = \frac{\sigma(\{\bm{w}_i^{\mathrm{in}}\}_{i \in \mathcal{C}_k})}{\sigma(\bar{\bm{w}}_k^{\mathrm{in}}) + \varepsilon}$ and $\alpha_k^{\mathrm{out}} = \frac{\sum_{i \in \mathcal{C}_k} \|\bm{w}_i^{\mathrm{out}}\|_2}{\|\bar{\bm{w}}_k^{\mathrm{out}}\|_2 + \varepsilon}$.
The final compressed weights are $\hat{\bm{w}}_k^{\mathrm{in}} = \alpha_k^{\mathrm{in}} \cdot \bar{\bm{w}}_k^{\mathrm{in}}, \; \hat{\bm{w}}_k^{\mathrm{out}} = \alpha_k^{\mathrm{out}} \cdot \bar{\bm{w}}_k^{\mathrm{out}}$.
Intuitively, $\alpha_k^{\mathrm{in}}$ restores the spread of the input
weights within the cluster, and $\alpha_k^{\mathrm{out}}$ restores the
total output energy. Together, the two scale factors amplify the
compressed layer to recover what was lost during averaging.

The merging error is bounded by the Hausdorff distance between the original and the compressed zonotopes, $\sum_{k=1}^{K}\sum_{i\in\mathcal{C}_k}\|\tilde{\bm{w}}_i\|_2\|\tilde{\bm{u}}_i-\alpha_k^{\mathrm{out}}\tilde{\bm{u}}_k\|_2$ per unit input norm, where $\tilde{\bm{u}}_i$ and $\tilde{\bm{w}}_i$ are the BN-folded input generator and outgoing weights and $\tilde{\bm{u}}_k$ is the merged generator (full bound in Phase~2; proof in \autoref{app:neural_pruning}).

For ResNet experiments, we set the input scaling factor to $\alpha_k^{\text{in}} = 1$ to tighten the error bound. However, the sequential nature of VGG requires input signal amplification throughout deep layer to avoid signal vanishing. For ResNets, the residual connections deal with it without input scaling.

\begin{figure}[h!]
  \centering
  \scalebox{0.8}{
  \begin{minipage}[t]{0.48\linewidth}
    \centering
    \includegraphics[width=\linewidth]{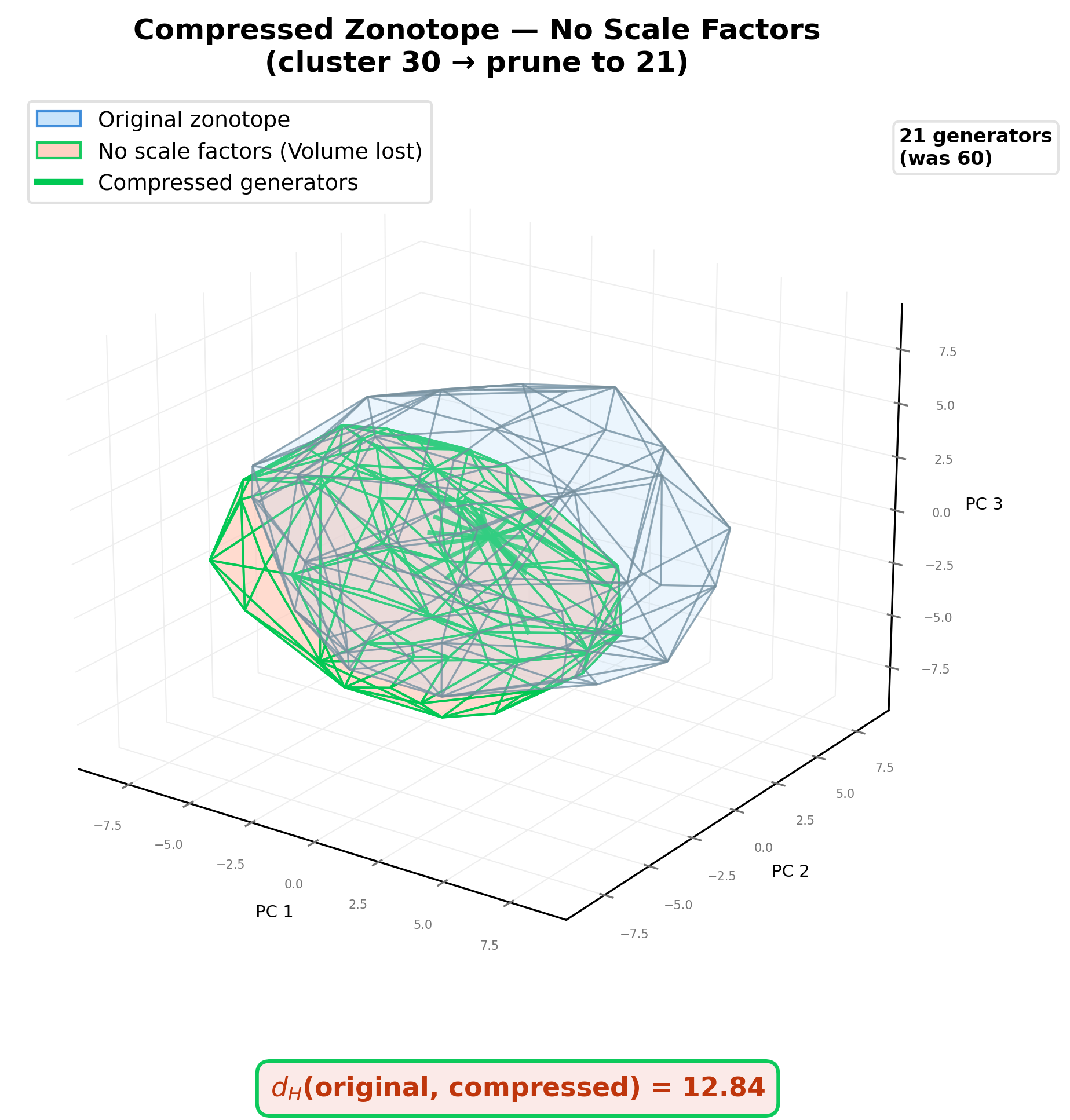}
  \end{minipage}\hfill
  \begin{minipage}[t]{0.48\linewidth}
    \centering
    \includegraphics[width=\linewidth]{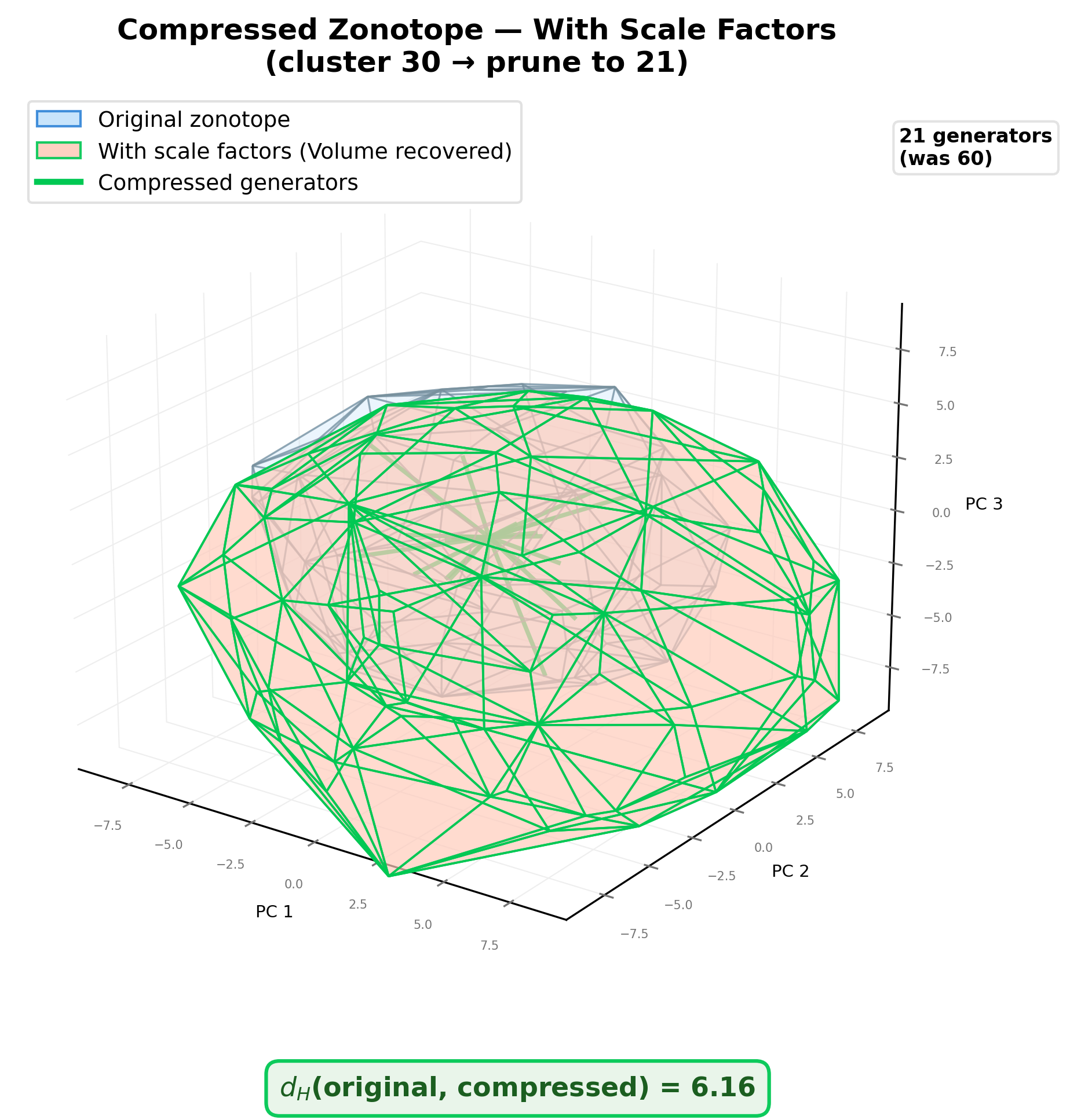}
  \end{minipage}}
  \caption{Hausdorff distance between the original and the compressed zonotopes (FC layer 0,
    FashionMNIST, 3D PCA projection). The uncompressed zonotope shrinks significantly.}
  \label{fig:scale_factors}
\end{figure}

\begin{algorithm}[t]
\small
\SetAlFnt{\small}
\SetAlCapFnt{\small}
\SetAlCapNameFnt{\small}
\SetInd{0.5em}{1em}
\DontPrintSemicolon
\DontPrintSemicolon
\caption{TROPICS Phase 1 — Zonotope-Guided Clustering}
\label{alg:cluster}
\KwIn{Weights $W$, $W^{\mathrm{next}}$, biases $b$, compression ratio $r$, layer type}
\tcp{Step 0: Prepare weights}
\eIf{convolutional layer}{
  Flatten each filter: $\bm{w}_i^{\mathrm{in}} \leftarrow \mathrm{flatten}(W[i,:,:,:])$\;
  Permute \& flatten $W^{\mathrm{next}}$ to get $\bm{w}_i^{\mathrm{out}}$\;
}{
  $\bm{w}_i^{\mathrm{in}} \leftarrow$ row $i$ of $W$;
  $\bm{w}_i^{\mathrm{out}} \leftarrow$ col $i$ of $W^{\mathrm{next}}$
  \tcp*{FC: 2D, no reshape}
}
\tcp{Step 1: Compute and normalized generators}
Compute $\bm{g}_i = [\|\bm{w}_i^{\mathrm{out}}\|_2 \cdot \bm{w}_i^{\mathrm{in}},\; \|\bm{w}_i^{\mathrm{out}}\|_2 \cdot b_i]$\;
Standardize then $\ell_2$-normalize: $\tilde{\bm{g}}_i$ \;
\tcp{Step 2: Cluster and merge}
Set $K \leftarrow \lfloor r \cdot n \rfloor$\;
Run K-means on $\{\tilde{\bm{g}}_i\}$ to get clusters $\mathcal{C}_1,\dots,\mathcal{C}_K$\;
\ForEach{cluster $\mathcal{C}_k$}{
  $\bar{\bm{w}}_k^{\mathrm{in}} \leftarrow \mathrm{mean}(\{\bm{w}_i^{\mathrm{in}}\}_{i\in\mathcal{C}_k})$;
  $\bar{\bm{w}}_k^{\mathrm{out}} \leftarrow \mathrm{sum}(\{\bm{w}_i^{\mathrm{out}}\}_{i\in\mathcal{C}_k})$\;
  Compute $\alpha_k^{\mathrm{in}}$;
  $\alpha_k^{\mathrm{out}}$;
  $\hat{\bm{w}}_k^{\mathrm{in}} \leftarrow \alpha_k^{\mathrm{in}} \cdot \bar{\bm{w}}_k^{\mathrm{in}}$;
  $\hat{\bm{w}}_k^{\mathrm{out}} \leftarrow \alpha_k^{\mathrm{out}} \cdot \bar{\bm{w}}_k^{\mathrm{out}}$\;
}
\tcp{Step 3: Restore shape (conv only)}
\If{convolutional layer}{
  Reshape $\hat{\bm{w}}_k^{\mathrm{in}}$ back to $C_{\text{in}} \times K_h \times K_w$\;
  Permute $\hat{\bm{w}}_k^{\mathrm{out}}$ back to $C_{\text{out}}^{\mathrm{next}} \times C_{\text{out}} \times K_h' \times K_w'$\;
}
\KwOut{Compressed weights $\{\hat{\bm{w}}_k^{\mathrm{in}}, \hat{\bm{w}}_k^{\mathrm{out}}\}_{k=1}^K$}
\end{algorithm}

\subsubsection{Phase 2: Magnitude-Based Pruning}

After clustering, each layer contains \(K\) compressed neurons. A second compression step is applied, retaining only the strongest $p\%$,
where strength is measured by the product of input and output norms:
$s_k = \left\| \|\hat{\bm{w}}_k^{\mathrm{out}}\|_2 \cdot \hat{\bm{w}}_k^{\mathrm{in}} \right\|_2 = \|\hat{\bm{w}}_k^{\mathrm{in}}\|_2 \cdot \|\hat{\bm{w}}_k^{\mathrm{out}}\|_2$.
Neurons are ranked by $s_k$ in descending order and the bottom $(1-p)\%$ are discarded. \\
The Error Bound is given by the Hausdorff distance between the original and the compressed zonotopes.
Let $\tilde{\bm{u}}_i$ be the BN-folded input generator of neuron $i$, $\tilde{\bm{w}}_i$ its
outgoing weights and $\hat{\bm{x}}=(\bm{x},1)$. For the Mixed method, clusters $\mathcal{C}_k$ are merged
into $\tilde{\bm{u}}_k$ with weights $\hat{\bm{w}}_k=\alpha_k^{\mathrm{out}}\sum_{i\in \mathcal{C}_k}\tilde{\bm{w}}_i$,
and the set $P$ is pruned (proof in \autoref{app:neural_pruning}):
\[
\|f(\bm{x})-\tilde f(\bm{x})\|_2\le\|\hat{\bm{x}}\|_2\Bigg[
\underbrace{\sum_{k\in P}\|\hat{\bm{w}}_k\|_2\|\tilde{\bm{u}}_k\|_2}_{\text{Pruning Error}}
+\underbrace{\sum_{k=1}^{K}\sum_{i\in \mathcal{C}_k}\|\tilde{\bm{w}}_i\|_2\big\|\tilde{\bm{u}}_i-\alpha_k^{\mathrm{out}}\tilde{\bm{u}}_k\big\|_2}_{\text{Clustering / Merging Error}}\Bigg].
\]
The network-level bound is the sum of the per-layer bounds over all compressed layers and all three
passes (de-duplication, $K$-means merging, magnitude pruning): $B_{\text{net}}=\sum_p\sum_{l=1}^{L}
\big(B^{(p,l)}_{\text{cluster}}+B^{(p,l)}_{\text{prune}}\big)$.
The network-level number is therefore an additive summary of per-layer certificates, not a bound on
the network's output.

\subsubsection{Batch Normalization}
For convolutional layers followed by batch normalization, the compression is applied to the normalization parameters as part of the same one-shot pipeline. The learned scale and running mean are averaged across cluster members: \(\hat{\gamma}_k = \frac{1}{|\mathcal{C}_k|}\sum_{i\in\mathcal{C}_k}\gamma_i\) and \(\hat{\mu}_k = \frac{1}{|\mathcal{C}_k|}\sum_{i\in\mathcal{C}_k}\mu_i\). To compensate for the variance reduction introduced by averaging the means, the merged running variance is computed via the law of total variance: $\hat{\sigma}^2_k = \underbrace{\frac{1}{|\mathcal{C}_k|}\sum_{i \in \mathcal{C}_k} \sigma^2_i}_{\text{mean of variances}} + \underbrace{\frac{1}{|\mathcal{C}_k|}\sum_{i \in \mathcal{C}_k} \!\left(\mu_i - \hat{\mu}_k\right)^2}_{\text{variance of means}}$.

\section{Experiments}
\label{sec:experiments}
 In this section, we analyze the Setup that was used, we show comparisons of different variants of TROPICS, and finally we compare TROPICS with prior works.

\subsection{Setup}

TROPICS is evaluated on seven architectures. A \textbf{custom
fully connected network} is used for MNIST (\citet{mnist}) and FashionMNIST (\citet{fashionmnist}). A
\textbf{custom CNN} is evaluated on MNIST, FashionMNIST, and CIFAR-10.
\textbf{VGG16 with batch normalization} is evaluated on CIFAR-10 and
CIFAR-100 (\citet{cifar}), and \textbf{VGG11 with batch normalization} on CIFAR-10. \textbf{ResNet18}, \textbf{ResNet50}, and \textbf{ViT-B/16} are evaluated on ImageNet (\citet{imagenet}).
\textbf{No fine-tuning} is applied after compression. Results are reported as
accuracy drop relative to the uncompressed baseline and as absolute accuracy.\\
\textbf{Strategies \& Protocol:} TROPICS enables three data-free, one-shot modes:
\textbf{Clustering} ($p=1$, targeting directional redundancy),
\textbf{Pruning} ($r=1$, targeting magnitude redundancy), and
\textbf{Mixed} ($r, p \in (0,1)$, targeting both).
Each layer has its own $r$ and $p$, so compression is non-uniform across layers.
First, duplicated filters are removed; this step requires no ratios.
The per-layer ratios are then set in one of two ways.
(i) \emph{Manual configurations:} for the ablations and for the comparisons in \autoref{tab:compare_vgg} and \autoref{tab:neuron_merging}, $r$ and $p$ were set manually; in the comparisons they match the parameter or FLOP count of each compared method.
For parameter reduction we compress late layers more (lower $r$ and $p$); for FLOP reduction we compress early layers more, or apply uniform ratios.
(ii) \emph{Automatic allocation (Bound-DP, bound-guided dynamic programming):} this is used for the remaining comparisons (\autoref{tab:compare_resnet}, \autoref{tab:vit}, \autoref{tab:resnet50}, \autoref{tab:tropics_vs_modelfolding_resnet}, \autoref{tab:tropics_vs_modelfolding_vgg}, \autoref{tab:fpgm}, and \autoref{tab:combined_compression}). Given a single global FLOP or parameter target $\tau$, each
layer is compressed alone at four probe ratios to measure its relative bound $\bar B_l(\rho)$ (bound
divided by the layer's generator mass). The kept fractions $\rho_l$ minimise $\sum_l\bar B_l(\rho_l)^2$
subject to the network's cost being at most $(1-\tau)$ of the original; as the cost couples consecutive
layers, this is solved by dynamic programming over a grid of $\rho$. Every layer keeps at least a minimum fraction of its units; this minimum is lowered for the two smallest budgets of \autoref{tab:tropics_vs_modelfolding_vgg}, which cannot be reached otherwise. Each $\rho_l$ is then split as
$r_l=\rho_l^{0.75}$ and $p_l=\rho_l^{0.25}$; this empirical 75/25 split is fixed across all Mixed Bound-DP experiments.
All results are averaged across multiple K-means runs and evaluated on the test sets.

\subsection{Results}

In this section, we present the effect of the scale factors overcoming the accuracy drop, unlike the unscaled variant. In addition, we perform comparisons that show that the Mixed strategy with generators clustering is the optimal approach.

\begin{figure}[h!]
\centering
\scalebox{0.75}{\includegraphics[width=\linewidth]{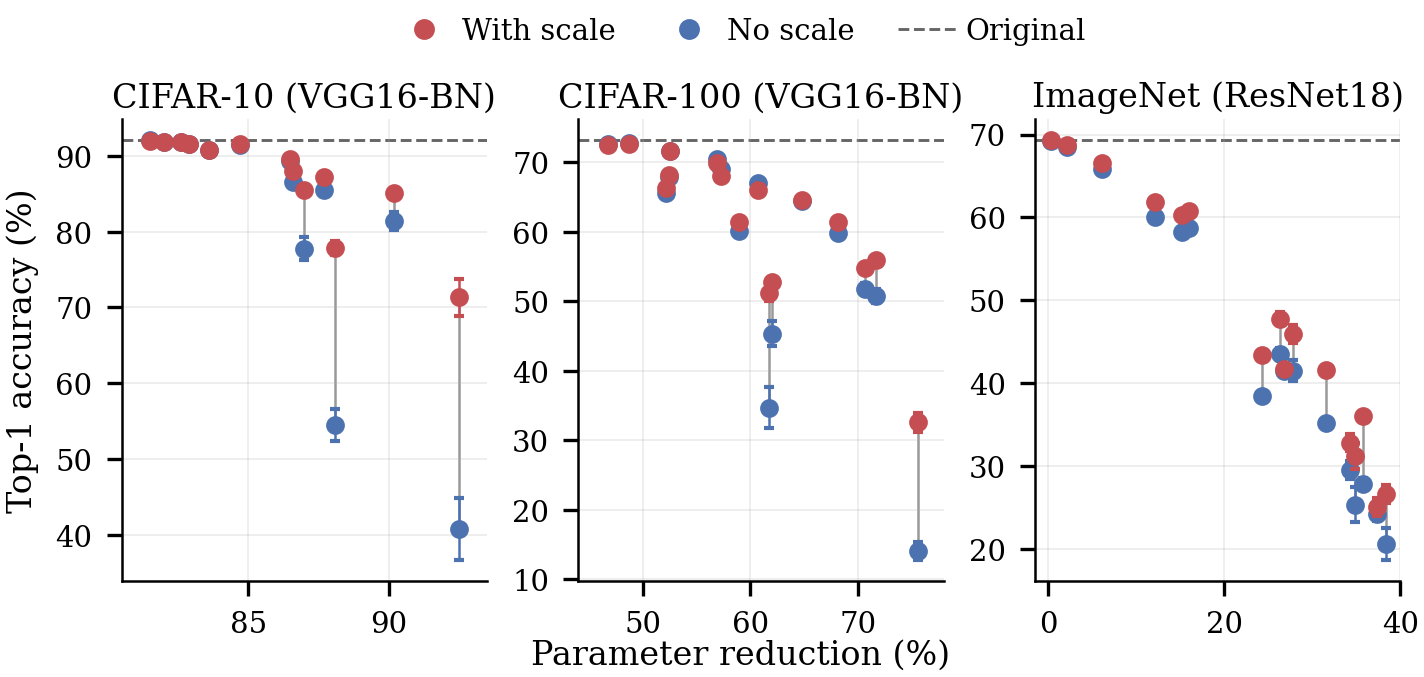}}
\caption{Accuracy of compressed models with and without TROPICS scale factors on CIFAR-10 (VGG16-BN), CIFAR-100 (VGG16-BN), and ImageNet (ResNet18).}
\label{fig:scale_ablation}
\end{figure}

\textbf{CIFAR-10.}
On VGG16-BN, the extensive compression finds our Mixed strategy achieves only a $0.58\%$ drop at a massive $84.7\%$ parameter reduction ($2.33\mathrm{M}$), while Pruning after removing the duplicated filters by Clustering, achieves \emph{zero} accuracy drop at $2.51\mathrm{M}$ parameters. Importantly, for heavy Mixed compression (e.g., $92.5\%$ reduction), TROPICS scale factors address the severe accuracy degradation, preserving $30.6\%$ more accuracy than the unscaled variant. Full numbers in \autoref{tab:cifar10_vgg16_main}.\\
\textbf{CIFAR-100.}
Pruning after removing the duplicated filters by Clustering with $1016$ filters merged and $41$ filters pruned matches the baseline accuracy with $0.02\%$ drop while achieving a $45.8\%$ parameter reduction ($15.30\mathrm{M} \to 8.29\mathrm{M}$).  Crucially, as the network is pushed into heavy Mixed compression (e.g., $75.6\%$ reduction), unscaled methods suffer catastrophic collapse, while TROPICS scale factors solve this signal decay, preserving over $18\%$ accuracy. Full numbers in \autoref{tab:cifar100_vgg16}.\\
\textbf{ImageNet (ResNet18).}
The positive effect of scale factors holds for the pretrained
\texttt{torchvision} ResNet18 architecture as well. Notably, our Clustering method with scaling, saves over $8\%$ accuracy for a $35.3\%$ parameter reduction. More details are presented in \autoref{tab:resnet_imagenet}.\\
\autoref{fig:scale_ablation} shows the effect of the scale factors on the accuracy for each dataset.%

\begin{figure}[h!]
\centering
\scalebox{0.75}{\includegraphics[width=\linewidth]{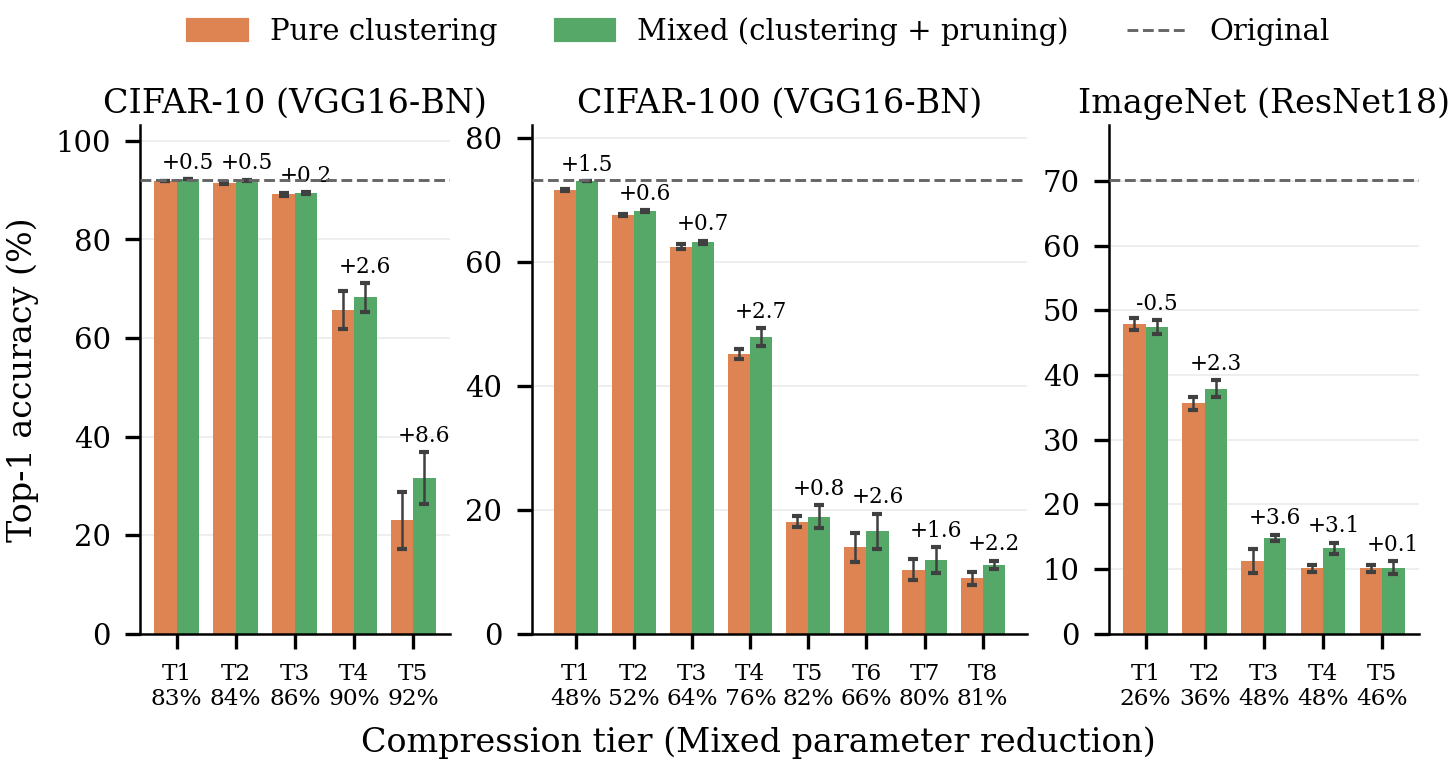}}
\caption{Mixed compression versus pure
clustering under the scale variant, across compression tiers on
CIFAR-10, CIFAR-100 and ImageNet. Annotations give the accuracy gained by
the mixed strategy at each tier. Bars show the mean over five runs and
error bars the standard deviation. }
\label{fig:mixed_vs_clustering_tiers}
\end{figure}

\textbf{Mixed versus pure clustering.}
\autoref{fig:mixed_vs_clustering_tiers} isolates the contribution of the
pruning phase on CIFAR-10, CIFAR-100 and ImageNet.
The results are the average across 5 different seed executions. Full numbers are given in
\autoref{tab:mixed_scale_benefits} (CIFAR-10),
\autoref{tab:mixed_scale_benefits_cifar100_extended} (CIFAR-100) and
\autoref{tab:mixed_scale_benefits_resnet18} (ImageNet).

\begin{figure}[h!]
\centering
\scalebox{0.75}{\includegraphics[width=\linewidth]{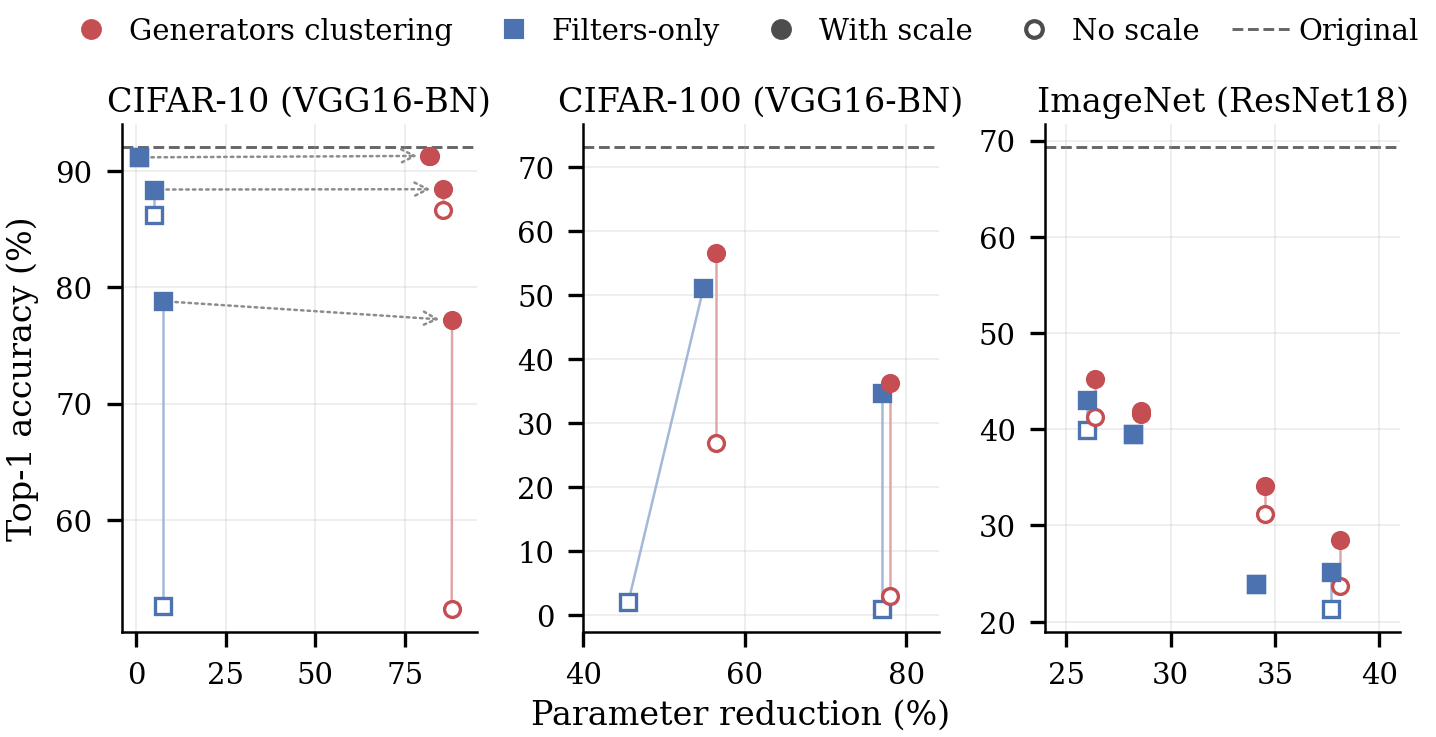}}
\caption{Generators clustering vs.\ filters-only clustering on VGG16-BN. Filled/hollow markers: with/without TROPICS scale factors. Arrows connect the same configurations.}
\label{fig:clustering_comparison}
\end{figure}

\textbf{Generators versus filter clustering.}
\autoref{fig:clustering_comparison} and \autoref{tab:vit} compare generator clustering with filters-only clustering (without multiplying by the norm of the output weights). At matched initial compression ratios, merging generators reaches a larger parameter reduction, at equivalent or higher accuracies. That is because of the ability to find more duplicated filters than the set compression ratios require. The full numbers are given in \autoref{tab:clustering_comparison}.

\begin{figure}[h!]
\centering
\includegraphics[width=\linewidth]{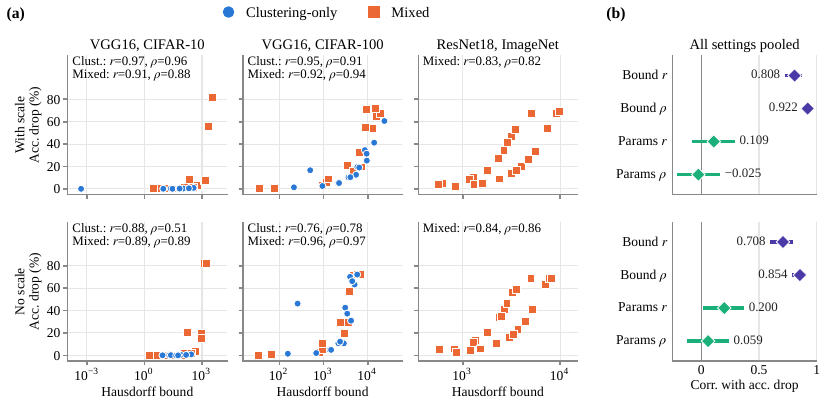}
\caption{\textbf{(a)} Measured accuracy drop versus the computed Hausdorff bound (\autoref{thm:bound}, logarithmic axis) for VGG16-BN and ResNet18, with Pearson ($r$) and Spearman rank ($\rho$) correlations on the raw bound values. \textbf{(b)} Correlation of the accuracy drop with the bound and with the fraction of parameters removed (Params), pooled over all settings of \autoref{tab:hausdorff-correlation-combined}, which add VGG11-BN, ResNet50 and ViT-B/16 (ViT-B/16 without scaling only); bars are 95\% confidence intervals. Top: with scale factors; bottom: without. Per-layer ratios are set manually for VGG16-BN and by Bound-DP for the other networks. Four unscaled CIFAR-10 configurations with zero bound and zero drop count in the correlations but cannot appear on the logarithmic axis.}
\label{fig:bound_vs_drop}
\end{figure}

\textbf{Bound correlation with the observed accuracy drop.}
\autoref{fig:bound_vs_drop} shows that the computed Hausdorff bound correlates
with the measured accuracy drop across architectures, datasets, and
compression strategies. Full per-configuration numbers and correlation
statistics are given in \autoref{tab:hausdorff-correlation-combined},
\autoref{tab:hausdorff-cifar10-resnetformat},
\autoref{tab:hausdorff-cifar100-resnetformat},
\autoref{tab:hausdorff-resnet-raw} and \autoref{tab:hausdorff_corr_per_dataset} (\autoref{app:tables}).

\begin{figure*}[t]
    \centering
    \includegraphics[width=\textwidth]{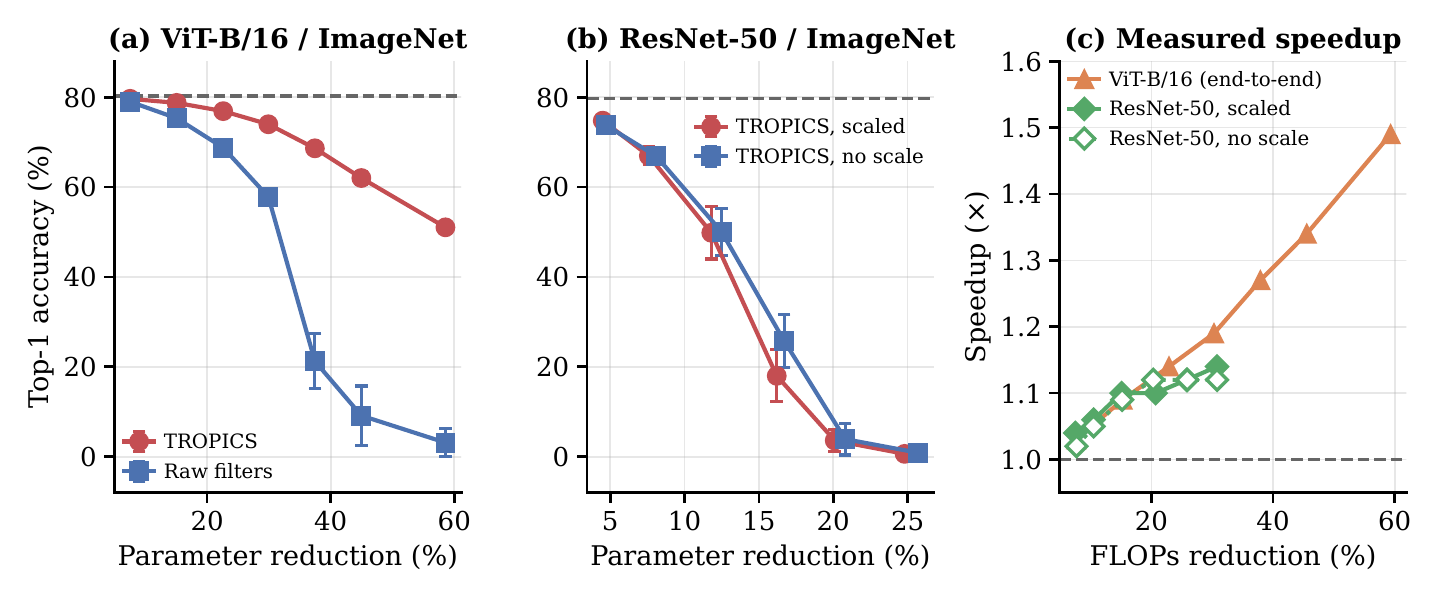}
    \caption{Data-free ImageNet compression with Bound-DP allocation (Tables~\ref{tab:vit}, \ref{tab:resnet50}). \textbf{(a)} ViT-B/16 (80.25\%): TROPICS vs.\ raw filters. \textbf{(b)} ResNet-50 (79.72\%): scaled vs.\ unscaled TROPICS. \textbf{(c)} GPU speedup vs.\ FLOPs reduction (ViT end-to-end; ResNet model-only). Error bars: std (5 runs).}
    \label{fig:tropics_vit_resnet50}
\end{figure*}

Figure~\ref{fig:tropics_vit_resnet50} shows the accuracy drop and GPU speedup for ResNet-50 and ViT-B/16, benchmarked on an NVIDIA GeForce RTX 3060 GPU with a batch size of 256 and 20 warmup iterations.

\subsection{Comparison with Prior Work}
\label{sec:comparison}

\textbf{Comparisons with TropNNC and CUP}\par\nobreak

\begin{figure}[h!]
\centering
\scalebox{0.75}{\includegraphics[width=\linewidth]{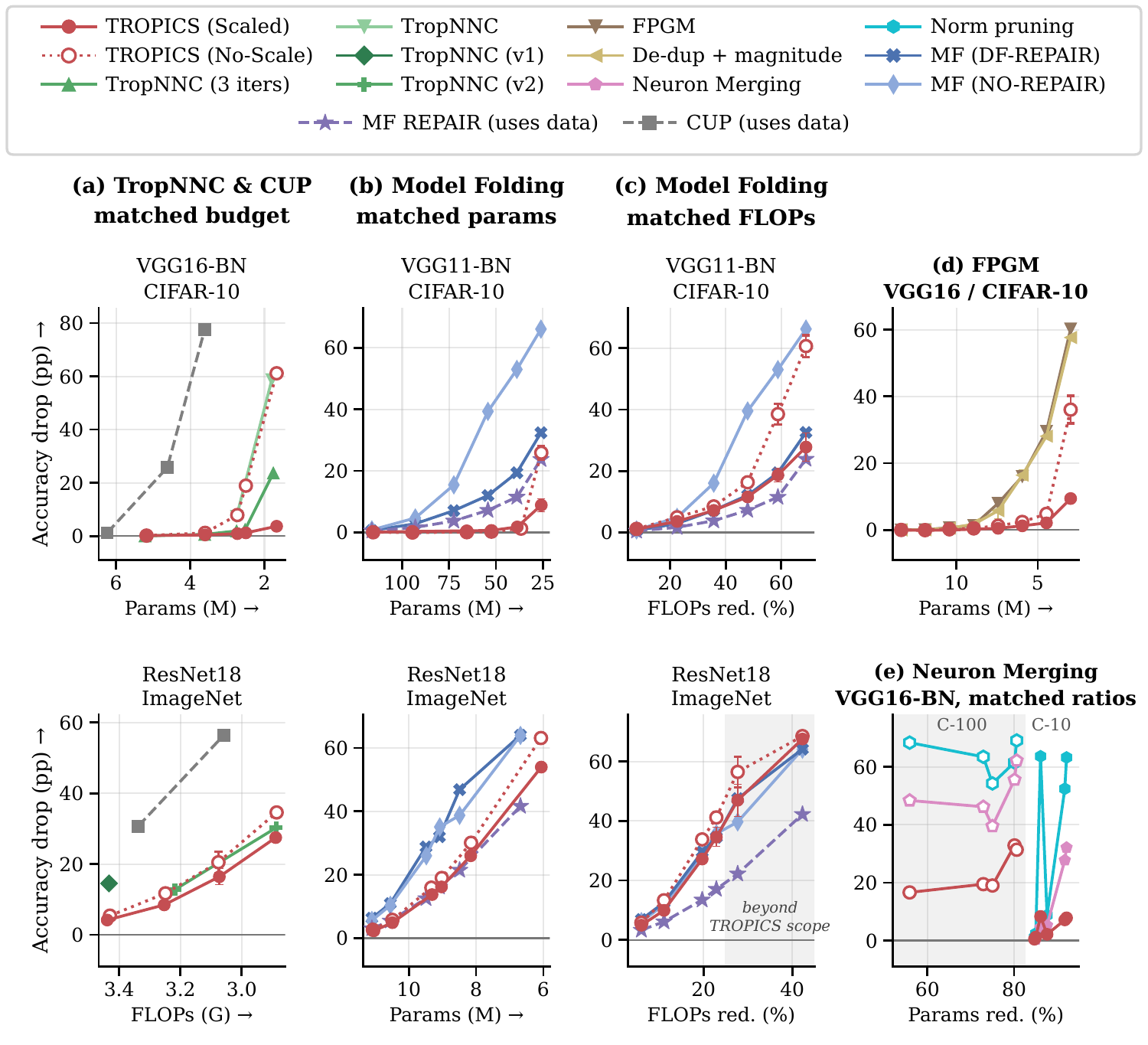}}
\caption{TROPICS vs.\ prior data-free and data-dependent methods.
  \textbf{(a)}~TropNNC and CUP;
  \textbf{(b)-(c)}~Model Folding at matched parameters and FLOPs;
  \textbf{(d)}~FPGM on CIFAR-10;
  \textbf{(e)}~Neuron Merging on CIFAR-100 and CIFAR-10.
  Dashed lines: methods using training data. Error bars: std, where reported.}
\label{fig:method_comparison}
\end{figure}

The first column of \autoref{fig:method_comparison} compares TROPICS
against TropNNC~\citep{tropnnc} and CUP~\citep{cup}. The corresponding numbers are
given in \autoref{tab:compare_vgg} and \autoref{tab:compare_resnet}.
Tropics scaling variant significantly outperforms TropNNC and CUP, proving that scaling impact is the main reason for preserving accuracy without the need for data (CUP) or data-free optimization (TropNNC). TROPICS scaled variant achieves an accuracy drop of only $3.69\%$, whereas without scaling, accuracy drops by $61.15\%$. At equivalent FLOPs and parameters, TropNNC with optimization suffers a $23.69\%$ drop, and $58.75\%$ without iterative optimization. On ImageNet (ResNet-18), TROPICS again outperforms TropNNC at equivalent FLOPs and parameters without requiring optimization, surpassing TropNNC v1 by 10.34 percentage points at $\approx 3.43$\,G FLOPs.

\textbf{Comparisons with Model Folding}\par\nobreak

Columns (b) and (c) of \autoref{fig:method_comparison} compare TROPICS with Model Folding~\citep{modelfolding}
on ResNet18 (ImageNet-Val) at matched parameter counts and on VGG11-BN (CIFAR-10) at matched FLOPs reductions.
At matched parameter counts, scaled TROPICS outperforms both data-free variants (DF-REPAIR and NO-REPAIR) at every budget on both networks. The data-dependent REPAIR variant is behind TROPICS on VGG11-BN, and on ResNet18 it overtakes TROPICS only at stronger compression. At matched FLOPs the comparison is closer and REPAIR is ahead throughout (details in \autoref{tab:tropics_vs_modelfolding_resnet}, \autoref{tab:tropics_vs_modelfolding_vgg}, and \autoref{tab:combined_compression}).

On VGG-11 (CIFAR-10) at matched FLOPs, DF-REPAIR is ahead of scaled TROPICS at $7.9\%$ and $22.5\%$ reduction, the two are within one standard deviation from $35.7\%$ to $58.8\%$, and TROPICS is ahead at $68.9\%$. Scaled TROPICS outperforms NO-REPAIR from $22.5\%$ onwards.
On ImageNet, scaled TROPICS outperforms data-free Model Folding at mild compression levels, up to about $20\%$ FLOPs reduction; at $22.9\%$ it is on par with DF-REPAIR. The degradation of TROPICS under aggressive FLOPs reduction arises from the scope. For safety and simplicity reasons, TROPICS does not compress residual connections and focuses only on the first convolutional layers. This explains the higher accuracies achieved at mild compression levels.
However, aggressively low FLOPs requires significant reductions to the initial convolutional layers, sacrificing useful information. Nevertheless, such severe FLOPs reduction is unnecessary in practical data-free applications, as accuracy collapses for both models at those levels, applying a fine-tuning stage becomes necessary. In terms of parameters, TROPICS outperforms Model Folding on data-free variants and it is competitive to the data-dependent.
Scaling matters most under strong compression. For VGG-11 on CIFAR-10 it adds $17$ percentage points at an $80\%$ parameter reduction, while at lower reductions the unscaled variant is equal or slightly better (by at most $0.6$ points). For ResNet18 on ImageNet it adds $2.8$ points at a $23\%$ parameter reduction and $9.2$ points at $48\%$.\\

\textbf{Comparisons with FPGM and Neuron Merging}\par\nobreak

\textbf{(d)-(e)} of \autoref{fig:method_comparison} compare TROPICS against Filter Pruning via Geometric Median (FPGM)~\citep{fpgm} and magnitude pruning on CIFAR-10, as well as Neuron Merging~\citep{neuron_merging} and norm pruning on CIFAR-10 and CIFAR-100. TROPICS significantly outperforms these baselines achieving high accuracy until aggressive compressions. Full quantitative results are reported in \autoref{tab:fpgm} and \autoref{tab:neuron_merging}.

\section{Conclusion \& Future Work}
\label{sec:conclusion}
We introduced TROPICS, a data-free, layer-wise compression framework grounded in the zonotopic geometry of ReLU layers. TROPICS first clusters zonotope generators with K-means and merges each cluster, using two scale factors to recover the energy lost during averaging, and then prunes the weakest remaining neurons by magnitude. Intuitively, after aggressive clustering the remaining variation between neurons is meaningful, so pruning a weak neuron is safer than merging two dissimilar ones. Batch Normalization layers are merged analytically, and the Hausdorff-based error bound correlates with the observed accuracy drop. Across seven architectures and five datasets, from MNIST to ImageNet, TROPICS achieves an $84.7\%$ parameter reduction on VGG16-BN (CIFAR-10) with only a $0.58\%$ accuracy drop, and outperforms TropNNC and CUP at matched FLOPs and data-free Model Folding at mild compression levels.
TROPICS has been tested with ReLU and GELU activations. However, since the compression criteria are weight-based, extending the method to other non-linearities is feasible.
Extending the zonotopic analysis to LLMs are promising directions as well.

\bibliographystyle{plainnat}
\bibliography{references}

\appendix

\section{Detailed Numerical Results}
\label{app:tables}
This appendix reports the full numerical results summarized by the figures
in the main text: the per-configuration compression sweeps
(\autoref{tab:cifar10_vgg16_main}, \autoref{tab:cifar100_vgg16},
\autoref{tab:resnet_imagenet}),
the comparisons with prior work
(\autoref{tab:compare_vgg}, \autoref{tab:compare_resnet},
\autoref{tab:tropics_vs_modelfolding_resnet},
\autoref{tab:tropics_vs_modelfolding_vgg},
\autoref{tab:fpgm},
\autoref{tab:combined_compression}), the mixed-versus-clustering tiers
(\autoref{tab:mixed_scale_benefits},
\autoref{tab:mixed_scale_benefits_cifar100_extended},
\autoref{tab:mixed_scale_benefits_resnet18}) and the clustering
ablation (\autoref{tab:clustering_comparison}), and the Hausdorff bound versus
accuracy drop correlation (\autoref{tab:hausdorff-correlation-combined},
\autoref{tab:hausdorff-cifar10-resnetformat},
\autoref{tab:hausdorff-cifar100-resnetformat},
\autoref{tab:hausdorff-resnet-raw}). Table numbering follows
the order in which the results are discussed in the main text.  $M$ is the number of merged neurons, $P$ is the pruned count. Cells with two values report \emph{with scale / no scale}. Red.\ is parameter reduction.

\begin{table}[h]
\centering
\footnotesize
\caption{CIFAR-10 (VGG16-BN) compression. Original: $92.09\%$, $15.25\mathrm{M}$ params, $629.66\mathrm{M}$ FLOPs. Because VGG16 lacks residual connections, scale factors are strictly required to prevent signal collapse, preserving over $30\%$ absolute accuracy at extreme compression. Accuracies are the mean $\pm$ standard deviation over five runs with different K-means seeds; drops are computed from the mean (their standard deviation equals that of the accuracy, since the baseline is fixed).}
\label{tab:cifar10_vgg16_main}
\setlength{\tabcolsep}{3pt}
\resizebox{\linewidth}{!}{%
\begin{tabular}{lcc rrr rr rr}
\toprule
 & & & & & & \multicolumn{2}{c}{With Scale} & \multicolumn{2}{c}{No Scale} \\
\cmidrule(lr){7-8}\cmidrule(lr){9-10}
Strategy & M & P & Params (M) & FLOPs (M) & Red.\ (\%) & Acc (\%) $\uparrow$ & Drop $\downarrow$ & Acc (\%) $\uparrow$ & Drop $\downarrow$ \\
\midrule
Original       & --  & --  & 15.25 & 629.66 & --   & $92.09$ & --       & $92.09$ & --       \\
Baseline merge & 2382/2376   & 0        &  2.88 & 390.14 & 81.1 & $92.08 \pm 0.00$ & $0.01$ & $92.09 \pm 0.00$ & $0.00$ \\
\midrule
Pruning        & 2382/2376   & 70/71    &  2.78 & 389.41 & 81.8 & $92.18 \pm 0.01$ & $-0.09$ & $92.15 \pm 0.00$ & $-0.06$ \\
Pruning        & 2382/2376   & 144/145  &  2.63 & 386.20 & 82.8 & $92.12 \pm 0.00$ & $-0.03$ & $92.13 \pm 0.00$ & $-0.04$ \\
Pruning        & 2382/2376   & 217/220  &  2.51 & 383.20 & 83.5 & $92.09 \pm 0.00$ & $0.00$ & $92.10 \pm 0.00$ & $-0.01$ \\
Pruning        & 2382/2376   & 255/258  &  2.37 & 366.93 & 84.5 & $91.76 \pm 0.00$ & $0.33$ & $91.67 \pm 0.00$ & $0.42$ \\
Pruning        & 2382/2376   & 286/287  &  2.17 & 310.94 & 85.8 & $90.00 \pm 0.00$ & $2.09$ & $89.97 \pm 0.00$ & $2.12$ \\
Pruning        & 2382/2376   & 382/385  &  2.11 & 349.44 & 86.2 & $87.14 \pm 0.00$ & $4.95$ & $87.56 \pm 0.00$ & $4.53$ \\
Pruning        & 2382/2376   & 559/560  &  1.56 & 189.76 & 89.8 & $66.08 \pm 0.00$ & $26.01$ & $66.79 \pm 0.00$ & $25.30$ \\
\midrule
Clustering     & 2431        & 0        &  2.82 & 389.80 & 81.5 & $92.02 \pm 0.03$ & $0.07$ & $92.04 \pm 0.03$ & $0.05$ \\
Clustering     & 2420/2414   & 0        &  2.74 & 372.59 & 82.0 & $91.77 \pm 0.10$ & $0.32$ & $91.77 \pm 0.08$ & $0.32$ \\
Clustering     & 2456/2454   & 0        &  2.61 & 357.55 & 82.9 & $91.55 \pm 0.16$ & $0.54$ & $91.55 \pm 0.08$ & $0.54$ \\
Clustering     & 2516/2510   & 0        &  2.50 & 297.37 & 83.6 & $90.72 \pm 0.09$ & $1.37$ & $90.83 \pm 0.04$ & $1.26$ \\
Clustering     & 2688/2682   & 0        &  2.04 & 207.12 & 86.6 & $88.05 \pm 0.43$ & $4.04$ & $86.49 \pm 0.32$ & $5.60$ \\
Clustering     & 2726/2720   & 0        &  1.99 & 179.74 & 87.0 & $85.47 \pm 0.45$ & $6.62$ & $77.76 \pm 1.57$ & $14.33$ \\
Clustering     & 2816/2810   & 0        &  1.82 & 135.15 & 88.1 & $77.85 \pm 0.95$ & $14.24$ & $54.52 \pm 2.10$ & $37.57$ \\
\midrule
Mixed          & 2420/2414   & 53/54    &  2.66 & 372.03 & 82.6 & $91.83 \pm 0.08$ & $0.26$ & $91.82 \pm 0.06$ & $0.27$ \\
Mixed          & 2456/2454   & 125      &  2.33 & 341.26 & 84.7 & $91.51 \pm 0.10$ & $0.58$ & $91.39 \pm 0.07$ & $0.70$ \\
Mixed          & 2420/2414   & 340/343  &  2.06 & 336.72 & 86.5 & $89.55 \pm 0.13$ & $2.54$ & $89.27 \pm 0.12$ & $2.82$ \\
Mixed          & 2516/2510   & 263/264  &  1.88 & 212.14 & 87.7 & $87.19 \pm 0.43$ & $4.90$ & $85.46 \pm 0.77$ & $6.63$ \\
Mixed          & 2627/2621   & 343/346  &  1.49 & 176.69 & 90.2 & $85.04 \pm 0.63$ & $7.05$ & $81.41 \pm 1.21$ & $10.68$ \\
Mixed          & 2688/2682   & 466/467  &  1.15 & 100.92 & 92.5 & $71.32 \pm 2.43$ & $20.77$ & $40.74 \pm 4.07$ & $51.35$ \\
\bottomrule
\end{tabular}%
}
\end{table}

\begin{table}[h]
\centering
\footnotesize
\caption{CIFAR-100 (VGG16-BN) compression. Original: $73.21\%$, $15.30\mathrm{M}$ params, $629.76\mathrm{M}$ FLOPs. Scale factors buffer catastrophic signal collapse under heavy mixed compression, preserving over $18\%$ absolute accuracy. Accuracies are the mean $\pm$ standard deviation over five runs with different K-means seeds; drops are computed from the mean (their standard deviation equals that of the accuracy, since the baseline is fixed).}
\label{tab:cifar100_vgg16}
\setlength{\tabcolsep}{3pt}
\resizebox{\linewidth}{!}{%
\begin{tabular}{lcc rrr rr rr}
\toprule
 & & & & & & \multicolumn{2}{c}{With Scale} & \multicolumn{2}{c}{No Scale} \\
\cmidrule(lr){7-8}\cmidrule(lr){9-10}
Strategy & M & P & Params (M) & FLOPs (M) & Red.\ (\%) & Acc (\%) $\uparrow$ & Drop $\downarrow$ & Acc (\%) $\uparrow$ & Drop $\downarrow$ \\
\midrule
Original       & --  & --  & 15.30 & 629.76 & --   & $73.21$ & --       & $73.21$ & --       \\
Baseline merge & 1016/1015   & 0        &  8.44 & 541.08 & 44.8 & $73.21 \pm 0.00$ & $0.00$ & $73.21 \pm 0.00$ & $0.00$ \\
\midrule
Pruning        & 1016/1015   & 41       &  8.29 & 539.91 & 45.8 & $73.19 \pm 0.01$ & $0.02$ & $73.21 \pm 0.00$ & $0.00$ \\
Pruning        & 1016/1015   & 158      &  7.88 & 536.84 & 48.5 & $73.05 \pm 0.00$ & $0.16$ & $73.03 \pm 0.00$ & $0.18$ \\
Pruning        & 1016/1015   & 236      &  7.64 & 535.00 & 50.1 & $72.54 \pm 0.00$ & $0.67$ & $72.53 \pm 0.00$ & $0.68$ \\
Pruning        & 1016/1015   & 364      &  6.84 & 510.70 & 55.3 & $70.65 \pm 0.00$ & $2.56$ & $70.60 \pm 0.00$ & $2.61$ \\
Pruning        & 1016/1015   & 620      &  5.45 & 468.49 & 64.4 & $61.40 \pm 0.00$ & $11.81$ & $61.38 \pm 0.00$ & $11.83$ \\
Pruning        & 1016/1015   & 894      &  4.65 & 429.37 & 69.6 & $38.49 \pm 0.00$ & $34.72$ & $38.49 \pm 0.00$ & $34.72$ \\
\midrule
Clustering     & 1064/1063   & 0        &  8.14 & 531.47 & 46.8 & $72.53 \pm 0.17$ & $0.68$ & $72.69 \pm 0.12$ & $0.52$ \\
Clustering     & 1270/1269   & 0        &  7.31 & 412.21 & 52.2 & $66.26 \pm 0.33$ & $6.95$ & $65.53 \pm 0.55$ & $7.68$ \\
Clustering     & 1414        & 0        &  7.26 & 532.32 & 52.5 & $71.69 \pm 0.23$ & $1.52$ & $71.66 \pm 0.25$ & $1.55$ \\
Clustering     & 1420        & 0        &  6.53 & 491.71 & 57.3 & $68.09 \pm 0.21$ & $5.12$ & $69.10 \pm 0.07$ & $4.11$ \\
Clustering     & 1596/1595   & 0        &  5.86 & 290.32 & 61.7 & $51.13 \pm 1.03$ & $22.08$ & $34.70 \pm 2.94$ & $38.51$ \\
Clustering     & 1692        & 0        &  5.38 & 467.58 & 64.8 & $64.64 \pm 0.38$ & $8.57$ & $64.45 \pm 0.40$ & $8.76$ \\
Clustering     & 1851        & 0        &  4.49 & 431.84 & 70.7 & $54.73 \pm 0.81$ & $18.48$ & $51.82 \pm 0.84$ & $21.39$ \\
\midrule
Mixed          & 1064/1063   & 80       &  7.85 & 529.22 & 48.7 & $72.66 \pm 0.17$ & $0.55$ & $72.82 \pm 0.16$ & $0.39$ \\
Mixed          & 1099/1098   & 164      &  7.29 & 443.45 & 52.4 & $68.19 \pm 0.17$ & $5.02$ & $67.88 \pm 0.17$ & $5.33$ \\
Mixed          & 1064/1063   & 359      &  6.59 & 502.63 & 56.9 & $69.94 \pm 0.16$ & $3.27$ & $70.47 \pm 0.12$ & $2.74$ \\
Mixed          & 1301/1300   & 155      &  6.27 & 398.25 & 59.0 & $61.44 \pm 0.39$ & $11.77$ & $60.17 \pm 0.51$ & $13.04$ \\
Mixed          & 1446        & 101      &  6.02 & 454.69 & 60.7 & $66.07 \pm 0.13$ & $7.14$ & $67.02 \pm 0.17$ & $6.19$ \\
Mixed          & 1201/1200   & 421      &  5.81 & 322.01 & 62.0 & $52.81 \pm 0.43$ & $20.40$ & $45.33 \pm 1.84$ & $27.88$ \\
Mixed          & 1614        & 201      &  4.86 & 453.90 & 68.2 & $61.45 \pm 0.68$ & $11.76$ & $59.80 \pm 0.48$ & $13.41$ \\
Mixed          & 1731        & 207      &  4.33 & 389.82 & 71.7 & $55.98 \pm 0.58$ & $17.23$ & $50.79 \pm 0.98$ & $22.42$ \\
Mixed          & 1483/1482   & 662/663  &  3.74 & 228.97 & 75.6 & $32.58 \pm 1.40$ & $40.63$ & $14.03 \pm 1.28$ & $59.18$ \\
\bottomrule
\end{tabular}%
}
\end{table}

\begin{table}[h]
\centering
\footnotesize
\caption{ImageNet (ResNet18) compression. Original: $69.34\%$, $11.69\mathrm{M}$ params, $3648\mathrm{M}$ FLOPs. Scale factors preserve up to $6.0\%$ absolute accuracy at extreme compression ($\le 7.26\mathrm{M}$ params). Accuracies are the mean $\pm$ standard deviation over five runs with different K-means seeds; drops are computed from the mean (their standard deviation equals that of the accuracy, since the baseline is fixed).}
\label{tab:resnet_imagenet}
\setlength{\tabcolsep}{3pt}
\resizebox{\linewidth}{!}{%
\begin{tabular}{lcc rrr rr rr}
\toprule
 & & & & & & \multicolumn{2}{c}{With Scale} & \multicolumn{2}{c}{No Scale} \\
\cmidrule(lr){7-8}\cmidrule(lr){9-10}
Strategy & M & P & Params (M) & FLOPs (M) & Red.\ (\%) & Acc (\%) $\uparrow$ & Drop $\downarrow$ & Acc (\%) $\uparrow$ & Drop $\downarrow$ \\
\midrule
Original   & --  & --  & 11.69 & 3648.07 & --   & $69.34$ & --      & $69.34$ & --      \\
\midrule
Pruning    & 0   & 154 & 10.27 & 3508.92 & 12.1 & $58.90 \pm 0.00$ & $10.44$ & $58.90 \pm 0.00$ & $10.44$ \\
Pruning    & 0   & 206 &  9.91 & 3473.68 & 15.2 & $56.85 \pm 0.00$ & $12.49$ & $56.85 \pm 0.00$ & $12.49$ \\
Pruning    & 0   & 308 &  8.85 & 3369.77 & 24.3 & $37.63 \pm 0.00$ & $31.71$ & $37.63 \pm 0.00$ & $31.71$ \\
Pruning    & 0   & 359 &  8.62 & 3346.95 & 26.3 & $42.78 \pm 0.00$ & $26.56$ & $42.78 \pm 0.00$ & $26.56$ \\
Pruning    & 0   & 475 &  8.00 & 3206.61 & 31.6 & $36.51 \pm 0.00$ & $32.83$ & $36.51 \pm 0.00$ & $32.83$ \\
Pruning    & 0   & 487 &  7.56 & 3242.81 & 35.3 & $27.27 \pm 0.00$ & $42.07$ & $27.27 \pm 0.00$ & $42.07$ \\
Pruning    & 0   & 512 &  7.56 & 3243.25 & 35.3 & $32.69 \pm 0.00$ & $36.65$ & $32.69 \pm 0.00$ & $36.65$ \\
\midrule
Clustering & 3   & 0   & 11.66 & 3645.36 &  0.3 & $69.29 \pm 0.00$ & $0.05$ & $69.23 \pm 0.00$ & $0.11$ \\
Clustering & 26  & 0   & 11.45 & 3624.58 &  2.1 & $68.73 \pm 0.03$ & $0.61$ & $68.50 \pm 0.08$ & $0.84$ \\
Clustering & 77  & 0   & 10.98 & 3578.49 &  6.1 & $66.60 \pm 0.10$ & $2.74$ & $65.84 \pm 0.17$ & $3.50$ \\
Clustering & 154 & 0   & 10.27 & 3508.92 & 12.1 & $61.82 \pm 0.23$ & $7.52$ & $60.05 \pm 0.22$ & $9.29$ \\
Clustering & 206 & 0   &  9.91 & 3473.68 & 15.2 & $60.23 \pm 0.22$ & $9.11$ & $58.28 \pm 0.38$ & $11.06$ \\
Clustering & 231 & 0   &  9.82 & 3464.86 & 16.0 & $60.71 \pm 0.21$ & $8.63$ & $58.77 \pm 0.24$ & $10.57$ \\
Clustering & 308 & 0   &  8.85 & 3369.77 & 24.3 & $43.34 \pm 0.62$ & $26.00$ & $38.48 \pm 0.51$ & $30.86$ \\
Clustering & 359 & 0   &  8.62 & 3346.95 & 26.3 & $47.74 \pm 0.78$ & $21.60$ & $43.50 \pm 0.74$ & $25.84$ \\
Clustering & 475 & 0   &  8.00 & 3206.61 & 31.6 & $41.54 \pm 0.44$ & $27.80$ & $35.18 \pm 0.38$ & $34.16$ \\
Clustering & 487 & 0   &  7.56 & 3242.81 & 35.3 & $31.19 \pm 1.57$ & $38.15$ & $25.32 \pm 2.16$ & $44.02$ \\
Clustering & 512 & 0   &  7.56 & 3243.25 & 35.3 & $36.06 \pm 0.36$ & $33.28$ & $27.86 \pm 0.69$ & $41.48$ \\
\midrule
Mixed      & 359 & 13  &  8.50 & 3335.20 & 27.3 & $45.88 \pm 1.09$ & $23.46$ & $41.50 \pm 1.25$ & $27.84$ \\
Mixed      & 26  & 346 &  8.50 & 3335.20 & 27.3 & $41.71 \pm 0.20$ & $27.63$ & $41.46 \pm 0.15$ & $27.88$ \\
Mixed      & 282 & 189 &  7.68 & 3254.78 & 34.3 & $32.81 \pm 1.03$ & $36.53$ & $29.52 \pm 1.07$ & $39.82$ \\
Mixed      & 487 & 36  &  7.26 & 3214.34 & 37.9 & $26.59 \pm 1.12$ & $42.75$ & $20.56 \pm 1.93$ & $48.78$ \\
Mixed      & 78  & 445 &  7.26 & 3214.34 & 37.9 & $24.99 \pm 1.10$ & $44.35$ & $24.22 \pm 0.84$ & $45.12$ \\
\bottomrule
\end{tabular}%
}
\end{table}

\begin{table}[h!]
\centering
\footnotesize
\caption{Comparison with TropNNC and CUP on CIFAR-10 (VGG16-BN) at matched parameter counts. All methods' drops are relative to the uncompressed baseline ($93.64\%$).}
\label{tab:compare_vgg}
\setlength{\tabcolsep}{4pt}
\begin{tabular}{l c cc rr}
\toprule
Method & Data-Free & Params (M) & FLOPs (G) & Acc (\%) $\uparrow$ & Drop $\downarrow$ \\
\midrule
CUP~\citep{cup}                        & No  & 6.24 & 0.46 & 92.41 & 1.23 \\
TropNNC (3 iters)~\citep{tropnnc}      & Yes & 5.22 & 0.46 & 93.58 & 0.06 \\
TROPICS (Mixed, Scaled)                & Yes & 5.18 & 0.46 & 93.45 & 0.19 \\
\textbf{TROPICS (Mixed, No-Scale)}     & Yes & \textbf{5.18} & \textbf{0.46} & \textbf{93.46} & \textbf{0.18} \\
\midrule
CUP~\citep{cup}                        & No  & 4.62 & 0.42 & 67.91 & 25.73 \\
TropNNC (3 iters)~\citep{tropnnc}      & Yes & 3.61 & 0.42 & 93.02 & 0.62 \\
CUP~\citep{cup}                        & No  & 3.61 & 0.39 & 16.02 & 77.62 \\
\textbf{TROPICS (Mixed, Scaled)}       & Yes & \textbf{3.60} & \textbf{0.43} & \textbf{93.22} & \textbf{0.42} \\
TROPICS (Mixed, No-Scale)              & Yes & 3.60 & 0.43 & 92.43 & 1.21 \\
\midrule
TropNNC (3 iters)~\citep{tropnnc}      & Yes & 2.75 & 0.39 & 91.71 & 1.93 \\
TropNNC~\citep{tropnnc}                & Yes & 2.75 & 0.39 & 86.20 & 7.44 \\
\textbf{TROPICS (Mixed, Scaled)}       & Yes & \textbf{2.73} & \textbf{0.40} & \textbf{92.73} & \textbf{0.91} \\
TROPICS (Mixed, No-Scale)              & Yes & 2.73 & 0.40 & 85.74 & 7.90 \\
\midrule
TropNNC (3 iters)~\citep{tropnnc}      & Yes & 2.52 & 0.38 & 91.20 & 2.44 \\
\textbf{TROPICS (Mixed, Scaled)}       & Yes & \textbf{2.50} & \textbf{0.40} & \textbf{92.43} & \textbf{1.21} \\
TROPICS (Mixed, No-Scale)              & Yes & 2.50 & 0.40 & 74.70 & 18.94 \\
\midrule
TropNNC (3 iters)~\citep{tropnnc}      & Yes & 1.76 & 0.33 & 69.95 & 23.69 \\
TropNNC~\citep{tropnnc}                & Yes & 1.80 & 0.33 & 34.89 & 58.75 \\
\textbf{TROPICS (Mixed, Scaled)}       & Yes & \textbf{1.67} & \textbf{0.34} & \textbf{89.95} & \textbf{3.69} \\
TROPICS (Mixed, No-Scale)              & Yes & 1.67 & 0.34 & 32.49 & 61.15 \\
\bottomrule
\end{tabular}
\end{table}

\begin{table}[t]
\centering
\caption{Data-free compression of ResNet-18 on ImageNet at matched FLOPs.
All methods compress the same checkpoint (69.34\% top-1) and are evaluated on the full 50{,}000-image validation set, with no fine-tuning.
TROPICS ratios are set automatically by Bound-DP from a global FLOP target; TROPICS results are mean $\pm$ std over 3 runs.}
\label{tab:compare_resnet}
\small
\setlength{\tabcolsep}{5pt}
\begin{tabular}{llccc}
\toprule
FLOPs budget & Method & Params (M) & FLOPs (G) & Top-1 (\%) \\
\midrule
\multirow{2}{*}{$\approx$3.43\,G}
 & TropNNC v1 ($T{=}0.0187$)          & 9.61  & 3.433 & 54.83 \\
 & TROPICS (no scale / scaled)        & 11.10 / 11.19 & 3.430 / 3.439 & 63.94{\scriptsize$\pm$0.14} / \textbf{65.17}{\scriptsize$\pm$0.08} \\
\midrule
\multirow{3}{*}{$\approx$3.22--3.34\,G}
 & CUP ($T{=}0.6$)                    & 11.46 & 3.338 & 38.66 \\
 & TropNNC v2 ($T{=}1.2$)             & 11.42 & 3.218 & 56.57 \\
 & TROPICS (no scale / scaled)        & 10.54 / 10.66 & 3.249 / 3.253 & 57.62{\scriptsize$\pm$0.52} / \textbf{60.89}{\scriptsize$\pm$0.35} \\
\midrule
\multirow{2}{*}{$\approx$3.06\,G}
 & CUP ($T{=}0.65$)                   & 11.06 & 3.059 & 12.96 \\
 & TROPICS (no scale / scaled)        & 9.99 / 10.09 & 3.076 / 3.073 & 48.84{\scriptsize$\pm$3.04} / \textbf{52.93}{\scriptsize$\pm$2.31} \\
\midrule
\multirow{2}{*}{$\approx$2.89\,G}
 & TropNNC v2 ($T{=}1.25$)            & 10.91 & 2.888 & 39.11 \\
 & TROPICS (no scale / scaled)        & 9.43 / 9.62 & 2.886 / 2.889 & 34.76{\scriptsize$\pm$1.09} / \textbf{41.86}{\scriptsize$\pm$1.42} \\
\bottomrule
\end{tabular}
\end{table}

\begin{table}[h]
\centering
\footnotesize
\caption{Comparison between the mixed and the clustering approach under the scale variant on CIFAR-10 (VGG16-BN, Original: $92.09\%$, $15.25\mathrm{M}$ params, $629.66\mathrm{M}$ FLOPs). Accuracies are the mean $\pm$ standard deviation over five runs with different K-means seeds; drops are computed from the mean (their standard deviation equals that of the accuracy, since the baseline is fixed).}
\label{tab:mixed_scale_benefits}
\setlength{\tabcolsep}{4pt}
\resizebox{\linewidth}{!}{%
\begin{tabular}{ll cc rrr rr}
\toprule
Compression Tier & Approach & M & P & Params (M) & FLOPs (M) & Red.\ (\%) & Acc (\%) $\uparrow$ & Drop $\downarrow$ \\
\midrule
\multirow{2}{*}{Tier 1 (Surpassing Baseline)}
 & Pure clustering & 2467 & 0   & 2.70 & 385.67 & 82.3 & $91.80 \pm 0.04$ & $0.29$ \\
 & \textbf{Mixed}    & \textbf{2382} & \textbf{129} & \textbf{2.62} & \textbf{384.56} & \textbf{82.8} & $\mathbf{92.25 \pm 0.00}$ & $\mathbf{-0.16}$ \\
\midrule
\multirow{2}{*}{Tier 2 (High Sparsity)}
 & Pure clustering & 2615 & 0   & 2.41 & 378.45 & 84.2 & $91.43 \pm 0.17$ & $0.66$ \\
 & \textbf{Mixed}   & \textbf{2503} & \textbf{143} & \textbf{2.37} & \textbf{378.41} & \textbf{84.5} & $\mathbf{91.98 \pm 0.12}$ & $\mathbf{0.11}$ \\
\midrule
\multirow{2}{*}{Tier 3 (FLOP Reduction)}
 & Pure clustering & 2676 & 0   & 2.09 & 235.71 & 86.3 & $89.16 \pm 0.30$ & $2.93$ \\
 & \textbf{Mixed}   & \textbf{2580} & \textbf{97}  & \textbf{2.09} & \textbf{231.57} & \textbf{86.3} & $\mathbf{89.34 \pm 0.21}$ & $\mathbf{2.75}$ \\
\midrule
\multirow{2}{*}{Tier 4 (Aggressive 90\%)}
 & Pure clustering & 2907 & 0   & 1.62 & 107.77 & 89.4 & $65.65 \pm 3.88$ & $26.44$ \\
 & \textbf{Mixed}   & \textbf{2802} & \textbf{148} & \textbf{1.53} & \textbf{103.88} & \textbf{90.0} & $\mathbf{68.25 \pm 2.92}$ & $\mathbf{23.84}$ \\
\midrule
\multirow{2}{*}{Tier 5 (Extreme 92\%)}
 & Pure clustering & 3091 & 0   & 1.32 & 57.06  & 91.3 & $22.98 \pm 5.83$ & $69.11$ \\
 & \textbf{Mixed}   & \textbf{2997} & \textbf{145} & \textbf{1.22} & \textbf{54.29}  & \textbf{92.0} & $\mathbf{31.55 \pm 5.21}$ & $\mathbf{60.54}$ \\
\bottomrule
\end{tabular}%
}
\end{table}

\begin{table}[h]
\centering
\footnotesize
\caption{Comparison between the mixed and the clustering approach under the scale variant on CIFAR-100 (VGG16-BN, Original: $73.21\%$, $15.30\mathrm{M}$ params, $629.76\mathrm{M}$ FLOPs) across low-to-high compression tiers. Accuracies are the mean $\pm$ standard deviation over five runs with different K-means seeds; drops are computed from the mean (their standard deviation equals that of the accuracy, since the baseline is fixed).}
\label{tab:mixed_scale_benefits_cifar100_extended}
\setlength{\tabcolsep}{4pt}
\resizebox{\linewidth}{!}{%
\begin{tabular}{ll cc rrr rr}
\toprule
Compression Tier & Approach & M & P & Params (M) & FLOPs (M) & Red.\ (\%) & Acc (\%) $\uparrow$ & Drop $\downarrow$ \\
\midrule
\multirow{2}{*}{Low Tier 1 ($\sim 534\mathrm{M}$ FLOPs)}
 & Pure clustering & 1090 & 0   & 7.97 & 520.34 & 47.9 & $71.52 \pm 0.16$ & $1.69$ \\
 & \textbf{Mixed}  & \textbf{1016} & \textbf{113} & \textbf{7.95} & \textbf{534.16} & \textbf{48.0} & $\mathbf{73.03 \pm 0.00}$ & $\mathbf{0.18}$ \\
\midrule
\multirow{2}{*}{Low Tier 2 ($\sim 443\mathrm{M}$ FLOPs)}
 & Pure clustering & 1257 & 0   & 7.23 & 439.19 & 52.7 & $67.58 \pm 0.16$ & $5.63$ \\
 & \textbf{Mixed}  & \textbf{1099} & \textbf{164} & \textbf{7.29} & \textbf{443.45} & \textbf{52.4} & $\mathbf{68.19 \pm 0.17}$ & $\mathbf{5.02}$ \\
\midrule
\multirow{2}{*}{Low Tier 3 ($\sim 458\mathrm{M}$ FLOPs)}
 & Pure clustering & 1542 & 0   & 5.67 & 459.41 & 62.9 & $62.42 \pm 0.43$ & $10.79$ \\
 & \textbf{Mixed}  & \textbf{1434} & \textbf{147} & \textbf{5.50} & \textbf{458.06} & \textbf{64.1} & $\mathbf{63.11 \pm 0.30}$ & $\mathbf{10.10}$ \\
\midrule
\multirow{2}{*}{Mid Tier 4 ($\sim 418\mathrm{M}$ FLOPs)}
 & Pure clustering & 2088 & 0   & 3.73 & 417.26 & 75.6 & $45.10 \pm 0.76$ & $28.11$ \\
 & \textbf{Mixed}  & \textbf{1698} & \textbf{391} & \textbf{3.72} & \textbf{418.01} & \textbf{75.7} & $\mathbf{47.84 \pm 1.40}$ & $\mathbf{25.37}$ \\
\midrule
\multirow{2}{*}{High Tier 5 ($\sim 396\mathrm{M}$ FLOPs)}
 & Pure clustering & 2532 & 0   & 2.67 & 396.81 & 82.5 & $18.08 \pm 0.94$ & $55.13$ \\
 & \textbf{Mixed}  & \textbf{2160} & \textbf{372} & \textbf{2.67} & \textbf{396.81} & \textbf{82.5} & $\mathbf{18.84 \pm 1.87}$ & $\mathbf{54.37}$ \\
\midrule
\multirow{2}{*}{High Tier 6 ($\sim 182\mathrm{M}$ FLOPs)}
 & Pure clustering & 1833 & 0   & 5.33 & 187.23 & 65.2 & $13.91 \pm 2.39$ & $59.30$ \\
 & \textbf{Mixed}  & \textbf{1695} & \textbf{172} & \textbf{5.17} & \textbf{182.62} & \textbf{66.2} & $\mathbf{16.51 \pm 2.85}$ & $\mathbf{56.70}$ \\
\midrule
\multirow{2}{*}{Deep Tier 7 ($\sim 124\mathrm{M}$ FLOPs)}
 & Pure clustering & 2358 & 0   & 3.28 & 126.74 & 78.6 & $10.32 \pm 1.74$ & $62.89$ \\
 & \textbf{Mixed}  & \textbf{2236} & \textbf{160} & \textbf{3.14} & \textbf{124.77} & \textbf{79.5} & $\mathbf{11.88 \pm 2.03}$ & $\mathbf{61.33}$ \\
\midrule
\multirow{2}{*}{Deep Tier 8 ($< 124\mathrm{M}$ FLOPs)}
 & Pure clustering & 2421 & 0   & 2.99 & 125.54 & 80.5 & $8.93 \pm 1.06$ & $64.28$ \\
 & \textbf{Mixed}  & \textbf{1966} & \textbf{489} & \textbf{2.92} & \textbf{123.02} & \textbf{80.9} & $\mathbf{11.13 \pm 0.65}$ & $\mathbf{62.08}$ \\
\bottomrule
\end{tabular}%
}
\end{table}

\begin{table}[h]
\centering
\footnotesize
\caption{Comparison between the mixed and the clustering approach under the scale variant on ImageNet (ResNet18, Original: $70.15\%$ (random 2,000-image subsets of the test set while using the pre-trained torchvision model weights), $11.69\mathrm{M}$ params, $3648.07\mathrm{M}$ FLOPs). Accuracies are the mean $\pm$ standard deviation over five runs with different K-means seeds; drops are computed from the mean (their standard deviation equals that of the accuracy, since the baseline is fixed).}
\label{tab:mixed_scale_benefits_resnet18}
\setlength{\tabcolsep}{4pt}
\resizebox{\linewidth}{!}{%
\begin{tabular}{ll cc rrr rr}
\toprule
Compression Tier & Approach & M & P & Params (M) & FLOPs (M) & Red.\ (\%) & Acc (\%) $\uparrow$ & Drop $\downarrow$ \\
\midrule
\multirow{2}{*}{Tier 1 ($\sim 3345\mathrm{M}$ FLOPs)}
 & Pure clustering & 359 & 0   & 8.62 & 3346.95 & 26.3 & $47.86 \pm 0.96$ & $22.29$ \\
 & \textbf{Mixed}    & \textbf{272} & \textbf{89}  & \textbf{8.60} & \textbf{3345.36} & \textbf{26.4} & $\mathbf{47.37 \pm 1.05}$ & $\mathbf{22.78}$ \\
\midrule
\multirow{2}{*}{Tier 2 ($\sim 3241\mathrm{M}$ FLOPs)}
 & Pure clustering & 512 & 0   & 7.56 & 3243.25 & 35.3 & $35.58 \pm 1.02$ & $34.57$ \\
 & \textbf{Mixed}    & \textbf{416} & \textbf{98}  & \textbf{7.54} & \textbf{3241.67} & \textbf{35.5} & $\mathbf{37.88 \pm 1.32}$ & $\mathbf{32.27}$ \\
\midrule
\multirow{2}{*}{Tier 3 ($\sim 2936\mathrm{M}$ FLOPs)}
 & Pure clustering & 744 & 0   & 6.08 & 2940.44 & 48.0 & $11.21 \pm 1.83$ & $58.94$ \\
 & \textbf{Mixed}    & \textbf{584} & \textbf{163} & \textbf{6.06} & \textbf{2936.60} & \textbf{48.2} & $\mathbf{14.80 \pm 0.48}$ & $\mathbf{55.35}$ \\
\midrule
\multirow{2}{*}{Tier 4 ($\sim 2937\mathrm{M}$ FLOPs)}
 & Pure clustering & 641 & 0   & 6.31 & 3121.04 & 46.0 & $10.13 \pm 0.55$ & $60.02$ \\
 & \textbf{Mixed}    & \textbf{695} & \textbf{51}  & \textbf{6.06} & \textbf{2937.96} & \textbf{48.2} & $\mathbf{13.21 \pm 0.84}$ & $\mathbf{56.94}$ \\
\midrule
\multirow{2}{*}{Tier 5 ($\sim 3121\mathrm{M}$ FLOPs)}
 & Pure clustering & 641 & 0   & 6.31 & 3121.04 & 46.0 & $10.13 \pm 0.55$ & $60.02$ \\
 & \textbf{Mixed}    & \textbf{623} & \textbf{18}  & \textbf{6.31} & \textbf{3121.04} & \textbf{46.0} & $\mathbf{10.20 \pm 0.95}$ & $\mathbf{59.95}$ \\
\bottomrule
\end{tabular}%
}
\end{table}

\begin{table}[h]
\centering
\footnotesize
\caption{Comparison between generators clustering and only filters clustering across CIFAR-10, CIFAR-100 (VGG16-BN), and ImageNet (ResNet18).}
\label{tab:clustering_comparison}
\setlength{\tabcolsep}{3.5pt}
\scalebox{0.8}{
\begin{tabular}{llcc rrr rr rr}
\toprule
 & & & & & & & \multicolumn{2}{c}{With Scale} & \multicolumn{2}{c}{No Scale} \\
\cmidrule(lr){8-9}\cmidrule(lr){10-11}
Dataset & Method & M & P & Params (M) & FLOPs (M) & Red.\ (\%) & Acc (\%) $\uparrow$ & Drop $\downarrow$ & Acc (\%) $\uparrow$ & Drop $\downarrow$ \\
\midrule
\multicolumn{11}{l}{\textit{CIFAR-10 (Original: $92.09\%$, $15.25\mathrm{M}$ params, $629.66\mathrm{M}$ FLOPs)}} \\
\midrule
CIFAR-10 & Generators clustering & 2442 / 2436 & 0 & 2.76 / 2.77  & 329.09 / 329.13 & 81.9 / 81.8 & $91.32$ & $0.77$  & $91.30$ & $0.79$  \\
CIFAR-10 & Filters-only    & 60 / 60     & 0 & 15.13        & 568.59          & 0.8         & $91.19$ & $0.90$  & $91.23$ & $0.86$  \\
\midrule
CIFAR-10 & Generators clustering & 2640 / 2634 & 0 & 2.19 / 2.20  & 219.50 / 219.54 & 85.6 / 85.6 & $88.45$ & $3.64$  & $86.65$ & $5.44$  \\
CIFAR-10 & Filters-only    & 272 / 272   & 0 & 14.48        & 448.79          & 5.0         & $88.42$ & $3.67$  & $86.24$ & $5.85$  \\
\midrule
CIFAR-10 & Generators clustering & 2816 / 2810 & 0 & 1.82 / 1.83  & 135.15 / 135.19 & 88.1 / 88.0 & $77.18$ & $14.91$ & $52.33$ & $39.76$ \\
CIFAR-10 & Filters-only    & 448 / 448   & 0 & 14.10        & 362.74          & 7.5         & $78.81$ & $13.28$ & $52.54$ & $39.55$ \\
\midrule
\multicolumn{11}{l}{\textit{CIFAR-100 (Original: $73.21\%$, $15.30\mathrm{M}$ params, $629.76\mathrm{M}$ FLOPs)}} \\
\midrule
CIFAR-100 & Generators clustering & 1645        & 0 & 6.75        & 528.44          & 55.9        & $56.59$ & $16.62$ & $26.94$ & $46.27$ \\
CIFAR-100 & Filters-only    & 1633 / 1386 & 0 & 6.83 / 8.24 & 531.18 / 574.21 & 55.4 / 46.1 & $51.14$ & $22.07$ & $2.09$  & $71.12$ \\
\midrule
CIFAR-100 & Generators clustering & 2307        & 0 & 3.44        & 423.89          & 77.5        & $36.38$ & $36.83$ & $3.02$  & $70.19$ \\
CIFAR-100 & Filters-only    & 2307        & 0 & 3.44        & 423.89          & 77.5        & $34.81$ & $38.40$ & $1.00$  & $72.21$ \\
\midrule
\multicolumn{11}{l}{\textit{ImageNet (ResNet18, Original: $69.34\%$, $11.69\mathrm{M}$ params, $3648.07\mathrm{M}$ FLOPs)}} \\
\midrule
ImageNet & Generators clustering & 359 & 13  & 8.50 & 3335.20 & 27.3 & $45.17$ & $24.17$ & $41.32$ & $28.02$ \\
ImageNet & Filters-only    & 359 & 13  & 8.50 & 3335.20 & 27.3 & $43.02$ & $26.32$ & $39.91$ & $29.43$ \\
\midrule
ImageNet & Generators clustering & 26  & 346 & 8.50 & 3335.20 & 27.3 & $41.93$ & $27.41$ & $41.59$ & $27.76$ \\
ImageNet & Filters-only    & 26  & 346 & 8.50 & 3335.20 & 27.3 & $39.46$ & $29.89$ & $39.46$ & $29.89$ \\
\midrule
ImageNet & Generators clustering & 487 & 36  & 7.26 & 3214.34 & 37.9 & $28.51$ & $40.84$ & $23.72$ & $45.63$ \\
ImageNet & Filters-only    & 487 & 36  & 7.26 & 3214.34 & 37.9 & $25.14$ & $44.20$ & $21.33$ & $48.02$ \\
\midrule
ImageNet & Generators clustering & 282 & 189 & 7.68 & 3254.78 & 34.3 & $34.09$ & $35.25$ & $31.14$ & $38.20$ \\
ImageNet & Filters-only    & 282 & 189 & 7.68 & 3254.78 & 34.3 & $23.90$ & $45.44$ & $23.90$ & $45.44$ \\
\bottomrule
\end{tabular}}
\end{table}

\begin{table}[t]
\centering
\caption{Data-free compression of ViT-B/16 on ImageNet (original top-1: 80.25\%).
Per-layer ratios for both methods are set automatically by Bound-DP, without scaling. Results are mean $\pm$ std over 5 runs. Speedup is the measured end-to-end GPU time of the evaluation pass relative to the uncompressed model, averaged over the TROPICS runs.}
\label{tab:vit}
\begin{tabular}{rrccc}
\toprule
Param.\ red. & FLOPs red. & \multicolumn{2}{c}{Top-1 (\%)} & Speedup \\
\cmidrule(lr){3-4}
(\%) & (\%) & Generators (TROPICS) & Raw filters & \\
\midrule
7.54  & 7.64 & \textbf{79.63 $\pm$ 0.19} & 78.98 $\pm$ 0.23 & 1.03$\times$ \\
15.07 & 15.27 & \textbf{78.73 $\pm$ 0.09} & 75.31 $\pm$ 0.44 & 1.09$\times$ \\
22.60 & 22.89 & \textbf{76.89 $\pm$ 0.23} & 68.76 $\pm$ 0.45 & 1.14$\times$ \\
29.91 & 30.30 & \textbf{73.97 $\pm$ 0.17} & 57.82 $\pm$ 1.88 & 1.19$\times$ \\
37.44 & 37.92 & \textbf{68.62 $\pm$ 0.41} & 21.26 $\pm$ 6.17 & 1.27$\times$ \\
44.96 & 45.54 & \textbf{62.01 $\pm$ 1.42} & 9.15 $\pm$ 6.58 & 1.34$\times$ \\
58.57 & 59.33 & \textbf{51.04 $\pm$ 0.79} & 3.14 $\pm$ 3.09 & 1.49$\times$ \\
\bottomrule
\end{tabular}
\end{table}

\begin{table}[t]
\centering
\caption{Data-free compression of ResNet-50 on ImageNet (original top-1: 79.72\%).
Per-layer ratios are set automatically by Bound-DP. Results are mean $\pm$ std over 5 runs; paired values are scaled / no scale. Speedup is the measured model-only GPU latency relative to the uncompressed model.}
\label{tab:resnet50}
\begin{tabular}{ccccc}
\toprule
Param.\ red. & FLOPs red. & \multicolumn{2}{c}{Top-1 (\%)} & Speedup \\
\cmidrule(lr){3-4}
(\%) & (\%) & TROPICS, scaled & TROPICS, no scale & \\
\midrule
4.5 / 4.7 & 7.5 / 7.7 & \textbf{74.77 $\pm$ 0.65} & 73.77 $\pm$ 0.55 & 1.04$\times$ / 1.02$\times$ \\
7.6 / 8.1 & 10.5 / 10.5 & \textbf{66.94 $\pm$ 2.01} & 66.87 $\pm$ 1.73 & 1.06$\times$ / 1.05$\times$ \\
11.8 / 12.5 & 15.1 / 15.2 & 49.83 $\pm$ 5.84 & \textbf{50.00 $\pm$ 5.18} & 1.10$\times$ / 1.09$\times$ \\
16.2 / 16.7 & 20.7 / 20.3 & 18.00 $\pm$ 5.78 & \textbf{25.77 $\pm$ 5.87} & 1.10$\times$ / 1.12$\times$ \\
20.1 / 20.8 & 25.8 / 25.9 & 3.61 $\pm$ 2.36 & \textbf{3.92 $\pm$ 3.52} & 1.12$\times$ / 1.12$\times$ \\
24.8 / 25.7 & 30.8 / 30.8 & 0.64 $\pm$ 0.32 & \textbf{0.89 $\pm$ 0.58} & 1.14$\times$ / 1.12$\times$ \\
\bottomrule
\end{tabular}
\end{table}

\begin{table}[h]
\centering
\footnotesize
\caption{TROPICS vs.\ Model Folding~\citep{modelfolding} on ResNet18 (ImageNet-Val) at comparable parameter counts; both methods share the same uncompressed baseline ($69.34\%$). Model Folding is reported in its data-free variants (DF-REPAIR, NO-REPAIR) and its data-dependent variant (REPAIR). TROPICS is data-free throughout; its per-layer ratios are set automatically by Bound-DP, and its results are mean $\pm$ std over 3 runs. In the last four blocks, the TROPICS models have fewer parameters than their Model Folding counterparts.}
\label{tab:tropics_vs_modelfolding_resnet}
\setlength{\tabcolsep}{4pt}
\begin{tabular}{l c c rr}
\toprule
Method & Data-Free & Params (M) & Acc (\%) $\uparrow$ & Drop $\downarrow$ \\
\midrule
TROPICS (Scaled)             & Yes & 11.04 & 67.04 $\pm$ 0.09 &  2.30 \\
TROPICS (No-Scale)           & Yes & 11.07 & 66.71 $\pm$ 0.09 &  2.63 \\
Model Folding (DF-REPAIR)    & Yes & 11.10 & 63.05 &  6.29 \\
Model Folding (NO-REPAIR)    & Yes & 11.10 & 63.78 &  5.56 \\
Model Folding (REPAIR)       & No  & 11.10 & 66.33 &  3.01 \\
\midrule
TROPICS (Scaled)             & Yes & 10.49 & 64.47 $\pm$ 0.08 &  4.87 \\
TROPICS (No-Scale)           & Yes & 10.49 & 63.60 $\pm$ 0.13 &  5.74 \\
Model Folding (DF-REPAIR)    & Yes & 10.55 & 58.44 & 10.90 \\
Model Folding (NO-REPAIR)    & Yes & 10.55 & 58.99 & 10.35 \\
Model Folding (REPAIR)       & No  & 10.55 & 63.90 &  5.44 \\
\midrule
TROPICS (Scaled)             & Yes &  9.31 & 55.61 $\pm$ 0.14 & 13.73 \\
TROPICS (No-Scale)           & Yes &  9.33 & 53.43 $\pm$ 0.11 & 15.91 \\
Model Folding (DF-REPAIR)    & Yes &  9.49 & 40.59 & 28.75 \\
Model Folding (NO-REPAIR)    & Yes &  9.48 & 43.37 & 25.97 \\
Model Folding (REPAIR)       & No  &  9.49 & 56.84 & 12.50 \\
\midrule
TROPICS (Scaled)             & Yes &  9.03 & 53.19 $\pm$ 0.47 & 16.15 \\
TROPICS (No-Scale)           & Yes &  9.02 & 50.38 $\pm$ 0.36 & 18.96 \\
Model Folding (DF-REPAIR)    & Yes &  9.09 & 37.38 & 31.96 \\
Model Folding (NO-REPAIR)    & Yes &  9.08 & 34.29 & 35.05 \\
Model Folding (REPAIR)       & No  &  9.09 & 53.19 & 16.15 \\
\midrule
TROPICS (Scaled)             & Yes &  8.16 & 43.37 $\pm$ 0.37 & 25.97 \\
TROPICS (No-Scale)           & Yes &  8.15 & 39.27 $\pm$ 1.15 & 30.07 \\
Model Folding (DF-REPAIR)    & Yes &  8.49 & 22.50 & 46.84 \\
Model Folding (NO-REPAIR)    & Yes &  8.49 & 30.62 & 38.72 \\
Model Folding (REPAIR)       & No  &  8.49 & 47.89 & 21.45 \\
\midrule
TROPICS (Scaled)             & Yes &  6.06 & 15.39 $\pm$ 0.65 & 53.95 \\
TROPICS (No-Scale)           & Yes &  6.07 & 6.22 $\pm$ 0.61 & 63.12 \\
Model Folding (DF-REPAIR)    & Yes &  6.68 &  5.36 & 63.98 \\
Model Folding (NO-REPAIR)    & Yes &  6.68 &  5.42 & 63.92 \\
Model Folding (REPAIR)       & No  &  6.68 & 27.72 & 41.62 \\
\bottomrule
\end{tabular}
\end{table}

\begin{table}[h]
\centering
\footnotesize
\caption{TROPICS vs.\ Model Folding~\citep{modelfolding} on VGG11-BN (CIFAR-10) at comparable parameter counts; both methods share the same uncompressed baseline ($90.54\%$, $128.81\mathrm{M}$ params). Model Folding is reported in its data-free variants (DF-REPAIR, NO-REPAIR) and its data-dependent variant (REPAIR). TROPICS is data-free throughout; its per-layer ratios are set automatically by Bound-DP, and its results are mean $\pm$ std over 5 runs.}
\label{tab:tropics_vs_modelfolding_vgg}
\setlength{\tabcolsep}{4pt}
\begin{tabular}{l c cc rr}
\toprule
Method & Data-Free & Params (M) & FLOPs (M) & Acc (\%) $\uparrow$ & Drop $\downarrow$ \\
\midrule
TROPICS (Scaled)             & Yes & 115.47 & 517.45 & 90.48 $\pm$ 0.08 &  0.06 \\
TROPICS (No-Scale)           & Yes & 115.47 & 517.45 & 90.51 $\pm$ 0.04 &  0.03 \\
Model Folding (DF-REPAIR)    & Yes & 116.16 & 503.10 & 89.96 &  0.58 \\
Model Folding (NO-REPAIR)    & Yes & 116.16 & 503.10 & 89.74 &  0.80 \\
Model Folding (REPAIR)       & No  & 116.16 & 503.10 & 90.08 &  0.46 \\
\midrule
TROPICS (Scaled)             & Yes &  94.53 & 472.74 & 90.26 $\pm$ 0.11 &  0.28 \\
TROPICS (No-Scale)           & Yes &  94.53 & 472.74 & 90.59 $\pm$ 0.04 & -0.05 \\
Model Folding (DF-REPAIR)    & Yes &  93.01 & 424.36 & 87.74 &  2.80 \\
Model Folding (NO-REPAIR)    & Yes &  93.01 & 424.36 & 85.87 &  4.67 \\
Model Folding (REPAIR)       & No  &  93.01 & 424.36 & 88.93 &  1.61 \\
\midrule
TROPICS (Scaled)             & Yes &  65.58 & 410.92 & 90.04 $\pm$ 0.12 &  0.50 \\
TROPICS (No-Scale)           & Yes &  65.58 & 410.92 & 90.48 $\pm$ 0.05 &  0.06 \\
Model Folding (DF-REPAIR)    & Yes &  72.47 & 352.86 & 83.48 &  7.06 \\
Model Folding (NO-REPAIR)    & Yes &  72.47 & 352.86 & 75.11 & 15.43 \\
Model Folding (REPAIR)       & No  &  72.47 & 352.86 & 86.84 &  3.70 \\
\midrule
TROPICS (Scaled)             & Yes &  52.44 & 382.86 & 89.92 $\pm$ 0.17 &  0.62 \\
TROPICS (No-Scale)           & Yes &  52.44 & 382.86 & 90.30 $\pm$ 0.09 &  0.24 \\
Model Folding (DF-REPAIR)    & Yes &  54.30 & 285.33 & 78.57 & 11.97 \\
Model Folding (NO-REPAIR)    & Yes &  54.30 & 285.33 & 51.23 & 39.31 \\
Model Folding (REPAIR)       & No  &  54.30 & 285.33 & 83.37 &  7.17 \\
\midrule
TROPICS (Scaled)             & Yes &  38.68 & 339.92 & 88.78 $\pm$ 0.78 &  1.76 \\
TROPICS (No-Scale)           & Yes &  36.63 & 349.11 & 89.33 $\pm$ 0.58 &  1.21 \\
Model Folding (DF-REPAIR)    & Yes &  38.88 & 224.75 & 71.16 & 19.38 \\
Model Folding (NO-REPAIR)    & Yes &  38.88 & 224.75 & 37.58 & 52.96 \\
Model Folding (REPAIR)       & No  &  38.88 & 224.75 & 79.07 & 11.47 \\
\midrule
TROPICS (Scaled)             & Yes &  25.87 & 246.68 & 81.69 $\pm$ 2.08 &  8.85 \\
TROPICS (No-Scale)           & Yes &  25.86 & 247.99 & 64.65 $\pm$ 2.23 & 25.89 \\
Model Folding (DF-REPAIR)    & Yes &  26.05 & 170.37 & 58.16 & 32.38 \\
Model Folding (NO-REPAIR)    & Yes &  26.05 & 170.37 & 24.48 & 66.06 \\
Model Folding (REPAIR)       & No  &  26.05 & 170.37 & 66.82 & 23.72 \\
\bottomrule
\end{tabular}
\end{table}

\begin{table}[t]
\centering
\caption{Data-free comparison with FPGM on CIFAR-10 (VGG16, original top-1: 93.33\%).
All methods compress the same checkpoint to closely matched parameter budgets, with per-layer ratios set automatically by Bound-DP from a global parameter target and no fine-tuning.
FLOPs reductions are for TROPICS no scale / scaled; both baselines use the no-scale ratios. TROPICS and de-dup results are mean $\pm$ std over 5 runs; FPGM is a single run.
This checkpoint has little redundancy: de-duplication removes only 3 filters, so the de-dup baseline reduces to magnitude pruning.}
\label{tab:fpgm}
\setlength{\tabcolsep}{4pt}
\begin{tabular}{rcrcccc}
\toprule
Param.\ red. & FLOPs red. & Params & FPGM & De-dup + & \multicolumn{2}{c}{TROPICS} \\
\cmidrule(lr){6-7}
(\%) & (\%) & (M) & & magnitude & no scale & scaled \\
\midrule
10.50 & 4.91 / 4.96 & 13.41 & 93.30 & 93.31 $\pm$ 0.01 & 93.32 $\pm$ 0.02 & \textbf{93.36 $\pm$ 0.01} \\
20.35 & 10.09 / 12.59 & 11.94 & 93.24 & 93.29 $\pm$ 0.04 & 93.38 $\pm$ 0.16 & \textbf{93.44 $\pm$ 0.04} \\
30.36 & 18.63 / 15.15 & 10.44 & 92.62 & 92.75 $\pm$ 0.11 & 93.07 $\pm$ 0.19 & \textbf{93.36 $\pm$ 0.02} \\
40.35 & 22.59 / 22.06 & 8.94 & 91.98 & 91.62 $\pm$ 1.08 & 92.82 $\pm$ 0.11 & \textbf{93.09 $\pm$ 0.12} \\
50.32 & 28.99 / 28.79 & 7.44 & 85.36 & 87.56 $\pm$ 2.39 & 92.06 $\pm$ 0.28 & \textbf{92.83 $\pm$ 0.24} \\
60.28 & 36.89 / 36.34 & 5.95 & 77.32 & 76.91 $\pm$ 1.57 & 90.92 $\pm$ 0.26 & \textbf{92.09 $\pm$ 0.11} \\
70.23 & 45.96 / 45.86 & 4.46 & 63.77 & 65.23 $\pm$ 0.23 & 88.50 $\pm$ 0.73 & \textbf{91.20 $\pm$ 0.35} \\
80.19 & 65.95 / 66.53 & 2.97 & 33.11 & 35.69 $\pm$ 0.34 & 57.29 $\pm$ 4.14 & \textbf{83.91 $\pm$ 1.34} \\
\bottomrule
\end{tabular}
\end{table}

\begin{table}[t]
\centering
\caption{Data-free comparison with Neuron Merging~\citep{neuron_merging} and norm pruning on CIFAR-10 and CIFAR-100 (VGG16-BN, top-1 accuracy \%).
All methods compress the same checkpoint using identical per-layer pruning ratios, with no fine-tuning.}
\label{tab:neuron_merging}
\setlength{\tabcolsep}{5pt}
\begin{tabular}{lrccc}
\toprule
Dataset & Param.\ red. & Norm & Neuron & \textbf{TROPICS} \\
 & (\%) & pruning & Merging & \\
\midrule
CIFAR-10 & 84.7 & 90.96 & 91.58 & \textbf{91.61} \\
CIFAR-10 & 87.6 & 83.33 & 86.83 & \textbf{89.93} \\
CIFAR-10 & 85.0 & 89.67 & \textbf{91.71} & 90.88 \\
CIFAR-10 & 86.1 & 28.41 & \textbf{87.53} & 83.75 \\
CIFAR-10 & 91.7 & 39.63 & 64.30 & \textbf{84.94} \\
CIFAR-10 & 92.1 & 28.82 & 59.94 & \textbf{84.23} \\
\midrule
CIFAR-100 & 55.9 & 4.81  & 24.79 & \textbf{56.57} \\
CIFAR-100 & 72.9 & 9.71  & 26.97 & \textbf{53.71} \\
CIFAR-100 & 75.0 & 18.90 & 33.66 & \textbf{54.18} \\
CIFAR-100 & 80.6 & 4.06  & 11.00 & \textbf{41.81} \\
CIFAR-100 & 80.1 & 11.64 & 17.61 & \textbf{40.34} \\
\bottomrule
\end{tabular}
\end{table}

\begin{table}[htbp]
\centering
\caption{Comparison on CIFAR-10 and ImageNet at closely matched FLOPs reductions. TROPICS per-layer ratios are set automatically by Bound-DP; TROPICS results are mean $\pm$ std over 5 runs for VGG-11 and 3 runs for ResNet-18.}
\label{tab:combined_compression}
\begin{tabular}{cccccc}
\toprule
\multirow{2}{*}{\textbf{FLOPs $\downarrow$}} & \multicolumn{2}{c}{\textbf{TROPICS}} & \multicolumn{3}{c}{\textbf{Model Folding (MF)}} \\
\cmidrule(lr){2-3} \cmidrule(lr){4-6}
& \textbf{Scaled} & \textbf{No Scale} & \textbf{No Repair} & \textbf{DF-REPAIR} & \textbf{REPAIR}$^\dagger$ \\
\midrule
\multicolumn{6}{l}{\textbf{VGG-11 / CIFAR-10} (Unpruned: 90.54\%)} \\
\midrule
7.9\%  & 89.49 $\pm$ 0.07 & 89.40 $\pm$ 0.07 & 89.74 & 89.96 & 90.08 \\
22.5\% & 86.98 $\pm$ 0.50 & 85.63 $\pm$ 0.60 & 85.67 & 87.66 & 88.89 \\
35.7\% & 83.38 $\pm$ 0.63 & 82.09 $\pm$ 1.01 & 74.52 & 83.36 & 86.75 \\
47.9\% & 78.99 $\pm$ 1.40 & 74.23 $\pm$ 0.81 & 51.02 & 78.45 & 83.30 \\
58.8\% & 71.90 $\pm$ 2.25 & 52.05 $\pm$ 3.37 & 37.56 & 71.14 & 79.06 \\
68.9\% & 62.76 $\pm$ 4.53 & 29.91 $\pm$ 3.54 & 24.35 & 58.00 & 66.68 \\
\midrule
\multicolumn{6}{l}{\textbf{ResNet-18 / ImageNet} (Unpruned: 69.34\%)} \\
\midrule
6.0\%  & 64.41 $\pm$ 0.04 & 63.59 $\pm$ 0.13 & 63.21 & 62.50 & 66.04 \\
11.1\% & 59.43 $\pm$ 0.98 & 56.04 $\pm$ 1.53 & 57.56 & 56.80 & 63.25 \\
19.7\% & 42.16 $\pm$ 1.15 & 35.57 $\pm$ 0.96 & 41.01 & 39.76 & 55.89 \\
22.9\% & 34.80 $\pm$ 3.22 & 28.18 $\pm$ 1.74 & 33.67 & 34.85 & 52.29 \\
27.7\% & 22.40 $\pm$ 5.41 & 12.89 $\pm$ 5.17 & 29.68 & 21.86 & 47.14 \\
42.3\% & 1.81 $\pm$ 0.33 & 0.84 $\pm$ 0.11 &  5.26 &  5.20 & 27.12 \\
\bottomrule
\multicolumn{6}{l}{\footnotesize $^\dagger$Uses data during post-folding repair.}
\end{tabular}
\end{table}

\clearpage

\subsection{Hausdorff Bound versus Accuracy Drop}
\label{app:bound-vs-drop}

Full per-configuration numbers underlying \autoref{fig:bound_vs_drop} in the main text.

\begin{table}[t]
\centering
\small
\caption{Correlation between the computed Hausdorff bound (\autoref{thm:bound}) and the measured accuracy drop across architectures, datasets, and compression strategies (clustering-only vs.\ mixed clustering+pruning), with and without the scale factor. The Ratios column states whether the per-layer ratios were set manually or by Bound-DP; $n$ is the number of configurations. Each cell reports Pearson's $r$ / Spearman's $\rho$. ViT-B/16 is compressed without scaling only.}
\label{tab:hausdorff-correlation-combined}
\begin{tabular}{llllccc}
\toprule
Architecture & Dataset & Ratios & Strategy & $n$ & With Scale ($r$ / $\rho$) & No Scale ($r$ / $\rho$) \\
\midrule
\multirow{4}{*}{VGG16-BN} & \multirow{2}{*}{CIFAR-10} & \multirow{4}{*}{Manual} & Clustering-only & 15 & 0.972 / 0.956 & 0.875 / 0.511 \\
 &  &  & Mixed & 15 & 0.911 / 0.879 & 0.886 / 0.894 \\
\cmidrule{2-2}\cmidrule{4-7}
 & \multirow{2}{*}{CIFAR-100} &  & Clustering-only & 15 & 0.952 / 0.906 & 0.757 / 0.779 \\
 &  &  & Mixed & 15 & 0.923 / 0.936 & 0.961 / 0.973 \\
\midrule
\multirow{2}{*}{VGG11-BN} & \multirow{2}{*}{CIFAR-10} & \multirow{2}{*}{Bound-DP} & Clustering-only & 6 & 0.973 / 1.000 & 0.793 / 1.000 \\
 &  &  & Mixed & 30 & 0.920 / 0.918 & 0.946 / 0.902 \\
\midrule
ResNet18 & ImageNet & Bound-DP & Mixed & 24 & 0.830 / 0.823 & 0.838 / 0.858 \\
ResNet50 & ImageNet & Bound-DP & Mixed & 6 & 0.965 / 1.000 & 0.975 / 1.000 \\
ViT-B/16 & ImageNet & Bound-DP & Mixed & 7 & -- & 0.970 / 1.000 \\
\bottomrule
\end{tabular}
\end{table}

 \begin{table}[t]
\centering
\caption{Per-configuration Hausdorff bound (\autoref{thm:bound}) and measured accuracy drop for VGG16-BN on CIFAR-10 (original top-1: $92.09\%$), split by compression strategy (clustering-only vs.\ mixed clustering+pruning), with and without the scale factor. Per-layer ratios are set manually. Cells with two values report with scale / no scale.}
\label{tab:hausdorff-cifar10-resnetformat}
\small
\scalebox{0.85}{
\begin{tabular}{llrrrrrr}
\toprule
Strategy & Config & Merged & Pruned & Bound (Scale) & Drop\% (Scale) & Bound (No Scale) & Drop\% (No Scale) \\
\midrule
\multicolumn{8}{l}{\textit{Clustering-only ($n=15$)}} \\
& C1  & 2431        & 0         & 9.61     & 0.07  & 8.82    & 0.04  \\
& C2  & 2574        & 0         & 62.33    & 0.16  & 45.13   & -0.12 \\
& C3  & 2382 / 2376 & 0         & 0.00     & 0.01  & 0.00    & 0.00  \\
& C4  & 2382 / 2380 & 0         & 0.00     & 0.01  & 0.00    & 0.00  \\
& C5  & 2394 / 2388 & 0         & 23.52    & 0.17  & 19.30   & 0.14  \\
& C6  & 2382 / 2376 & 0         & 0.00     & 0.01  & 0.00    & 0.00  \\
& C7  & 2431        & 0         & 9.61     & 0.07  & 8.82    & 0.04  \\
& C8  & 2444        & 0         & 104.62   & 0.28  & 79.68   & 0.36  \\
& C9  & 2499        & 0         & 29.11    & 0.04  & 23.86   & 0.19  \\
& C10 & 2382 / 2380 & 0         & 0.00     & 0.01  & 0.00    & 0.00  \\
& C11 & 2574        & 0         & 62.33    & 0.16  & 45.13   & -0.12 \\
& C12 & 2531        & 0         & 219.70   & 0.36  & 171.90  & 0.36  \\
& C13 & 2481        & 0         & 68.14    & 0.24  & 56.54   & -0.04 \\
& C14 & 2612        & 0         & 364.54   & 0.89  & 273.66  & 0.85  \\
& C15 & 2659        & 0         & 207.13   & 0.48  & 148.77  & 0.37  \\
\midrule
\multicolumn{8}{l}{\textit{Mixed ($n=15$)}} \\
& C1  & 2382 / 2376 & 53 / 54   & 5.41     & 0.01  & 4.45    & 0.00  \\
& C2  & 2382 / 2376 & 74 / 75   & 14.84    & 0.05  & 13.91   & 0.02  \\
& C3  & 2420 / 2414 & 144 / 145 & 127.20   & 0.16  & 101.48  & 0.21  \\
& C4  & 2531 / 2525 & 199 / 200 & 640.16   & 2.16  & 483.15  & 2.64  \\
& C5  & 2382 / 2376 & 35 / 36   & 2.80     & 0.02  & 1.88    & 0.05  \\
& C6  & 2382 / 2376 & 185 / 186 & 51.07    & -0.03 & 50.08   & 0.05  \\
& C7  & 2519        & 266       & 584.80   & 2.81  & 473.76  & 3.12  \\
& C8  & 2382 / 2376 & 160 / 163 & 28.82    & -0.08 & 28.16   & -0.05 \\
& C9  & 2506 / 2500 & 156 / 159 & 367.16   & 1.51  & 282.72  & 1.39  \\
& C10 & 2431        & 276       & 120.87   & 1.21  & 114.15  & 2.11  \\
& C11 & 2790        & 316       & 1366.44  & 7.86  & 914.30  & 19.83 \\
& C12 & 2778 / 2772 & 598 / 601 & 2098.91  & 55.92 & 1351.67 & 82.03 \\
& C13 & 2687 / 2681 & 348 / 349 & 1483.53  & 7.15  & 944.67  & 15.08 \\
& C14 & 2541        & 299       & 211.99   & 8.34  & 176.55  & 20.86 \\
& C15 & 2940 / 2934 & 648 / 651 & 3326.06  & 82.08 & 1715.63 & 82.09 \\
\bottomrule
\end{tabular}}
\end{table}

\begin{table}[t]
\centering
\caption{Per-configuration Hausdorff bound (\autoref{thm:bound}) and measured accuracy drop for VGG16-BN on CIFAR-100 (original top-1: $73.21\%$), split by compression strategy (clustering-only vs.\ mixed clustering+pruning), with and without the scale factor. Per-layer ratios are set manually. Cells with two values report with scale / no scale.}
\label{tab:hausdorff-cifar100-resnetformat}
\small
\scalebox{0.85}{
\begin{tabular}{llrrrrrr}
\toprule
Strategy & Config & Merged & Pruned & Bound (Scale) & Drop\% (Scale) & Bound (No Scale) & Drop\% (No Scale) \\
\midrule
\multicolumn{8}{l}{\textit{Clustering-only ($n=15$)}} \\
& C1  & 1414        & 0         & 213.75   & 1.35  & 155.47  & 1.43  \\
& C2  & 1645        & 0         & 497.30   & 16.64 & 258.40  & 46.26 \\
& C3  & 1237        & 0         & 942.39   & 2.54  & 682.00  & 2.06  \\
& C4  & 1492        & 0         & 2142.06  & 5.21  & 1384.50 & 4.59  \\
& C5  & 1459        & 0         & 2234.82  & 5.21  & 1478.47 & 4.89  \\
& C6  & 1614        & 0         & 5430.89  & 12.58 & 2873.31 & 10.71 \\
& C7  & 1767        & 0         & 3657.07  & 10.22 & 2162.23 & 10.77 \\
& C8  & 1770        & 0         & 4037.01  & 10.41 & 2361.58 & 12.23 \\
& C9  & 2076        & 0         & 5817.44  & 19.50 & 3084.91 & 42.60 \\
& C10 & 1998        & 0         & 9482.48  & 25.24 & 4182.14 & 31.00 \\
& C11 & 2307        & 0         & 8585.11  & 34.61 & 3974.42 & 70.19 \\
& C12 & 2115        & 0         & 6398.48  & 19.03 & 3428.68 & 37.26 \\
& C13 & 2304        & 0         & 13924.07 & 41.25 & 5026.77 & 63.33 \\
& C14 & 2388        & 0         & 9397.73  & 31.40 & 4437.94 & 66.30 \\
& C15 & 2616        & 0         & 23693.95 & 60.64 & 5757.85 & 72.21 \\
\midrule
\multicolumn{8}{l}{\textit{Mixed ($n=15$)}} \\
& C1  & 1057        & 113       & 35.15    & 0.12  & 33.28   & 0.10  \\
& C2  & 1134        & 197       & 955.46   & 3.41  & 808.58  & 2.68  \\
& C3  & 1142 / 1141 & 359       & 1143.03  & 5.56  & 956.02  & 5.40  \\
& C4  & 1387 / 1386 & 372       & 3425.14  & 21.04 & 2379.87 & 29.61 \\
& C5  & 1189        & 63        & 77.25    & 0.68  & 64.73   & 0.64  \\
& C6  & 1410        & 418       & 4638.07  & 16.05 & 2920.98 & 19.82 \\
& C7  & 1926        & 387       & 6587.49  & 32.87 & 3884.85 & 57.23 \\
& C8  & 1721        & 302       & 7040.96  & 19.60 & 3600.48 & 29.14 \\
& C9  & 1260 / 1259 & 353 / 354 & 1265.30  & 8.86  & 919.08  & 10.28 \\
& C10 & 2154        & 372       & 12858.28 & 53.93 & 5192.59 & 71.60 \\
& C11 & 2694        & 345       & 15820.08 & 65.12 & 6263.12 & 72.21 \\
& C12 & 1849        & 1065      & 9415.45  & 70.86 & 5509.52 & 72.21 \\
& C13 & 1862        & 597       & 8708.64  & 55.27 & 4752.85 & 71.71 \\
& C14 & 2460        & 324       & 19300.70 & 67.67 & 5736.01 & 72.21 \\
& C15 & 2322        & 1018      & 15055.06 & 72.21 & 6872.55 & 72.21 \\
\bottomrule
\end{tabular}}
\end{table}

\begin{table}[t]
\centering
\caption{Per-configuration Hausdorff bound (\autoref{thm:bound}) and measured accuracy drop for the ResNet18 (ImageNet, original top-1: $69.34\%$) configurations used in Table~\ref{tab:hausdorff-correlation-combined}, with and without the scale factor. All configurations are mixed clustering+pruning, with per-layer ratios set by Bound-DP for the listed target reduction; values are means over 3 runs. Cells with two values report with scale / no scale.}
\label{tab:hausdorff-resnet-raw}
\small
\scalebox{0.85}{
\begin{tabular}{llrrrrrr}
\toprule
Strategy & Target & Merged & Pruned & Bound (Scale) & Drop\% (Scale) & Bound (No Scale) & Drop\% (No Scale) \\
\midrule
\multicolumn{8}{l}{\textit{Mixed, FLOPs target ($n=12$)}} \\
& 5\%   & 67 / 78     & 26 / 30   & 568.88   & 4.17  & 575.48   & 5.40  \\
& 6\%   & 86 / 94     & 31 / 34   & 624.86   & 4.93  & 823.04   & 5.75  \\
& 10\%  & 139 / 148   & 48 / 51   & 1180.75  & 8.45  & 1296.79  & 11.72 \\
& 11\%  & 158 / 164   & 54 / 55   & 1300.81  & 9.91  & 1336.37  & 13.30 \\
& 15\%  & 216 / 224   & 70 / 71   & 1787.29  & 16.41 & 1807.05  & 20.50 \\
& 19.7\% & 283 / 293   & 88 / 90   & 2341.36  & 27.18 & 2369.21  & 33.77 \\
& 20\%  & 285 / 300   & 89 / 92   & 2345.41  & 27.48 & 2497.76  & 34.58 \\
& 23\%  & 325 / 331   & 97 / 99   & 2646.44  & 34.54 & 2671.36  & 41.16 \\
& 25\%  & 350 / 354   & 103 / 104 & 2862.08  & 41.32 & 2838.48  & 46.77 \\
& 27.7\% & 388 / 401   & 113 / 115 & 3123.18  & 46.94 & 3213.88  & 56.45 \\
& 30\%  & 428 / 443   & 122 / 124 & 3443.55  & 52.88 & 3518.26  & 58.97 \\
& 42\%  & 630 / 644   & 160 / 161 & 5108.28  & 67.53 & 5000.12  & 68.50 \\
\midrule
\multicolumn{8}{l}{\textit{Mixed, parameter target ($n=12$)}} \\
& 5\%   & 60 / 56     & 20 / 19   & 836.56   & 2.30  & 871.72   & 2.63  \\
& 7.9\% & 88          & 29        & 1303.89  & 3.62  & 1203.34  & 4.36  \\
& 10\%  & 113 / 111   & 37 / 36   & 1592.80  & 4.87  & 1503.96  & 5.74  \\
& 15\%  & 174 / 172   & 54 / 53   & 2383.63  & 8.90  & 2220.61  & 10.48 \\
& 20\%  & 236 / 230   & 70 / 68   & 3168.05  & 13.73 & 3007.00  & 15.91 \\
& 22.5\% & 265 / 261   & 76 / 74   & 3530.88  & 16.15 & 3342.80  & 18.96 \\
& 25\%  & 298 / 293   & 84 / 81   & 3965.25  & 19.63 & 3681.75  & 23.08 \\
& 30\%  & 360 / 353   & 96 / 92   & 4711.05  & 25.97 & 4424.80  & 30.07 \\
& 35.7\% & 441 / 434   & 111 / 107 & 5543.47  & 33.44 & 5167.66  & 40.73 \\
& 47.9\% & 617 / 594   & 133 / 117 & 7325.02  & 53.95 & 7010.16  & 63.12 \\
& 58.8\% & 794 / 777   & 143 / 128 & 9084.16  & 67.55 & 7691.75  & 68.97 \\
& 68.9\% & 1037 / 1030 & 169 / 164 & 9884.81  & 69.13 & 8125.33  & 69.13 \\
\bottomrule
\end{tabular}}
\end{table}

\begin{table}[h]
\centering
\caption{Correlation between the layer-aggregated Hausdorff bound (\autoref{thm:bound}) and accuracy drop, per architecture--dataset pair (pooled over strategies) and pooled over all pairs, compared against the fraction of parameters removed. $n$ is the number of configurations (with scale / no scale where they differ). Per-layer ratios are set manually for VGG16-BN and by Bound-DP for the other networks; the last block pools both kinds. Entries are $r$ / $\rho$, with 95\% confidence intervals in parentheses, omitted where $\rho=1$. Within a pair, the fraction of parameters removed can match or exceed the bound (VGG16-BN on CIFAR-100, ResNets); pooled across pairs, the bound correlates far more strongly with the accuracy drop.}
\label{tab:hausdorff_corr_per_dataset}
\small
\resizebox{\linewidth}{!}{%
\begin{tabular}{llccc}
\toprule
Architecture / Dataset & Predictor & $n$ & With scale ($r$ / $\rho$) & No scale ($r$ / $\rho$) \\
\midrule
\multirow{2}{*}{VGG16-BN / CIFAR-10}
 & Hausdorff bound     & 30 & 0.914 {\scriptsize(0.826, 0.959)} / 0.900 {\scriptsize(0.798, 0.952)} & 0.894 {\scriptsize(0.787, 0.949)} / 0.815 {\scriptsize(0.643, 0.908)} \\
 & Params removed (\%) & 30 & 0.787 {\scriptsize(0.595, 0.894)} / 0.829 {\scriptsize(0.668, 0.916)} & 0.837 {\scriptsize(0.682, 0.920)} / 0.782 {\scriptsize(0.588, 0.891)} \\
\midrule
\multirow{2}{*}{VGG16-BN / CIFAR-100}
 & Hausdorff bound     & 30 & 0.883 {\scriptsize(0.767, 0.943)} / 0.927 {\scriptsize(0.851, 0.965)} & 0.881 {\scriptsize(0.764, 0.942)} / 0.922 {\scriptsize(0.840, 0.962)} \\
 & Params removed (\%) & 30 & 0.923 {\scriptsize(0.843, 0.963)} / 0.968 {\scriptsize(0.934, 0.985)} & 0.904 {\scriptsize(0.806, 0.954)} / 0.948 {\scriptsize(0.893, 0.975)} \\
\midrule
\multirow{2}{*}{VGG11-BN / CIFAR-10}
 & Hausdorff bound     & 36 & 0.923 {\scriptsize(0.853, 0.960)} / 0.923 {\scriptsize(0.853, 0.960)} & 0.927 {\scriptsize(0.860, 0.962)} / 0.912 {\scriptsize(0.834, 0.955)} \\
 & Params removed (\%) & 36 & 0.544 {\scriptsize(0.262, 0.740)} / 0.702 {\scriptsize(0.485, 0.837)} & 0.602 {\scriptsize(0.341, 0.777)} / 0.676 {\scriptsize(0.447, 0.822)} \\
\midrule
\multirow{2}{*}{ResNet-18 / ImageNet}
 & Hausdorff bound     & 24 & 0.830 {\scriptsize(0.642, 0.924)} / 0.823 {\scriptsize(0.627, 0.921)} & 0.838 {\scriptsize(0.657, 0.928)} / 0.858 {\scriptsize(0.696, 0.937)} \\
 & Params removed (\%) & 24 & 0.872 {\scriptsize(0.722, 0.943)} / 0.890 {\scriptsize(0.758, 0.952)} & 0.863 {\scriptsize(0.704, 0.939)} / 0.900 {\scriptsize(0.780, 0.956)} \\
\midrule
\multirow{2}{*}{ResNet-50 / ImageNet}
 & Hausdorff bound     & 6 & 0.965 {\scriptsize(0.710, 0.996)} / 1.000 & 0.975 {\scriptsize(0.780, 0.997)} / 1.000 \\
 & Params removed (\%) & 6 & 0.975 {\scriptsize(0.781, 0.997)} / 1.000 & 0.981 {\scriptsize(0.830, 0.998)} / 1.000 \\
\midrule
\multirow{2}{*}{ViT-B/16 / ImageNet}
 & Hausdorff bound     & 7 & -- & 0.970 {\scriptsize(0.806, 0.996)} / 1.000 \\
 & Params removed (\%) & 7 & -- & 0.965 {\scriptsize(0.774, 0.995)} / 1.000 \\
\midrule
\multirow{2}{*}{Pooled (all pairs)}
 & Hausdorff bound     & 126 / 133 & 0.808 {\scriptsize(0.737, 0.861)} / 0.922 {\scriptsize(0.890, 0.944)} & 0.708 {\scriptsize(0.611, 0.784)} / 0.854 {\scriptsize(0.800, 0.894)} \\
 & Params removed (\%) & 126 / 133 & 0.109 {\scriptsize($-$0.067, 0.279)} / $-$0.025 {\scriptsize($-$0.199, 0.151)} & 0.200 {\scriptsize(0.030, 0.358)} / 0.059 {\scriptsize($-$0.112, 0.227)} \\
\bottomrule
\end{tabular}%
}
\end{table}

\section{Network Architectures and Training Hyperparameters}
\label{app:architectures}

The architectures and training configurations for all four network families are described below. No fine-tuning is applied after
compression in any experiment.

\subsection{Fully Connected Network (MNIST, FashionMNIST)}

A custom fully connected network is used for MNIST and FashionMNIST.
The architecture consists of three hidden layers with 60 neurons each,
followed by a 10-class output layer. ReLU activations are applied after
each hidden layer. The input is a flattened image of size
\(1 \times 28 \times 28 = 784\).

\begin{table}[ht]
\centering
\caption{FC network architecture.}
\begin{tabular}{ll}
\toprule
Layer & Configuration \\
\midrule
Input       & Flatten $784$ \\
Hidden 1--3 & Linear(60), ReLU \\
Output      & Linear(10) \\
\bottomrule
\end{tabular}
\end{table}

\begin{table}[ht]
\centering
\caption{FC network training hyperparameters.}
\begin{tabular}{ll}
\toprule
Hyperparameter & Value \\
\midrule
Optimizer      & Adam \\
Learning rate  & $1 \times 10^{-3}$ \\
Loss           & Cross-entropy \\
Batch size     & 128 \\
Epochs         & 60 \\
Normalization  & Mean $0.5$, Std $0.5$ \\
\bottomrule
\end{tabular}
\end{table}

\subsection{Custom CNN (MNIST, FashionMNIST, CIFAR-10)}

A custom convolutional network is used for MNIST, FashionMNIST, and
CIFAR-10. The feature extractor consists of three convolutional blocks
with 32, 64, and 128 output channels respectively. Each block applies
a \(5 \times 5\) convolution with \texttt{padding=2}, followed by
ReLU, \(2 \times 2\) max pooling, and Dropout2d (\(p=0.25\)).
The classifier is a single linear layer preceded by standard Dropout
(\(p=0.25\)).

\begin{table}[ht]
\centering
\caption{Custom CNN architecture.}
\begin{tabular}{ll}
\toprule
Layer & Configuration \\
\midrule
Conv Block 1 & Conv2d(1/3, 32, $5\times5$, pad=2), ReLU, MaxPool(2), Dropout2d(0.25) \\
Conv Block 2 & Conv2d(32, 64, $5\times5$, pad=2), ReLU, MaxPool(2), Dropout2d(0.25) \\
Conv Block 3 & Conv2d(64, 128, $5\times5$, pad=2), ReLU, MaxPool(2), Dropout2d(0.25) \\
Classifier   & Dropout(0.25), Linear($d$, 10) \\
\bottomrule
\end{tabular}
\end{table}

\begin{table}[ht]
\centering
\caption{Custom CNN training hyperparameters.}
\begin{tabular}{ll}
\toprule
Hyperparameter & Value \\
\midrule
Optimizer      & Adam \\
Learning rate  & $1 \times 10^{-3}$ \\
Loss           & Cross-entropy \\
Batch size     & 128 \\
\bottomrule
\end{tabular}
\end{table}

\subsection{VGG16 with Batch Normalization (CIFAR-10, CIFAR-100)}

A VGG16-style network with batch normalization is trained from scratch
on CIFAR-10 and CIFAR-100. The feature extractor follows the standard
VGG16 channel progression
(64--64--128--128--256--256--256--512--512--512--512--512--512), with
five max-pooling stages. Each convolutional block is followed by batch
normalization and ReLU. Conv layers use \(3\times3\) kernels with
\texttt{padding=1} and no bias. Dropout2d (\(p=0.25\) for CIFAR-10,
\(p=0.10\) for CIFAR-100) is applied after each batch normalization.
The classifier consists of two hidden linear layers of width 512 with
ReLU and Dropout (\(p=0.5\) / \(p=0.2\)), followed by a 10- or
100-class output layer. Weights are initialised with Kaiming normal
for convolutional layers, constant initialisation for batch
normalization, and normal initialisation (\(\sigma=0.01\)) for linear
layers.

\begin{table}[ht]
\centering
\caption{VGG16 training hyperparameters.}
\begin{tabular}{lll}
\toprule
Hyperparameter & CIFAR-10 & CIFAR-100 \\
\midrule
Optimizer           & Adam & Adam \\
Learning rate       & $1 \times 10^{-3}$ & $1 \times 10^{-3}$ \\
Weight decay        & $1 \times 10^{-4}$ & $1 \times 10^{-5}$ \\
LR scheduler        & CosineAnnealingLR & CosineAnnealingLR \\
Batch size          & 128 & 128 \\
Epochs              & 200 & 300 \\
Dropout (conv)      & 0.25 & 0.10 \\
Dropout (classifier)& 0.50 & 0.20 \\
Augmentation        & RandomCrop(32, pad=4), & RandomCrop(32, pad=4), \\
                    & RandomHorizontalFlip,  & RandomHorizontalFlip, \\
                    & RandomErasing($p=0.5$) & RandomErasing($p=0.5$) \\
Normalization       & (0.4914, 0.4822, 0.4465) & (0.5071, 0.4867, 0.4408) \\
                    & / (0.2023, 0.1994, 0.2010) & / (0.2675, 0.2565, 0.2761) \\
\bottomrule
\end{tabular}
\end{table}

\subsection{ResNet18 (ImageNet)}

A pretrained ResNet18 is used for ImageNet evaluation, loaded with
\texttt{ResNet18\_Weights.DEFAULT} from \texttt{torchvision}. No
further training is performed; the pretrained weights are used
directly. The standard ImageNet preprocessing pipeline provided by the
weights object is applied at inference time.

Compression is applied only to the first convolutional layer of each
residual block (the \texttt{conv1} layers in
\texttt{layer1}--\texttt{layer4}), as these are safe to prune without
breaking residual connections. The \texttt{conv2} layers, downsampling
projections, and the stem convolution are left unchanged.

\begin{table}[ht]
\centering
\caption{ResNet18 inference configuration.}
\begin{tabular}{ll}
\toprule
Hyperparameter & Value \\
\midrule
Pretrained weights & \texttt{ResNet18\_Weights.DEFAULT} \\
Input resolution   & $224 \times 224$ \\
Batch size         & 128 \\
Preprocessing      & \texttt{ResNet18\_Weights.DEFAULT.transforms()} \\
\bottomrule
\end{tabular}
\end{table}

\section{Small Datasets Results}
\label{app:additional_results}

On FC networks, Pruning is the dominant strategy because narrow layers lack directional redundancy, aggressive clustering collapses accuracy. On CNNs, all three strategies stay within $2\%$ of the baseline at moderate compression, but accuracy drops by up to $5.91\%$ at extreme reductions ($\approx 78\%$). Full results are in \autoref{app:additional_results}.\\
\textbf{CIFAR-10.}
\autoref{tab:cifar10_cnn} and \autoref{tab:cifar10_vgg16} report results
on CIFAR-10. On the custom CNN, Mixed achieves a $0.55\%$ accuracy drop at mild compression ($10.7\%$ reduction), while pure Pruning yields a $1.02\%$ drop at $17.9\%$ reduction.

\begin{table}[h]
\centering
\footnotesize
\caption{MNIST (custom FC) compression. Original: $97.21\%$, $44.86\mathrm{K}$ params. Shows scaled vs.\ unscaled accuracy drops across critical configurations. Results averaged across five runs $\pm$ standard deviation (omitted when deterministic).}
\label{tab:mnist_fc}
\setlength{\tabcolsep}{3pt}
\begin{tabular}{lcc rr rr rr}
\toprule
 & & & & & \multicolumn{2}{c}{With Scale} & \multicolumn{2}{c}{No Scale} \\
\cmidrule(lr){6-7}\cmidrule(lr){8-9}
Strategy & M & P & Params (K) & Red.\ (\%) & Acc (\%) & Drop & Acc (\%) & Drop \\
\midrule
Original   & -- & -- & 44.86 & --   & $97.21$              & --                   & $97.21$              & --                   \\
Pruning    &  0 &  3 & 44.56 &  0.7 & $97.21$              & $0.00$               & $97.21$              & $0.00$               \\
Pruning    &  0 & 10 & 36.51 & 18.6 & $97.21$              & $0.00$               & $97.21$              & $0.00$               \\
Clustering &  3 &  0 & 42.35 &  5.6 & $93.85 \pm 3.77$     & $3.36 \pm 3.77$      & $96.92 \pm 0.14$     & $0.29 \pm 0.14$      \\
Clustering &  6 &  0 & 42.06 &  6.2 & $93.56 \pm 3.35$     & $3.65 \pm 3.35$      & $96.70 \pm 0.21$     & $0.51 \pm 0.21$      \\
Clustering & 24 &  0 & 37.01 & 17.5 & $85.32 \pm 2.00$     & $11.89 \pm 2.00$     & $94.64 \pm 0.31$     & $2.57 \pm 0.31$      \\
Mixed      &  5 & 14 & 32.73 & 27.0 & $87.11$              & $10.10$              & $96.67$              & $0.54$               \\
Mixed      & 21 & 14 & 29.42 & 34.4 & $79.24 \pm 9.50$     & $17.97 \pm 9.50$     & $94.90 \pm 0.60$     & $2.31 \pm 0.60$      \\
Mixed      & 15 & 26 & 25.15 & 43.9 & $72.21 \pm 0.53$     & $25.00 \pm 0.53$     & $78.74 \pm 0.60$     & $18.47 \pm 0.60$     \\
Mixed      & 45 & 32 & 18.00 & 59.9 & $27.41 \pm 6.86$     & $69.80 \pm 6.86$     & $44.84 \pm 1.31$     & $52.37 \pm 1.31$     \\
\bottomrule
\end{tabular}
\end{table}

\begin{table}[h]
\centering
\footnotesize
\caption{FashionMNIST (custom FC) compression. Original: $87.56\%$, $55.03\mathrm{K}$ params. Results averaged across five runs $\pm$ standard deviation (omitted when deterministic).}
\label{tab:fmnist_fc}
\setlength{\tabcolsep}{3pt}
\begin{tabular}{lcc rr rr rr}
\toprule
 & & & & & \multicolumn{2}{c}{With Scale} & \multicolumn{2}{c}{No Scale} \\
\cmidrule(lr){6-7}\cmidrule(lr){8-9}
Strategy & M & P & Params (K) & Red.\ (\%) & Acc (\%) & Drop & Acc (\%) & Drop \\
\midrule
Original   & -- & -- & 55.03 & --   & $87.56$              & --                   & $87.56$              & --                   \\
Pruning    &  0 &  3 & 52.49 &  4.6 & $87.56$              & $0.00$               & $87.56$              & $0.00$               \\
Pruning    &  0 & 12 & 44.89 & 18.4 & $82.41$              & $5.15$               & $82.41$              & $5.15$               \\
Clustering &  3 &  0 & 52.49 &  4.6 & $87.39$              & $0.17$               & $87.56$              & $0.00$               \\
Clustering &  6 &  0 & 52.14 &  5.3 & $87.53$              & $0.03$               & $87.45$              & $0.11$               \\
Clustering & 24 &  0 & 41.52 & 24.5 & $80.98 \pm 1.14$     & $6.58 \pm 1.14$      & $84.27 \pm 1.09$     & $3.29 \pm 1.09$      \\
Clustering & 54 &  0 & 37.01 & 32.7 & $68.64 \pm 3.68$     & $18.92 \pm 3.68$     & $75.36 \pm 1.98$     & $12.20 \pm 1.98$     \\
Mixed      & 27 & 29 & 41.49 & 24.6 & $75.79 \pm 1.34$     & $11.77 \pm 1.34$     & $76.87 \pm 1.73$     & $10.69 \pm 1.73$     \\
Mixed      &  6 & 17 & 40.04 & 27.2 & $76.94 \pm 0.32$     & $10.62 \pm 0.32$     & $77.81 \pm 0.11$     & $9.75 \pm 0.11$      \\
Mixed      & 18 & 23 & 36.39 & 33.9 & $71.67 \pm 0.84$     & $15.89 \pm 0.84$     & $71.48 \pm 1.31$     & $16.08 \pm 1.31$     \\
Mixed      & 54 & 39 & 21.71 & 60.5 & $42.30 \pm 4.46$     & $45.26 \pm 4.46$     & $51.98 \pm 3.50$     & $35.58 \pm 3.50$     \\
\bottomrule
\end{tabular}
\end{table}

\begin{table}[h]
\centering
\footnotesize
\caption{MNIST (custom CNN) compression. Original: $99.43\%$, $0.27\mathrm{M}$ params. In convolutional architectures, the unscaled clustering reliably matches or outperforms the scaled version, particularly at extreme mixed compression levels. Results averaged across five runs $\pm$ standard deviation (omitted when deterministic).}
\label{tab:mnist_cnn}
\setlength{\tabcolsep}{3pt}
\begin{tabular}{lcc rr rr rr}
\toprule
 & & & & & \multicolumn{2}{c}{With Scale} & \multicolumn{2}{c}{No Scale} \\
\cmidrule(lr){6-7}\cmidrule(lr){8-9}
Strategy & M & P & Params (M) & Red.\ (\%) & Acc (\%) & Drop & Acc (\%) & Drop \\
\midrule
Original   & -- & -- & 0.27 & --   & $99.43$              & --                   & $99.43$              & --                   \\
Pruning    &  0 &  7 & 0.26 &  3.7 & $99.43$              & $0.00$               & $99.43$              & $0.00$               \\
Pruning    &  0 &  4 & 0.25 &  7.4 & $99.43$              & $0.00$               & $99.43$              & $0.00$               \\
Pruning    &  0 & 13 & 0.22 & 18.5 & $99.40$              & $0.03$               & $99.40$              & $0.03$               \\
Pruning    &  0 & 26 & 0.22 & 18.5 & $99.44$              & $-0.01$              & $99.44$              & $-0.01$              \\
Clustering &  7 &  0 & 0.26 &  3.7 & $99.43$              & $0.00$               & $99.43$              & $0.00$               \\
Clustering &  6 &  0 & 0.25 &  7.4 & $99.36$              & $0.07$               & $99.37$              & $0.06$               \\
Clustering & 13 &  0 & 0.22 & 18.5 & $99.42 \pm 0.01$     & $0.01 \pm 0.01$      & $99.41 \pm 0.02$     & $0.02 \pm 0.02$      \\
Clustering & 26 &  0 & 0.22 & 18.5 & $99.39 \pm 0.03$     & $0.04 \pm 0.03$      & $99.42 \pm 0.02$     & $0.01 \pm 0.02$      \\
Clustering & 35 &  0 & 0.19 & 29.6 & $99.35 \pm 0.04$     & $0.08 \pm 0.04$      & $99.37 \pm 0.04$     & $0.06 \pm 0.04$      \\
Mixed      & 24 & 19 & 0.18 & 33.3 & $99.37 \pm 0.08$     & $0.06 \pm 0.08$      & $99.38 \pm 0.06$     & $0.05 \pm 0.06$      \\
Mixed      & 25 & 23 & 0.17 & 37.0 & $99.40 \pm 0.02$     & $0.03 \pm 0.02$      & $99.44 \pm 0.01$     & $-0.01 \pm 0.01$     \\
Mixed      & 35 & 26 & 0.14 & 48.1 & $99.29 \pm 0.04$     & $0.14 \pm 0.04$      & $99.33 \pm 0.05$     & $0.10 \pm 0.05$      \\
Mixed      & 40 & 40 & 0.12 & 55.6 & $99.21 \pm 0.02$     & $0.22 \pm 0.02$      & $99.31 \pm 0.03$     & $0.12 \pm 0.03$      \\
Mixed      & 69 & 48 & 0.06 & 77.8 & $97.87 \pm 0.51$     & $1.56 \pm 0.51$      & $98.40 \pm 0.21$     & $1.03 \pm 0.21$      \\
\bottomrule
\end{tabular}
\end{table}

\begin{table}[h]
\centering
\footnotesize
\caption{FashionMNIST (custom CNN) compression. Original: $92.88\%$, $0.27\mathrm{M}$ params. The trend continues: removing the scale factors prevents the distortion of convolutional feature maps, preserving about $0.7\%$ of accuracy in the most heavily compressed state. Results averaged across five runs $\pm$ standard deviation (omitted when deterministic).}
\label{tab:fmnist_cnn}
\setlength{\tabcolsep}{3pt}
\begin{tabular}{lcc rr rr rr}
\toprule
 & & & & & \multicolumn{2}{c}{With Scale} & \multicolumn{2}{c}{No Scale} \\
\cmidrule(lr){6-7}\cmidrule(lr){8-9}
Strategy & M & P & Params (M) & Red.\ (\%) & Acc (\%) & Drop & Acc (\%) & Drop \\
\midrule
Original   & -- & -- & 0.27 & --   & $92.88$              & --                   & $92.88$              & --                   \\
Pruning    &  0 &  7 & 0.26 &  3.7 & $92.88$              & $0.00$               & $92.88$              & $0.00$               \\
Pruning    &  0 &  4 & 0.25 &  7.4 & $92.74$              & $0.14$               & $92.74$              & $0.14$               \\
Pruning    &  0 & 13 & 0.22 & 18.5 & $92.53$              & $0.35$               & $92.53$              & $0.35$               \\
Pruning    &  0 & 26 & 0.22 & 18.5 & $92.58$              & $0.30$               & $92.58$              & $0.30$               \\
Clustering &  7 &  0 & 0.26 &  3.7 & $92.80$              & $0.08$               & $92.80$              & $0.08$               \\
Clustering &  6 &  0 & 0.25 &  7.4 & $92.58$              & $0.30$               & $92.60$              & $0.28$               \\
Clustering & 13 &  0 & 0.22 & 18.5 & $92.26 \pm 0.09$     & $0.62 \pm 0.09$      & $92.33 \pm 0.13$     & $0.55 \pm 0.13$      \\
Clustering & 26 &  0 & 0.22 & 18.5 & $92.54$              & $0.34$               & $92.54$              & $0.34$               \\
Clustering & 35 &  0 & 0.19 & 29.6 & $92.02 \pm 0.04$     & $0.86 \pm 0.04$      & $92.28 \pm 0.07$     & $0.60 \pm 0.07$      \\
Mixed      & 24 & 19 & 0.18 & 33.3 & $91.70$              & $1.18$               & $91.97$              & $0.91$               \\
Mixed      & 25 & 23 & 0.17 & 37.0 & $91.61$              & $1.27$               & $92.23$              & $0.65$               \\
Mixed      & 35 & 26 & 0.14 & 48.1 & $91.09 \pm 0.04$     & $1.79 \pm 0.04$      & $91.45 \pm 0.13$     & $1.43 \pm 0.13$      \\
Mixed      & 40 & 40 & 0.12 & 55.6 & $91.05 \pm 0.09$     & $1.83 \pm 0.09$      & $91.25 \pm 0.04$     & $1.63 \pm 0.04$      \\
Mixed      & 69 & 48 & 0.06 & 77.8 & $86.97 \pm 0.96$     & $5.91 \pm 0.96$      & $87.63 \pm 0.69$     & $5.25 \pm 0.69$      \\
\bottomrule
\end{tabular}
\end{table}

\begin{table}[h]
\centering
\footnotesize
\caption{CIFAR-10 (custom CNN) compression. Original: $80.76\%$, $0.28\mathrm{M}$ params. Scale factors provide a massive accuracy preservation as mixed compression becomes aggressive, recovering over $16\%$ absolute accuracy at extreme reductions. Results averaged across five runs $\pm$ standard deviation (omitted for deterministic pure Pruning).}
\label{tab:cifar10_cnn}
\setlength{\tabcolsep}{3pt}
\begin{tabular}{lcc rr rr rr}
\toprule
 & & & & & \multicolumn{2}{c}{With Scale} & \multicolumn{2}{c}{No Scale} \\
\cmidrule(lr){6-7}\cmidrule(lr){8-9}
Strategy & M & P & Params (M) & Red.\ (\%) & Acc (\%) $\uparrow$ & Drop $\downarrow$ & Acc (\%) $\uparrow$ & Drop $\downarrow$ \\
\midrule
Original   & -- & -- & 0.28 & --   & $80.76$ & -- & $80.76$ & -- \\
Pruning    &  0 &  4 & 0.26 &  7.1 & $80.70$ & $0.06$ & $80.70$ & $0.06$ \\
Pruning    &  0 & 13 & 0.23 & 17.9 & $79.74$ & $1.02$ & $79.74$ & $1.02$ \\
Clustering &  6 &  0 & 0.26 &  7.1 & $80.33 \pm 0.00$ & $0.43 \pm 0.00$ & $80.60 \pm 0.00$ & $0.16 \pm 0.00$ \\
Clustering & 35 &  0 & 0.20 & 28.6 & $77.89 \pm 0.07$ & $2.87 \pm 0.07$ & $77.48 \pm 0.23$ & $3.28 \pm 0.23$ \\
Mixed      &  7 &  7 & 0.25 & 10.7 & $80.21 \pm 0.03$ & $0.55 \pm 0.03$ & $80.09 \pm 0.00$ & $0.67 \pm 0.00$ \\
Mixed      & 25 & 23 & 0.18 & 35.7 & $75.63 \pm 0.19$ & $5.13 \pm 0.19$ & $73.93 \pm 0.07$ & $6.83 \pm 0.07$ \\
Mixed      & 35 & 26 & 0.15 & 46.4 & $71.63 \pm 0.65$ & $9.13 \pm 0.65$ & $68.63 \pm 0.80$ & $12.13 \pm 0.80$ \\
Mixed      & 69 & 48 & 0.07 & 75.0 & $54.82 \pm 1.57$ & $25.94 \pm 1.57$& $38.46 \pm 3.59$ & $42.30 \pm 3.59$ \\
\bottomrule
\end{tabular}
\end{table}
\begin{table}[h]
\centering
\footnotesize
\caption{CIFAR-10 (VGG16-BN) compression. Original: $92.11\%$, $15.25\mathrm{M}$ params, $629.66\mathrm{M}$ FLOPs. Because VGG16 lacks residual connections, scale factors are strictly required to prevent signal collapse, preserving over $38\%$ absolute accuracy at extreme compression. Results averaged across five runs $\pm$ standard deviation (omitted for deterministic pure Pruning).}
\label{tab:cifar10_vgg16}
\setlength{\tabcolsep}{3pt}
\scalebox{0.9}{
\begin{tabular}{lcc rrr rr rr}
\toprule
 & & & & & & \multicolumn{2}{c}{With Scale} & \multicolumn{2}{c}{No Scale} \\
\cmidrule(lr){7-8}\cmidrule(lr){9-10}
Strategy & M & P & Params (M) & FLOPs (M) & Red.\ (\%) & Acc (\%) $\uparrow$ & Drop $\downarrow$ & Acc (\%) $\uparrow$ & Drop $\downarrow$ \\
\midrule
Original   & -- & -- & 15.25 & 629.66 & -- & $92.11$ & -- & $92.11$ & -- \\
Pruning    &  0 & 217& 13.78 & 564.71 &  9.6 & $91.44$ & $0.67$ & $91.44$ & $0.67$ \\
Pruning    &  0 &1536&  5.68 & 454.69 & 62.8 & $92.11$ & $0.00$ & $92.11$ & $0.00$ \\
Clustering &2397&  0 &  2.74 & 333.27 & 82.0 & $91.03 \pm 0.03$ & $1.08 \pm 0.03$ & $91.13 \pm 0.12$ & $0.98 \pm 0.12$ \\
Clustering &2613&  0 &  2.18 & 210.40 & 85.7 & $87.62 \pm 0.30$ & $4.49 \pm 0.30$ & $83.83 \pm 0.96$ & $8.28 \pm 0.96$ \\
Mixed      & 406& 768&  9.19 & 244.20 & 39.7 & $73.89 \pm 1.79$ & $18.22 \pm 1.79$& $34.88 \pm 4.33$ & $57.23 \pm 4.33$ \\
Mixed      &2331& 102&  2.69 & 329.07 & 82.4 & $91.30 \pm 0.10$ & $0.81 \pm 0.10$ & $91.23 \pm 0.08$ & $0.88 \pm 0.08$ \\
Mixed      &2438& 277&  1.98 & 214.52 & 87.0 & $85.14 \pm 1.15$ & $6.97 \pm 1.15$ & $82.87 \pm 1.27$ & $9.24 \pm 1.27$ \\
Mixed      &2596& 508&  1.24 & 108.16 & 91.9 & $66.94 \pm 1.89$ & $25.17 \pm 1.89$& $29.74 \pm 3.89$ & $62.37 \pm 3.89$ \\
Mixed      &2650& 475&  1.22 & 112.87 & 92.0 & $70.46 \pm 1.67$ & $21.65 \pm 1.67$& $32.06 \pm 3.67$ & $60.05 \pm 3.67$ \\
\bottomrule
\end{tabular}}
\end{table}

 \clearpage
\section{Theoretical Preliminaries of Tropical Geometry}
\label{app:tropical_theory}
In this section we present some fundamental properties of tropical geometry that were derived from \citep{MCT21}. We choose some of the theoretical insights that have been used in our proposed algorithms. In addition, we present some key definitions and proofs related to the Hausdorff distance \cite{hausdorff_sup, unit_sphere} that has been used in our approach as well.

\subsection{Tropical Semirings, Zonotopes, and Polytopes}

\subsubsection*{Tropical Semirings and Max-Plus Algebra}

The \textbf{tropical semiring} is an algebraic structure $(\mathbb{R} \cup \{-\infty\}, \oplus, \otimes)$ where the operations are defined as follows:
\begin{itemize}
    \item Tropical addition: $a \oplus b = \max(a, b)$
    \item Tropical multiplication: $a \otimes b = a + b$
\end{itemize}
This is also known as the \textbf{max-plus semiring}. There is a dual \textbf{min-plus semiring} where addition is replaced by $\min$.

Tropical algebra is idempotent: $a \oplus a = a$, and has applications in optimization, automata theory, and dynamic programming. The term ``tropical'' was coined to honor Imre Simon, a pioneer of min-plus algebra.

\subsubsection*{Tropical Polynomials and Tropical Geometry}

A \textbf{tropical polynomial} in variables $x_1, \dots, x_n$ is an expression of the form
\[
p(x) = \max_{k=1}^K \left( \langle a_k, x \rangle + b_k \right)
\]
where $a_k \in \mathbb{R}^n$, $b_k \in \mathbb{R}$, and $\langle \cdot, \cdot \rangle$ denotes the usual inner product. The graph of a tropical polynomial is a piecewise-linear, convex function.

The \textbf{tropical hypersurface} (or curve) associated with $p(x)$ is the set of points where the maximum is attained by at least two terms. This set forms the ``decision boundary'' in tropical geometry, and corresponds to the regions where the function is not differentiable.

\subsubsection*{Newton Polytopes and Tropical Duality}

The \textbf{Newton polytope} of a tropical polynomial $p(x)$ is the convex hull of the exponent vectors $a_k$ appearing in the terms of $p(x)$. The \textbf{extended Newton polytope} includes the biases $b_k$ as an extra coordinate:
\[
\mathrm{ENewt}(p) = \mathrm{conv}\left\{ (a_k, b_k) : k = 1, \dots, K \right\}
\]
There is a duality between the tropical curve (the set where the max is attained at least twice) and the upper faces of the Newton polytope.

\subsubsection*{Tropical Halfspaces, Polyhedra, and Polytopes}

A \textbf{tropical halfspace} is defined as the set of points $x \in \mathbb{R}^n$ satisfying
\[
\max_{i \in S} (x_i + a_i) \geq \max_{j \in T} (x_j + a_j)
\]
for some partition $S \cup T$ of $\{1, \dots, n\}$ and constants $a_i$.
A \textbf{tropical polyhedron} is the intersection of finitely many tropical halfspaces. A \textbf{tropical polytope} is a bounded tropical polyhedron.

\subsubsection*{Zonotopes}
\label{app:zonotopes}

A \textbf{zonotope} is a special type of a polytope that can be written as the Minkowski sum of line segments (generators). In $\mathbb{R}^n$, a zonotope $Z$ generated by vectors $\bm{g}_1, \dots, \bm{g}_m$ is
\[
Z = \left\{ \sum_{i=1}^m \lambda_i \bm{g}_i : \lambda_i \in [0, 1] \right\}
\]
Zonotopes arise naturally in tropical geometry as Newton polytopes of tropical polynomials, and are important in neural network analysis, reachability, and approximation.

\subsubsection*{Minkowski Sum and Polytope Approximation}

The \textbf{Minkowski sum} of two sets $A, B \subset \mathbb{R}^n$ is
\[
A \oplus B = \{ a + b : a \in A, b \in B \}
\]
Zonotopes are closed under Minkowski addition. Approximating general polytopes by zonotopes is a key problem in tropical neural network compression and geometric approximation.

\section{Mathematical Preliminaries}
\label{app:maths}

\subsection{Support Functions and Hausdorff Distance}

\begin{definition}[Support Function]
For a compact convex set $C \subset \mathbb{R}^n$, the support function $h_C: \mathbb{R}^n \to \mathbb{R}$ is defined as:
\[
h_C(\bm{u}) = \sup_{\bm{x} \in C} \langle \bm{u}, \bm{x} \rangle
\]
\end{definition}

\begin{theorem}[Hausdorff Distance Identity]
Let $A$ and $B$ be compact convex sets in $\mathbb{R}^n$. The Hausdorff distance $d_H(A, B)$ is given by the uniform norm of the difference of their support functions on the unit sphere:
\[
d_H(A, B) = \sup_{\|\bm{u}\| = 1} |h_A(\bm{u}) - h_B(\bm{u})|
\]
\end{theorem}

\begin{proof}

\label{app:hausdorff_proof}
Hausdorff distance can be written in terms of their support functions \cite{hausdorff_sup}.

Let $A, B \subset \mathbb{R}^n$ be compact convex sets. The Hausdorff distance is
\[
d_H(A, B) = \max\left\{ h_+(A, B),\ h_+(B, A) \right\}
\]
where
\[
h_+(A, B) = \inf\{\, \varepsilon > 0 : A \subseteq B + \mathbb{B}_\varepsilon \,\}
\]
and $\mathbb{B}_\varepsilon$ is the closed ball of radius $\varepsilon$ centered at the origin.

\textbf{Support Function:}
For any convex set $K$,
\[
h_K(\bm{u}) = \sup_{\bm{x} \in K} \langle \bm{u}, \bm{x} \rangle
\]
for all $\bm{u} \in \mathbb{R}^n$.

\textbf{Minkowski Sum:}
The support function of a Minkowski sum satisfies:
\[
h_{B + \mathbb{B}_\varepsilon}(\bm{u}) = h_B(\bm{u}) + \varepsilon \|\bm{u}\|
\]
If $\|\bm{u}\| = 1$, this becomes $h_B(\bm{u}) + \varepsilon$.

\textbf{Inclusion Condition:}
$A \subseteq B + \mathbb{B}_\varepsilon$ if and only if
\[
h_A(\bm{u}) \leq h_B(\bm{u}) + \varepsilon \qquad \forall \|\bm{u}\| = 1
\]
Therefore,
\[
h_+(A, B) = \sup_{\|\bm{u}\| = 1} \left[ h_A(\bm{u}) - h_B(\bm{u}) \right]
\]
and similarly,
\[
h_+(B, A) = \sup_{\|\bm{u}\| = 1} \left[ h_B(\bm{u}) - h_A(\bm{u}) \right]
\]

\textbf{Final Formula:}

\begin{align*}
d_H(A, B) &= \max \left\{ \sup_{\|\bm{u}\| = 1} [h_A(\bm{u}) - h_B(\bm{u})],\ \sup_{\|\bm{u}\| = 1} [h_B(\bm{u}) - h_A(\bm{u})] \right\} \\
&= \sup_{\|\bm{u}\| = 1} |h_A(\bm{u}) - h_B(\bm{u})|
\end{align*}
Thus, for compact convex sets, the Hausdorff distance is
\[
d_H(A, B) = \sup_{\|\bm{u}\| = 1} |h_A(\bm{u}) - h_B(\bm{u})|
\]

\end{proof}

\textbf{1. Homogeneity of the Support Function}

For any convex compact set $P \subset \mathbb{R}^n$, the support function is
\[
h_P(\bm{u}) = \sup_{\bm{x} \in P} \langle \bm{u}, \bm{x} \rangle
\]
and for any scalar $\lambda \geq 0$,
\[
h_P(\lambda \bm{u}) = \lambda h_P(\bm{u})
\]
This is called \emph{positive homogeneity of degree 1}.

\textbf{2. Implication: Only Direction Matters}

Suppose we want to maximize $|h_P(\bm{u}) - h_Q(\bm{u})|$ over all nonzero $\bm{u}$:

Let $\bm{u} \neq 0$ and write $\bm{u} = \|\bm{u}\| \cdot \hat{\bm{u}}$ with $\|\hat{\bm{u}}\| = 1$. Then,
\[
h_P(\bm{u}) = h_P(\|\bm{u}\| \hat{\bm{u}}) = \|\bm{u}\| h_P(\hat{\bm{u}})
\]
and similarly for $Q$.

So,
\[
|h_P(\bm{u}) - h_Q(\bm{u})| = \|\bm{u}\| \cdot |h_P(\hat{\bm{u}}) - h_Q(\hat{\bm{u}})|
\]
If we let $\|\bm{u}\| \to \infty$, this can be made arbitrarily large unless we restrict $\|\bm{u}\| = 1$.
Thus, maximizing over all $\bm{u} \neq 0$ is equivalent to maximizing over the unit sphere \cite{unit_sphere}.

\textbf{3. Unit Sphere Contains All Directions}

The unit sphere $S^{n-1} = \{ \bm{u} \in \mathbb{R}^n : \|\bm{u}\| = 1 \}$ contains every possible direction in $\mathbb{R}^n$, just scaled to length 1.

\textbf{4. Conclusion}

\[
\sup_{\bm{u} \neq 0} \frac{|h_P(\bm{u}) - h_Q(\bm{u})|}{\|\bm{u}\|} = \sup_{\|\bm{u}\|=1} |h_P(\bm{u}) - h_Q(\bm{u})|
\]
So, for Hausdorff distance and support functions, maximizing over the unit sphere is both necessary and sufficient.

\textbf{Summary:}
Because the support function is positively homogeneous, only the direction of $\bm{u}$ matters. The unit sphere $S^{n-1}$ covers all directions, so we restrict to $\|\bm{u}\| = 1$ without loss of generality.

\subsection{Zonotopes on the Interval $[0, 1]$}

\subsubsection*{Line Segments}
Let us define a line segment generated by a vector $\bm{w} \in \mathbb{R}^n$ based on the interval $[0, 1]$.
\[
S = \{ \lambda \bm{w} : \lambda \in [0, 1] \} = [0, \bm{w}]
\]
\subsubsection*{Support Function of a Segment on $[0, 1]$}
The support function of the segment $S = [0, \bm{w}]$ is defined as:
\[
h_S(\bm{u}) = \max(0, \langle \bm{u}, \bm{w} \rangle)
\]

\begin{proof}
By definition:
\[
h_S(\bm{u}) = \sup_{\lambda \in [0, 1]} \langle \bm{u}, \lambda \bm{w} \rangle = \sup_{\lambda \in [0, 1]} \lambda \langle \bm{u}, \bm{w} \rangle
\]
We consider two cases for the scalar value $c = \langle \bm{u}, \bm{w} \rangle$:
\begin{itemize}
    \item \textbf{Case 1 ($c > 0$):} The function $f(\lambda) = \lambda c$ is increasing. The maximum is at $\lambda = 1$. Thus, $h_S(\bm{u}) = 1 \cdot c = \langle \bm{u}, \bm{w} \rangle$.
    \item \textbf{Case 2 ($c \le 0$):} The function $f(\lambda) = \lambda c$ is non-increasing. The maximum is at $\lambda = 0$. Thus, $h_S(\bm{u}) = 0 \cdot c = 0$.
\end{itemize}
Combining these, $h_S(\bm{u}) = \max(0, \langle \bm{u}, \bm{w} \rangle)$.
\end{proof}

\section{Application to Neural Pruning}
\label{app:neural_pruning}

\subsection{The Neural Layer as a Zonotope}
Consider a layer with weight matrix $W$ (rows $\bm{w}_1, \dots, \bm{w}_k$) receiving input $\bm{x}$ where $x_i \in [0, 1]$ (e.g., outputs of a Sigmoid or bounded ReLU function). The set of reachable outputs is the zonotope:
\[
Z_{\text{layer}} = \sum_{i=1}^k [0, \bm{w}_i]
\]
Using the additivity proposition, the support function of the layer is:
\[
h_{Z_{\text{layer}}}(\bm{u}) = \sum_{i=1}^k h_{[0, \bm{w}_i]}(\bm{u}) = \sum_{i=1}^k \max(0, \langle \bm{u}, \bm{w}_i \rangle)
\]

\subsection{Compression Error Bound}

\paragraph{Setting.}
Consider one compressed layer with input $\bm{x}$ and augmented input $\hat{\bm{x}}=(\bm{x},1)$, and let
$\psi(z)=\max(0,z)$ denote the ReLU. With BatchNorm folded in, neuron $i\in\{1,\dots,n\}$ computes
\[
h_i(\bm{x})=\psi\big(\langle\tilde{\bm{u}}_i,\hat{\bm{x}}\rangle\big),\qquad
\tilde{\bm{u}}_i=\big(s_i\bm{w}_i^{\mathrm{in}},\;\beta_i+s_i(b_i-\mu_i)\big),\qquad
s_i=\frac{\gamma_i}{\sqrt{\sigma_i^2+\epsilon_{\mathrm{BN}}}} .
\]
Let $\bm{w}_i^{\mathrm{out}}\in\mathbb{R}^m$ be the outgoing weights of neuron $i$, and let
$\tilde{\bm{w}}_i^{\mathrm{out}}=\mathrm{diag}(\bm{s}')\,\bm{w}_i^{\mathrm{out}}$ be the same weights with the
next layer's BN scale $\bm{s}'$ folded in. The next layer's (post-BN) pre-activation is
\[
f(\bm{x})=\sum_{i=1}^{n}\tilde{\bm{w}}_i^{\mathrm{out}}\,h_i(\bm{x})+\bm{c},
\]
where $\bm{c}$ collects the next layer's bias and BN shift and does not change under compression.

\paragraph{Compression.}
The neurons are partitioned into clusters $\mathcal{C}_1,\dots,\mathcal{C}_K$. Cluster $k$ is replaced by a
single neuron with input generator $\tilde{\bm{u}}_k$ (any representative; in TROPICS it is the BN-folded
mean generator, with the input scale $\alpha_k^{\mathrm{in}}$ absorbed) and outgoing weights
\[
\hat{\bm{w}}_k^{\mathrm{out}}=\alpha_k^{\mathrm{out}}\sum_{i\in\mathcal{C}_k}\tilde{\bm{w}}_i^{\mathrm{out}},
\qquad \alpha_k^{\mathrm{out}}\ge 0 .
\]
(In TROPICS, $\alpha_k^{\mathrm{out}}=\sum_{i\in\mathcal{C}_k}\|\bm{w}_i^{\mathrm{out}}\|_2/\|\sum_{i\in\mathcal{C}_k}\bm{w}_i^{\mathrm{out}}\|_2\ge 1$, computed from the raw outgoing weights,
with scaling, and $\alpha_k^{\mathrm{out}}=1$ without.) The merged neurons in a set $P\subseteq\{1,\dots,K\}$
are then removed by magnitude pruning. The merged and the final networks are
\[
f'(\bm{x})=\sum_{k=1}^{K}\hat{\bm{w}}_k^{\mathrm{out}}\,\psi\big(\langle\tilde{\bm{u}}_k,\hat{\bm{x}}\rangle\big)+\bm{c},
\qquad
f''(\bm{x})=\sum_{k\notin P}\hat{\bm{w}}_k^{\mathrm{out}}\,\psi\big(\langle\tilde{\bm{u}}_k,\hat{\bm{x}}\rangle\big)+\bm{c} .
\]

\begin{theorem}[Compression error bound]\label{thm:bound}
For every input $\bm{x}$,
\[
\|f(\bm{x})-f''(\bm{x})\|_2\;\le\;\|\hat{\bm{x}}\|_2\Bigg[
\underbrace{\sum_{k=1}^{K}\sum_{i\in\mathcal{C}_k}\|\tilde{\bm{w}}_i^{\mathrm{out}}\|_2\,
\big\|\tilde{\bm{u}}_i-\alpha_k^{\mathrm{out}}\tilde{\bm{u}}_k\big\|_2}_{B_{\mathrm{cluster}}}
+\underbrace{\sum_{k\in P}\|\hat{\bm{w}}_k^{\mathrm{out}}\|_2\,\|\tilde{\bm{u}}_k\|_2}_{B_{\mathrm{prune}}}
\Bigg].
\]
\end{theorem}

\begin{proof}
We use two properties of the ReLU: positive homogeneity, $\alpha\,\psi(z)=\psi(\alpha z)$ for $\alpha\ge 0$;
and the 1-Lipschitz property, $|\psi(a)-\psi(b)|\le|a-b|$, which with $b=0$ gives $|\psi(a)|\le|a|$.

\textbf{Step 1: Decomposition.} By the triangle inequality,
$\|f-f''\|_2\le\|f-f'\|_2+\|f'-f''\|_2$.

\textbf{Step 2: Per-neuron form of the merging error.} Since the clusters partition $\{1,\dots,n\}$ and
$\hat{\bm{w}}_k^{\mathrm{out}}=\alpha_k^{\mathrm{out}}\sum_{i\in\mathcal{C}_k}\tilde{\bm{w}}_i^{\mathrm{out}}$,
\[
f(\bm{x})-f'(\bm{x})
=\sum_{k=1}^{K}\sum_{i\in\mathcal{C}_k}\tilde{\bm{w}}_i^{\mathrm{out}}
\Big[\psi\big(\langle\tilde{\bm{u}}_i,\hat{\bm{x}}\rangle\big)
-\alpha_k^{\mathrm{out}}\psi\big(\langle\tilde{\bm{u}}_k,\hat{\bm{x}}\rangle\big)\Big]
=\sum_{k=1}^{K}\sum_{i\in\mathcal{C}_k}\tilde{\bm{w}}_i^{\mathrm{out}}
\Big[\psi\big(\langle\tilde{\bm{u}}_i,\hat{\bm{x}}\rangle\big)
-\psi\big(\langle\alpha_k^{\mathrm{out}}\tilde{\bm{u}}_k,\hat{\bm{x}}\rangle\big)\Big],
\]
where the second equality uses positive homogeneity ($\alpha_k^{\mathrm{out}}\ge0$).

\textbf{Step 3: Bounding the merging error.} By the 1-Lipschitz property and Cauchy--Schwarz,
\[
\Big|\psi\big(\langle\tilde{\bm{u}}_i,\hat{\bm{x}}\rangle\big)
-\psi\big(\langle\alpha_k^{\mathrm{out}}\tilde{\bm{u}}_k,\hat{\bm{x}}\rangle\big)\Big|
\le\big|\langle\tilde{\bm{u}}_i-\alpha_k^{\mathrm{out}}\tilde{\bm{u}}_k,\hat{\bm{x}}\rangle\big|
\le\big\|\tilde{\bm{u}}_i-\alpha_k^{\mathrm{out}}\tilde{\bm{u}}_k\big\|_2\,\|\hat{\bm{x}}\|_2 .
\]
Applying the triangle inequality to the sum in Step~2,
\[
\|f(\bm{x})-f'(\bm{x})\|_2\le\|\hat{\bm{x}}\|_2\sum_{k=1}^{K}\sum_{i\in\mathcal{C}_k}
\|\tilde{\bm{w}}_i^{\mathrm{out}}\|_2\,\big\|\tilde{\bm{u}}_i-\alpha_k^{\mathrm{out}}\tilde{\bm{u}}_k\big\|_2
=\|\hat{\bm{x}}\|_2\,B_{\mathrm{cluster}} .
\]

\textbf{Step 4: Bounding the pruning error.} The pruned network differs from the merged one only by the
removed neurons,
$f'(\bm{x})-f''(\bm{x})=\sum_{k\in P}\hat{\bm{w}}_k^{\mathrm{out}}\,\psi\big(\langle\tilde{\bm{u}}_k,\hat{\bm{x}}\rangle\big)$.
Since $|\psi(\langle\tilde{\bm{u}}_k,\hat{\bm{x}}\rangle)|\le|\langle\tilde{\bm{u}}_k,\hat{\bm{x}}\rangle|
\le\|\tilde{\bm{u}}_k\|_2\|\hat{\bm{x}}\|_2$,
\[
\|f'(\bm{x})-f''(\bm{x})\|_2\le\|\hat{\bm{x}}\|_2\sum_{k\in P}
\|\hat{\bm{w}}_k^{\mathrm{out}}\|_2\,\|\tilde{\bm{u}}_k\|_2=\|\hat{\bm{x}}\|_2\,B_{\mathrm{prune}} .
\]

\textbf{Step 5: Final bound.} Combining Steps 1, 3 and 4 gives the theorem.
\end{proof}

\paragraph{Zonotope interpretation.}
For a segment $[\bm{0},\bm{g}]$ the support function is
$h_{[\bm{0},\bm{g}]}(\hat{\bm{x}})=\psi(\langle\bm{g},\hat{\bm{x}}\rangle)$,
so each output unit $j$ is a difference of support functions of two zonotopes,
\[
f_j(\bm{x})-c_j=h_{Z_j^+}(\hat{\bm{x}})-h_{Z_j^-}(\hat{\bm{x}}),\qquad
Z_j^{\pm}=\bigoplus_{i:\,\pm\tilde w_{ji}>0}\big[\bm{0},\,|\tilde w_{ji}|\,\tilde{\bm{u}}_i\big].
\]
Since support functions add under Minkowski sums and
$\big|\psi(\langle\bm{g},\bm{u}\rangle)-\psi(\langle\bm{g}',\bm{u}\rangle)\big|\le\|\bm{g}-\bm{g}'\|_2$
for $\|\bm{u}\|_2=1$, we get
\[
d_H\Big(\bigoplus_i[\bm{0},\bm{g}_i],\,\bigoplus_i[\bm{0},\bm{g}_i']\Big)\le\sum_i\|\bm{g}_i-\bm{g}_i'\|_2,
\qquad
d_H\big([\bm{0},\bm{g}],\{\bm{0}\}\big)=\|\bm{g}\|_2 .
\]
Thus $\|\tilde{\bm{u}}_i-\alpha_k^{\mathrm{out}}\tilde{\bm{u}}_k\|_2$ bounds the Hausdorff distance between the
generator of neuron $i$ and its merged replacement, and $\|\tilde{\bm{u}}_k\|_2$ is the Hausdorff cost of
deleting a generator. \autoref{thm:bound} is the generator-matching bound on $d_H$, weighted by the outgoing
weights. It is stated directly on the output, using
$|h_Z(\hat{\bm{x}})-h_{Z'}(\hat{\bm{x}})|\le\|\hat{\bm{x}}\|_2\,d_H(Z,Z')$, and with the $\ell_2$ norm over the
output units.

\paragraph{Convolutional layers.}
For a conv layer followed by a conv layer, output position $p$ of the next layer depends on the hidden
activations at the positions $q\in\mathcal{N}(p)$ of its $k_h\times k_w$ window, each computed from an input
patch $\hat{\bm{x}}_q$. Repeating Steps 2--4 and applying Cauchy--Schwarz over $q$ gives the same bound with
(i)~$\|\tilde{\bm{w}}_i^{\mathrm{out}}\|_2$ the Frobenius norm of the next layer's kernel slice for input
channel $i$ (BN-scaled), i.e.\ the norm of column $i$ of the reshaped $(C_{\mathrm{out}}k_hk_w)\times C$
matrix, and (ii)~$\|\hat{\bm{x}}\|_2$ replaced by $\|(\hat{\bm{x}}_q)_{q\in\mathcal{N}(p)}\|_2$, the norm of
the stacked patches. For the last conv layer followed by average pooling and the classifier,
$\|\hat{\bm{x}}\|_2$ is replaced by $\max_q\|\hat{\bm{x}}_q\|_2$ over the pooled positions.

\paragraph{Network-level bound.}
The per-layer bound is applied to every compressed layer in every pass (de-duplication, $K$-means merging,
magnitude pruning), and we report
$B_{\mathrm{net}}=\sum_p\sum_{l=1}^{L}\big(B^{(p,l)}_{\mathrm{cluster}}+B^{(p,l)}_{\mathrm{prune}}\big)$,
normalized by the generator mass
$\sum_l\sum_i\|\tilde{\bm{w}}_i^{\mathrm{out}}\|_2\|\tilde{\bm{u}}_i\|_2$, which equals $B_{\mathrm{prune}}$ when
all neurons are removed. $B_{\mathrm{net}}$ is an additive summary of per-layer certificates, not a bound on
the network's output.

\paragraph{Remark (GELU).}
For GELU (ViT MLP blocks), positive homogeneity fails. Writing
$\mathrm{GELU}(z)-\alpha\,\mathrm{GELU}(z')=[\mathrm{GELU}(z)-\mathrm{GELU}(z')]+(1-\alpha)\mathrm{GELU}(z')$
and using the Lipschitz constant $L=\Phi(\sqrt2)+\sqrt2\,\phi(\sqrt2)\approx1.1289$ and
$|\mathrm{GELU}(z)|\le|z|$, the merging term becomes
$\sum_k\sum_{i\in\mathcal{C}_k}\|\tilde{\bm{w}}_i^{\mathrm{out}}\|_2\big(L\|\tilde{\bm{u}}_i-\tilde{\bm{u}}_k\|_2
+|1-\alpha_k^{\mathrm{out}}|\,\|\tilde{\bm{u}}_k\|_2\big)$, and the pruning term is unchanged.
This is a Lipschitz bound rather than a Hausdorff bound.

\subsection{Why Input Generators Are Scaled by the Output-Weight Norm}
\label{app:generator_scaling}

TROPICS represents neuron $i$ by the \emph{scaled generator}
$\bm{g}_i=\|\tilde{\bm{w}}_i^{\mathrm{out}}\|_2\,\tilde{\bm{u}}_i$, not by $\tilde{\bm{u}}_i$ alone. We justify this
choice from the tropical geometry of ReLU layers. In tropical notation, $a\oplus b=\max(a,b)$ (tropical
sum, used only in paragraphs 1--2 below; elsewhere $\bigoplus$ is the Minkowski sum), $a\odot b=a+b$, and
$\hat{\bm{x}}^{\odot\bm{v}}=\langle\bm{v},\hat{\bm{x}}\rangle$ is a tropical monomial. The bias is part of
$\hat{\bm{x}}=(\bm{x},1)$, so all monomials have zero coefficient.

\paragraph{1. A ReLU neuron is a tropical polynomial whose Newton polytope is a segment.}
\[
\psi\big(\langle\tilde{\bm{u}}_i,\hat{\bm{x}}\rangle\big)
=\max\big(0,\langle\tilde{\bm{u}}_i,\hat{\bm{x}}\rangle\big)
=0\oplus\hat{\bm{x}}^{\odot\tilde{\bm{u}}_i}
=h_{[\bm{0},\tilde{\bm{u}}_i]}(\hat{\bm{x}}),
\]
i.e.\ the neuron is the support function of its Newton polytope, the segment $[\bm{0},\tilde{\bm{u}}_i]$.

\paragraph{2. The outgoing weight is a tropical power, so it rescales the generator.}
For $w\ge0$, positive homogeneity of $\psi$ gives
\[
w\,\psi\big(\langle\tilde{\bm{u}}_i,\hat{\bm{x}}\rangle\big)
=\psi\big(\langle w\tilde{\bm{u}}_i,\hat{\bm{x}}\rangle\big)
=\big(0\oplus\hat{\bm{x}}^{\odot\tilde{\bm{u}}_i}\big)^{\odot w}
=h_{[\bm{0},\,w\tilde{\bm{u}}_i]}(\hat{\bm{x}}).
\]
Multiplying by an outgoing weight therefore stretches the Newton polytope from $[\bm{0},\tilde{\bm{u}}_i]$ to
$[\bm{0},w\tilde{\bm{u}}_i]$.

\paragraph{3. Summing neurons is a tropical product, i.e.\ a Minkowski sum of Newton polytopes.}
Since $\sum_i h_{[\bm{0},\bm{a}_i]}=h_{\bigoplus_i[\bm{0},\bm{a}_i]}$, output unit $j$ is the tropical rational
function
\[
f_j(\bm{x})-c_j=h_{Z_j^+}(\hat{\bm{x}})-h_{Z_j^-}(\hat{\bm{x}}),\qquad
Z_j^{\pm}=\bigoplus_{i:\,\pm\tilde w_{ji}>0}\big[\bm{0},\;|\tilde w_{ji}|\,\tilde{\bm{u}}_i\big].
\]
The generators of the zonotopes that define the network are therefore $|\tilde w_{ji}|\,\tilde{\bm{u}}_i$, the
input generator \emph{multiplied by the output weight}, and not $\tilde{\bm{u}}_i$ itself. Over the $m$ output
units, neuron $i$ contributes generators all in direction $\tilde{\bm{u}}_i$, with total
($\ell_2$-aggregated) length
\[
\Big(\sum_{j=1}^m\big\||\tilde w_{ji}|\,\tilde{\bm{u}}_i\big\|_2^2\Big)^{1/2}
=\|\tilde{\bm{w}}_i^{\mathrm{out}}\|_2\,\|\tilde{\bm{u}}_i\|_2=\|\bm{g}_i\|_2
=\big\|\tilde{\bm{w}}_i^{\mathrm{out}}\tilde{\bm{u}}_i^{\top}\big\|_F ,
\]
the norm of the rank-one contribution of neuron $i$ to the layer.

\paragraph{4. Rescaling invariance: $\tilde{\bm{u}}_i$ alone is not well defined.}
For any $c>0$, positive homogeneity gives
$\tilde{\bm{w}}_i^{\mathrm{out}}\,\psi\big(\langle\tilde{\bm{u}}_i,\hat{\bm{x}}\rangle\big)
=\tfrac1c\tilde{\bm{w}}_i^{\mathrm{out}}\,\psi\big(\langle c\,\tilde{\bm{u}}_i,\hat{\bm{x}}\rangle\big)$,
so the reparameterisation $(\tilde{\bm{u}}_i,\tilde{\bm{w}}_i^{\mathrm{out}})\mapsto(c\tilde{\bm{u}}_i,\tilde{\bm{w}}_i^{\mathrm{out}}/c)$
leaves the network, and every zonotope $Z_j^{\pm}$, unchanged. The length of $\tilde{\bm{u}}_i$ is therefore
arbitrary: it can be moved freely between the two layers, and clustering or ranking raw input generators
would depend on this arbitrary choice. The scaled generator is invariant,
$\|\tilde{\bm{w}}_i^{\mathrm{out}}/c\|_2\,(c\,\tilde{\bm{u}}_i)=\bm{g}_i$, and together with the output direction
$\tilde{\bm{w}}_i^{\mathrm{out}}/\|\tilde{\bm{w}}_i^{\mathrm{out}}\|_2$ it determines the contribution of neuron $i$
uniquely.

\paragraph{5. The bound of \autoref{thm:bound} is expressed in the scaled generators.}
\emph{Pruning.} Removing a neuron deletes its generators from the zonotopes, at Hausdorff cost
$d_H([\bm{0},\bm{a}],\{\bm{0}\})=\|\bm{a}\|_2$, and its term in $B_{\mathrm{prune}}$ is
$\|\hat{\bm{w}}_k^{\mathrm{out}}\|_2\,\|\tilde{\bm{u}}_k\|_2=\|\bm{g}_k\|_2$. Hence, for a fixed number of removed
neurons, removing those with the smallest $\|\bm{g}_k\|_2$ minimises $B_{\mathrm{prune}}$ exactly; the
magnitude score $s_k$ of Phase~2 is this quantity computed before BN folding, and approximates the
bound-optimal rule.

\emph{Merging.} Each merging term can be written as
\[
\|\tilde{\bm{w}}_i^{\mathrm{out}}\|_2\,\big\|\tilde{\bm{u}}_i-\alpha_k^{\mathrm{out}}\tilde{\bm{u}}_k\big\|_2
=\big\|\bm{g}_i-\alpha_k^{\mathrm{out}}\|\tilde{\bm{w}}_i^{\mathrm{out}}\|_2\,\tilde{\bm{u}}_k\big\|_2 ,
\]
so $B_{\mathrm{cluster}}$ is a clustering distortion measured between scaled generators. Equivalently, it is a
$\|\tilde{\bm{w}}_i^{\mathrm{out}}\|_2$-weighted distortion of the input generators: neurons with large outgoing
weights carry long generators in every $Z_j^{\pm}$ and must be matched accurately, while neurons with small
outgoing weights barely affect the zonotopes and can be merged coarsely. The K-means features are built from
the scaled generators $\bm{g}_i$, and the bound is then computed exactly for whichever clusters K-means returns.

\emph{Exact merges.} If two neurons have parallel scaled generators, $\bm{g}_{i'}=c\,\bm{g}_i$ with $c>0$, then
$\tilde{\bm{u}}_{i'}=c'\tilde{\bm{u}}_i$ for some $c'>0$ and
\[
\tilde{\bm{w}}_i^{\mathrm{out}}\psi\big(\langle\tilde{\bm{u}}_i,\hat{\bm{x}}\rangle\big)
+\tilde{\bm{w}}_{i'}^{\mathrm{out}}\psi\big(\langle\tilde{\bm{u}}_{i'},\hat{\bm{x}}\rangle\big)
=\big(\tilde{\bm{w}}_i^{\mathrm{out}}+c'\,\tilde{\bm{w}}_{i'}^{\mathrm{out}}\big)\,
\psi\big(\langle\tilde{\bm{u}}_i,\hat{\bm{x}}\rangle\big),
\]
so the two neurons merge with zero error: their segments are collinear and their Minkowski sum is again a
segment. De-duplication removes exactly these neurons.

\section{Scale Factor Properties}
\label{app:scale}

Two scale factors are applied after merging: a variance-preserving
factor \(\alpha_k^{\mathrm{in}}\) for the input weights and an
energy-preserving factor \(\alpha_k^{\mathrm{out}}\) for the output
weights.

\paragraph{Input scale factor (variance preservation).}
Averaging the input weights of a cluster reduces their variance.
The factor \(\alpha_k^{\mathrm{in}}\) restores
the standard deviation of the merged vector to match that of the
original cluster members:
\[
  \sigma\!\bigl(\alpha_k^{\mathrm{in}} \cdot \bar{\bm{w}}_k^{\mathrm{in}}\bigr)
  = \alpha_k^{\mathrm{in}} \cdot \sigma(\bar{\bm{w}}_k^{\mathrm{in}})
  = \frac{\sigma(\{\bm{w}_i^{\mathrm{in}}\}_{i\in\mathcal{C}_k})}
         {\sigma(\bar{\bm{w}}_k^{\mathrm{in}}) + \varepsilon}
    \cdot \sigma(\bar{\bm{w}}_k^{\mathrm{in}})
  \approx \sigma\!\bigl(\{\bm{w}_i^{\mathrm{in}}\}_{i\in\mathcal{C}_k}\bigr).
\]
The approximation becomes exact as \(\varepsilon \to 0\).

\paragraph{Output scale factor (energy preservation).}
The factor \(\alpha_k^{\mathrm{out}}\) ensures
that the Euclidean norm of the merged output weight vector equals the
sum of norms of the original cluster members:

\begin{proposition}
Let \(\bar{\bm{w}}_k^{\mathrm{out}} = \sum_{i\in\mathcal{C}_k}\bm{w}_i^{\mathrm{out}}\).
Then \(\hat{\bm{w}}_k^{\mathrm{out}} = \alpha_k^{\mathrm{out}} \cdot \bar{\bm{w}}_k^{\mathrm{out}}\)
satisfies
\(
  \|\hat{\bm{w}}_k^{\mathrm{out}}\|_2
  = \sum_{i\in\mathcal{C}_k}\|\bm{w}_i^{\mathrm{out}}\|_2.
\)
\end{proposition}
\begin{proof}
Direct substitution of $\alpha_k^{\mathrm{out}}$:
\[
  \|\hat{\bm{w}}_k^{\mathrm{out}}\|_2
  = \alpha_k^{\mathrm{out}} \cdot \|\bar{\bm{w}}_k^{\mathrm{out}}\|_2
  = \frac{\sum_{i\in\mathcal{C}_k}\|\bm{w}_i^{\mathrm{out}}\|_2}
         {\|\bar{\bm{w}}_k^{\mathrm{out}}\|_2 + \varepsilon}
    \cdot \|\bar{\bm{w}}_k^{\mathrm{out}}\|_2
  \approx \sum_{i\in\mathcal{C}_k}\|\bm{w}_i^{\mathrm{out}}\|_2. \qedhere
\]
\end{proof}

\begin{figure}[h!]
  \centering
  \begin{minipage}[h!]{0.45\linewidth}
    \centering
    \includegraphics[width=\linewidth]{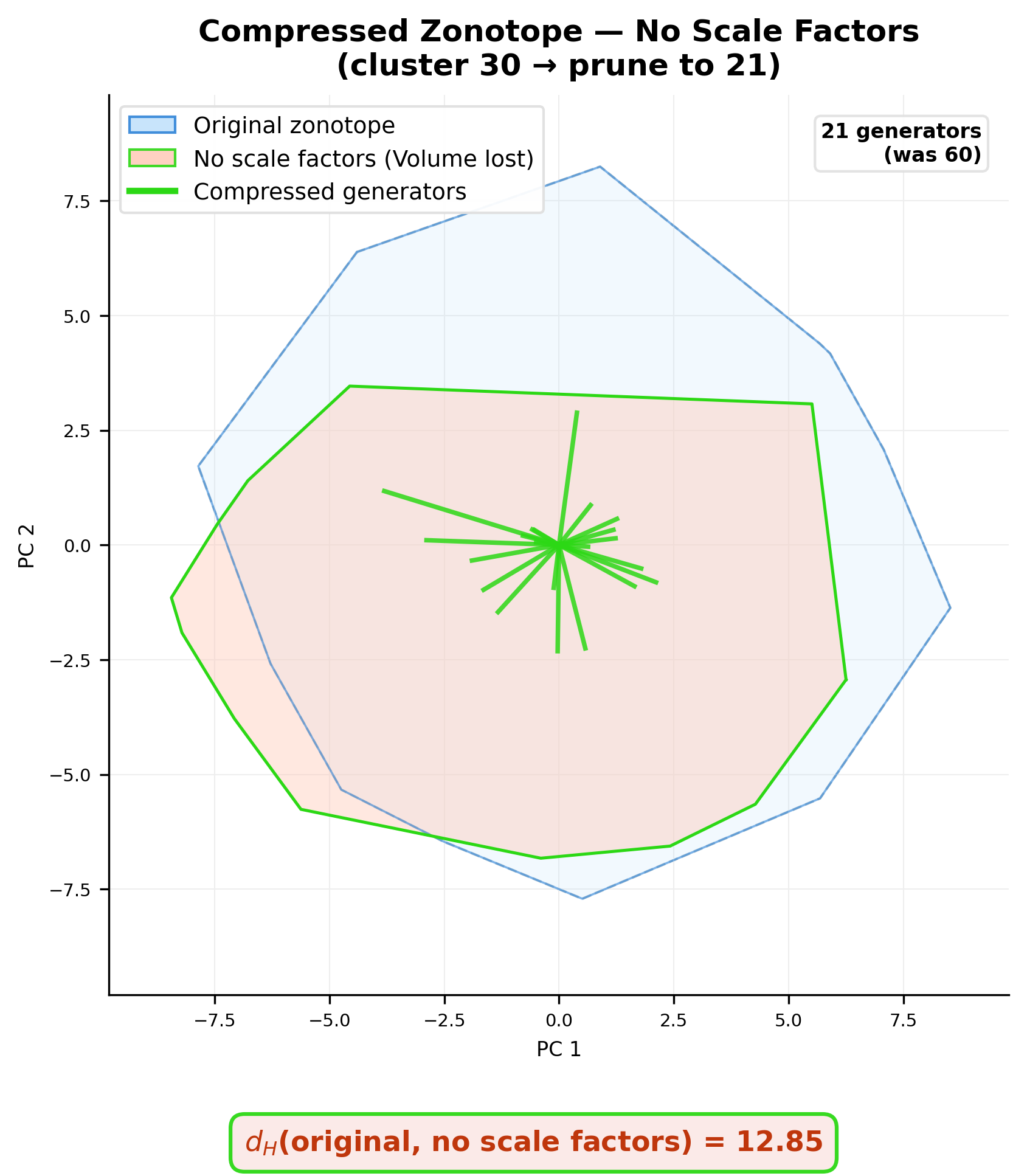}
  \end{minipage}\hfill
  \begin{minipage}[h!]{0.45\linewidth}
    \centering
    \includegraphics[width=\linewidth]{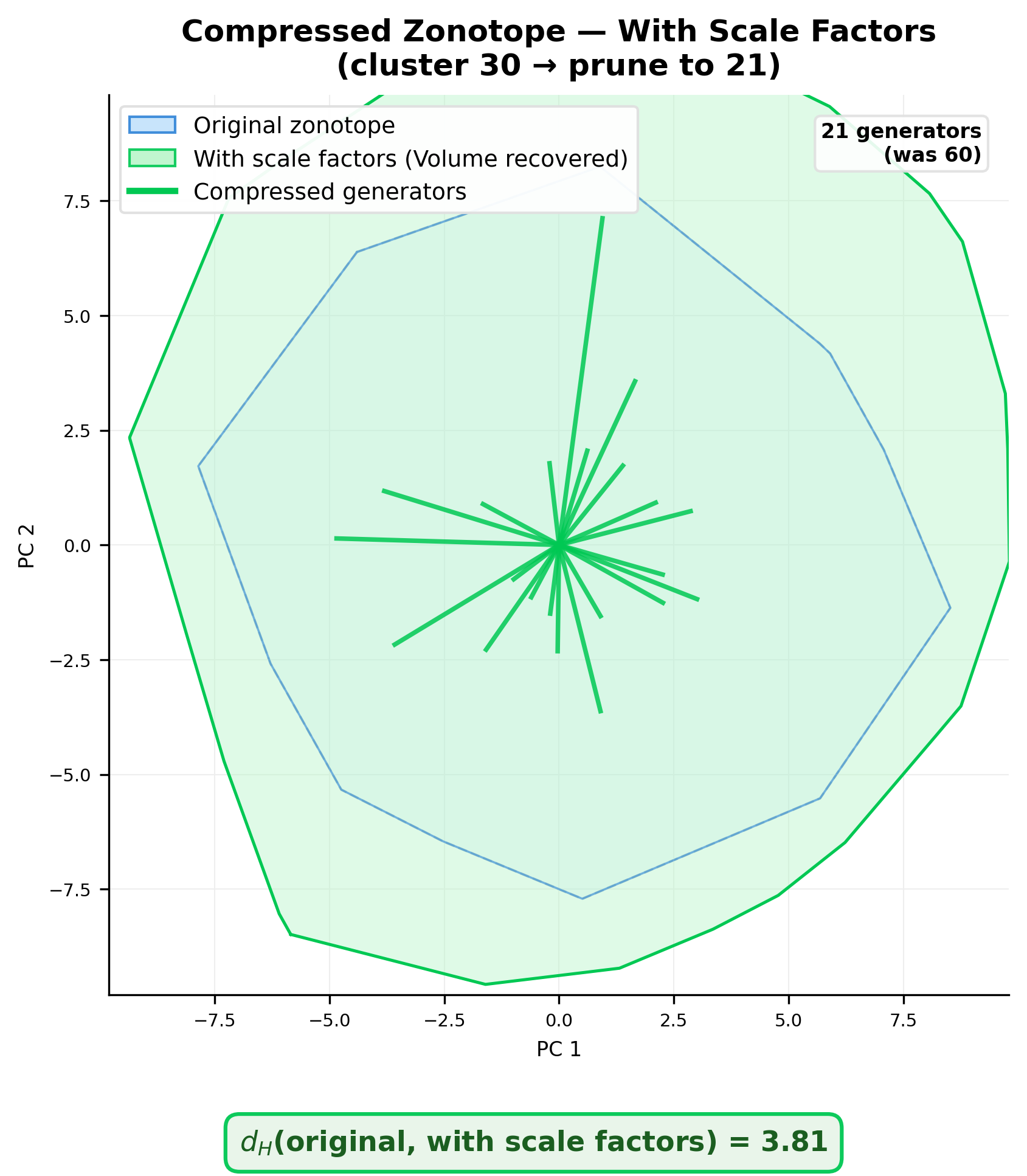}
  \end{minipage}
  \caption{Effect of the scale factors on the compressed layer zonotope
    (FC layer 0, FashionMNIST, 60 generators clustered to 30 and pruned
    to 21, projected to 2D via PCA).
    The original zonotope is shown as a blue wireframe in both panels.
    \textbf{Left:} without scale factors (\(\alpha_{\mathrm{in}}=\alpha_{\mathrm{out}}=1\));
    the compressed zonotope (orange) is significantly smaller than the
    original (\(d_H = 12.85\)).
    \textbf{Right:} with both scale factors applied; the compressed
    zonotope (green) closely matches the original volume
    (\(d_H = 3.81\)), demonstrating that the scale factors
    effectively compensate for the energy lost during averaging.}
  \label{fig:scale_factors_2d}
\end{figure}

\begin{figure}[h!]
  \centering
  \includegraphics[width=0.72\linewidth]{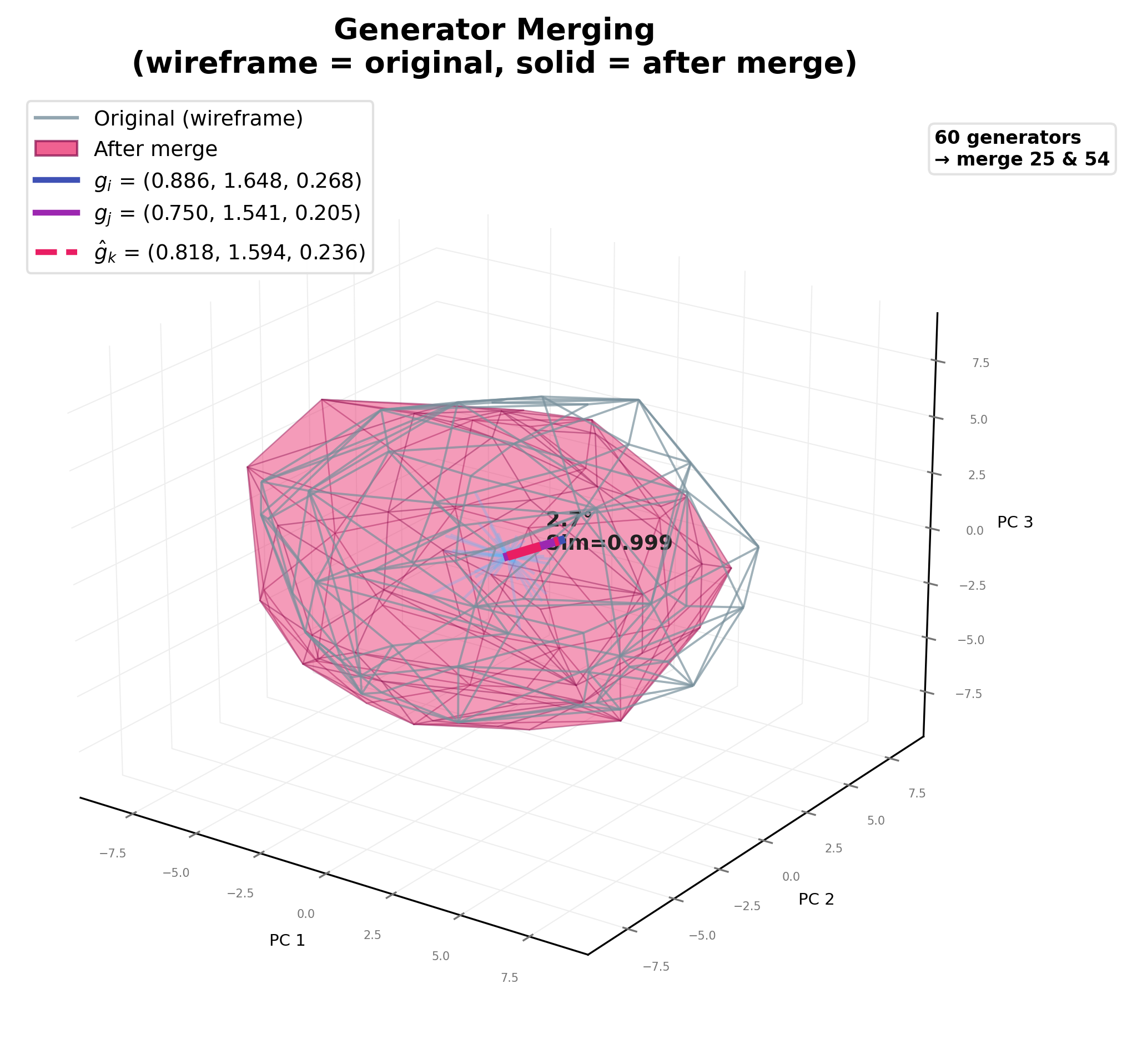}
  \caption{Generator merging illustrated on the layer zonotope of FC
    layer 0 (FashionMNIST, generators projected to 3D by PCA).
    The two most similar generators \(g_i\) and \(g_j\) (angle
    \(2.7^\circ\), cosine similarity \(0.999\)) are merged into
    \(\hat{g}_k\) (dashed). The
    minimal shape change confirms that merging nearly parallel
    generators introduces negligible geometric error.}
  \label{fig:merging}
\end{figure}

\end{document}